\documentclass[10pt,letterpaper]{article}
\usepackage{cvla_release}
\usepackage{array}
\usepackage{tabularx}
\usepackage{multirow}
\usepackage{makecell}
\usepackage{enumitem}
\usepackage{placeins}
\usepackage{colortbl}
\definecolor{gainpos}{RGB}{46,139,87}
\definecolor{gainneg}{RGB}{205,60,50}
\definecolor{lvlone}{HTML}{3F78A8}
\definecolor{lvltwo}{HTML}{3E8E6E}
\definecolor{lvlthree}{HTML}{B07818}
\definecolor{lvlfour}{HTML}{B8452F}
\newcolumntype{Y}{>{\raggedright\arraybackslash}X}
\newcolumntype{Z}{>{\centering\arraybackslash}X}

\newcommand{\ic}{\ensuremath{I(C)}\xspace}
\newcommand{\ifeat}{\ensuremath{I_\text{feat}}\xspace}
\newcommand{\piFive}{\ensuremath{\pi_{0.5}}\xspace}

\setlist[itemize]{leftmargin=*,itemsep=2pt,topsep=3pt}
\setlist[enumerate]{leftmargin=*,itemsep=2pt,topsep=3pt}


\newcommand{\LvlDef}[2]{\textbf{\textcolor{#1}{#2}}}

\definecolor{cvprblue}{rgb}{0.21,0.49,0.74}
\newcommand{\LPer}{\textit{L1 Perception}}
\newcommand{\LKno}{\textit{L2 Knowledge}}
\newcommand{\LMem}{\textit{L3 Memory}}
\newcommand{\LPre}{\textit{L4 Prediction}}

\title{What Should a Planner Tell an Action Model?}
\subtitle{An Empirical Study of Context Conditioning in Vision-Language-Action Models}
\author{Shuai Liu\aff{1}, Jiawei Gu\aff{2}, Li Siyao\aff{1}, Lingdong Kong\aff{3}, Jingkang Yang\aff{1}, Ziwei Liu\aff{1,\,\corrmark}}
\affiliation{\aff{1}S-Lab, Nanyang Technological University, \aff{2}University of Washington, \aff{3}National University of Singapore}
\metaline{Date}{December 14, 2026}
\metaline{Correspondence}{\corrmark\ Ziwei Liu at \href{mailto:ziwei.liu@ntu.edu.sg}{\texttt{ziwei.liu@ntu.edu.sg}}}
\metaline{Code}{\url{https://github.com/choiszt/context-for-vla}}
\metaline{Project Page}{\url{https://choiszt.github.io/context-for-vla}}

\begin{document}
\raggedbottom
\setcounter{topnumber}{1}
\renewcommand{\topfraction}{0.68}
\addtocontents{toc}{\protect\setcounter{tocdepth}{0}}

\begin{abstract}
In agentic robotic systems, a vision-language model (VLM) planner can call a vision-language-action (VLA) model as a tool to execute instructions.
This division of labor raises a natural question: what should the VLM tell the VLA?
Existing work shows that added text can help, but bundles text cues, phrasings, and training recipes together without isolating what actually matters.
To uncover the properties of context conditioning in VLAs, we decompose context into four levels (perception, knowledge, memory, and prediction) and vary one factor at a time across six VLA families and three benchmarks through controlled experiments.
Across the tested settings, we find that (1) visible details fail and only unobserved information helps when trained in, (2) VLAs encode useless text anyway, with layer-wise probing showing even zero-gain text carried into action prediction, (3) redundant context is not free, as longer rewrites and alternative formats add no consistent gain, yet success can still drop by up to 91 points when it is removed, and (4) in our main comparison on seven RoboMME tasks, training VLAs on full outputs from 9B and 27B planners improves success by 15 to 35 points over instruction only.
When only the current subgoal is passed, VLAs trained on ground-truth subgoals also benefit from both planners.
These findings suggest passing concise, action-relevant information the policy cannot see or infer and matching training to the context provided at deployment.
\end{abstract}

\makeheader

\begin{figure}[!ht]
\centering
\includegraphics[width=\textwidth]{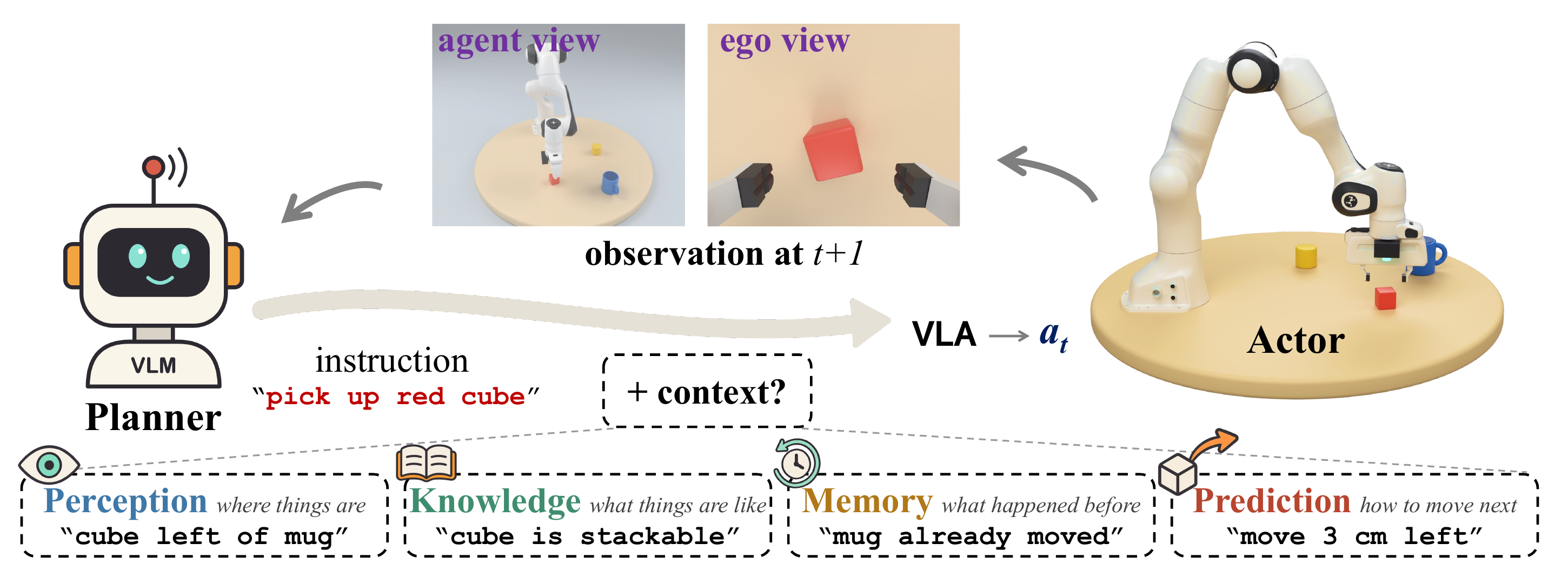}
\caption{\textbf{What should a planner tell an action model?} In an agentic robotic system, a VLM planner observes the scene and calls a VLA as the actor, which outputs the action $a_t$.
Beyond the task instruction, the planner can pass down four levels of context: perception, knowledge, memory and prediction.
We study which of them improves execution.}
\label{fig:teaser}
\end{figure}

\section{Introduction}
\label{sec:intro}

Recent agentic robotic systems increasingly adopt a dual-system architecture that separates high-level planning from low-level execution~\cite{rth,steerable,pi05,hirobot,humanclaw}.
This design pairs deliberate, semantic reasoning (System~2) with fast, reactive motor control (System~1).
In practice, an LLM or VLM serves as the System~2 planner that decomposes the task and passes down textual context, while a vision-language-action (VLA) model serves as the System~1 actor that executes actions from its camera observations, proprioception, and that context, as illustrated in \cref{fig:teaser}.

This division of labor places the text interface at the center of the system, yet what should cross it remains poorly understood.
A high-level planner knows far more than the task instruction alone, including where objects are, what properties they have, what happened earlier, and how the robot should move next.
Prior work, however, offers conflicting signals: memory subgoals can dramatically boost history-dependent tasks~\cite{robomme}, whereas off-the-shelf VLAs often ignore instruction changes~\cite{liberoplus} and can degrade under added sub-step prompts at inference~\cite{park2026vlas}.
Existing hierarchical and reasoning-augmented VLAs~\cite{rth,hirobot,ecot} show that added text can help, but bundle what the text says with its length, structure, and training recipe.
\textbf{What, then, should a planner tell an action model?}

To answer this question, we conduct a controlled study across six VLA families and three benchmarks with distinct demands: LIBERO~\cite{libero} as a fully observable control, RoboMME~\cite{robomme} for history-dependent tasks, and RoboCasa365~\cite{robocasa,robocasaoriginal} for multi-stage kitchen manipulation.
Inspired by human cognition, we organize the context a planner can write into four levels (\LPer{}, \LKno{}, \LMem{}, and \LPre{}), as summarized in \cref{fig:levels}.
Holding the policy training recipe fixed, we vary content and format (precision, length, and structure) one factor at a time and post-train one policy per condition.
Beyond measuring closed-loop success and test-time interventions, we probe action-relevant information at both the text level and inside the policy's internal layers, and validate the resulting interface in closed loop with fine-tuned VLM planners.

Our experiments answer these questions across four progressive stages:

\begin{keyfindings}
\begin{enumerate}[label=\arabic*.,leftmargin=*,itemsep=2.5pt,topsep=2.5pt]
\item \textbf{Visible details fail; only unobserved information helps (\cref{sec:exp-main}).}
Test-time context goes unused, and restating what is already visible adds at most 3.8 points even after training.
Large gains come only from hidden history or unresolved next actions (over 50 points), where which field helps depends on the variable each task hides.

\item \textbf{VLAs encode useless text anyway (\cref{sec:exp-probing}).}
Layer-wise probing shows that every family encodes trained context early, and even zero-gain text reaches the action head.
It fails to help not because the model ignores it, but because it merely repeats what the camera images already show.
Differences across families emerge deeper in the network, where additional action information decoded at the action head correlates positively with policy performance.

\item \textbf{Redundant context is not free (\cref{sec:exp-info}).}
Longer rewrites (2--4$\times$), alternative formats, and data scaling cannot replace missing information.
Yet policies bind tightly to every text seen during training, so removing or reformatting even zero-gain context causes steep drops.

\item \textbf{Training on planner outputs helps with full context (\cref{sec:scheme}).}
In our main comparison on seven RoboMME tasks (\cref{tab:loop}a), training on full outputs from 9B and 27B planners improves success by 15.4 to 34.9 points over instruction only.
With just the current subgoal, policies trained on ground-truth subgoals already benefit from either planner.
\end{enumerate}
\end{keyfindings}

These findings suggest passing only information the policy cannot observe or infer, keeping the prompt concise and matching VLA training to the context the planner supplies.

\begin{table}[!tp]
\centering
\caption{\textbf{What a planner can write: content and format.} (a) Nine content sub-types across four levels, one policy per sub-type in the default format. (b) Three format axes, varied one at a time with content fixed, shown on \LMem{} text.}
\label{fig:levels}
\footnotesize
\setlength{\tabcolsep}{3pt}
\renewcommand{\arraystretch}{1.12}
\newcommand{\ex}[1]{{\scriptsize\ttfamily\frenchspacing #1}}
\newcommand{\lv}[2]{\textbf{\textcolor{#1}{#2}}}
\newcommand{\ca}{\cellcolor{lvlone!9}}
\newcommand{\cb}{\cellcolor{lvltwo!10}}
\newcommand{\cc}{\cellcolor{lvlthree!11}}
\newcommand{\cd}{\cellcolor{lvlfour!9}}
\newcommand{\cg}{\cellcolor{black!5}}
\resizebox{\textwidth}{!}{%
\begin{tabular}{lllp{2pt}lll}
\multicolumn{3}{l}{\textbf{(a) Content}} & & \multicolumn{3}{l}{\textbf{(b) Format}} \\
\cmidrule[\heavyrulewidth]{1-3}\cmidrule[\heavyrulewidth]{5-7}
\textbf{Level} & \textbf{Sub-type} & \textbf{Excerpt of the context} & & \textbf{Axis} & \textbf{Variant} & \textbf{Example} \\
\cmidrule{1-3}\cmidrule{5-7}
\ca & \ca Appearance & \ca\ex{the gray kettle} & & \cg & \cg name & \cg\ex{... under the container} \\
\ca\multirow{-2}{*}{\lv{lvlone}{L1 Perception}} & \ca State, Layout, Robot & \ca\ex{is at <67, 119>; ...} & & \cg & \cg ordinal & \cg\ex{... now 2nd from the left} \\
\cb\lv{lvltwo}{L2 Knowledge} & \cb Object Properties & \cb\ex{the kettle is washable} & & \cg & \cg quadrant & \cg\ex{... now at the top right} \\
\cc & \cc Past Actions & \cc\ex{pressed the button} & & \cg\multirow{-4}{*}{Precision} & \cg coordinates & \cg\ex{... now at <82, 157>} \\
\cc\multirow{-2}{*}{\lv{lvlthree}{L3 Memory}} & \cc Past Observations & \cc\ex{the red cube was hidden ...} & & & default, $\times2$, $\times4$ & \ex{[content]} rephrased longer (80--242 tok) \\
\cd & \cd Next Step & \cd\ex{pick up the container} & & \multirow{-2}{*}{Length} & padded & \ex{[content] + [unrelated true facts]} (1{,}001 tok) \\
\cd & \cd Remaining Steps & \cd\ex{then press the button} & & \cg & \cg natural language & \cg\ex{progress: pressed the button} \\
\cd & \cd Motion Direction & \cd\ex{move above it} & & \cg & \cg JSON & \cg\ex{\{"progress":"pressed the button",...\}} \\
\cd\multirow{-4}{*}{\lv{lvlfour}{L4 Prediction}} & \cd Displacement & \cd\ex{7 cm left and 12 cm down} & & \cg\multirow{-3}{*}{Structure} & \cg code & \cg\ex{(:progress "pressed the button") ...} \\
\cmidrule[\heavyrulewidth]{1-3}\cmidrule[\heavyrulewidth]{5-7}
\end{tabular}}
\end{table}

\section{Related Work}
\label{sec:related}

\paragraph{Language conditioning and planners for VLAs.}
Mainstream VLA models condition a vision-language backbone and an action head on task instructions~\cite{rt2,openvla,groot,pi05}.
Prior empirical studies of this architecture have focused mainly on varying the backbone, action head, or training data scale~\cite{robovlms,lin2024datascaling}, and recent work examines the role of VLM selection and embodied auxiliary tuning when the VLM serves as the internal backbone of a VLA~\cite{zhang2026vlm4vla}.
Existing evaluations of language conditioning focus largely on test-time instruction robustness and prompting interventions~\cite{liberoplus,park2026vlas,liberopro}.
A complementary line of work uses language and vision-language models as high-level planners or hierarchical reasoners that pass down skills, programs, language motions, or embodied reasoning~\cite{saycan,rth,codeaspolicies,octopus,humanclaw,hirobot,ecot}.
Closest to our setting are Steerable Policies~\cite{steerable} and In-Context VLA~\cite{yang2026incontextvla}, which train and guide VLAs using multi-abstraction commands or tool-generated text.
Complementary to these studies, we systematically examine the textual context interface passed from a high-level planner to a VLA, disentangling content, length, format, and training distribution across multiple model families and benchmarks to determine when context genuinely improves execution and when it merely introduces format dependence.

\paragraph{Measuring the information of text and probing policies.}
Prior work in image generation links prompt information content and token count to training loss~\cite{textscaling}.
We extend this perspective to closed-loop VLA task success, drawing on usable information~\cite{xu2020usable} and conditional probing~\cite{hewitt2021conditional} to construct a text-level measure that estimates the predictive value of text alone for upcoming actions.
Our feature-level analysis builds on intermediate-layer linear probing and probe-validity checks~\cite{alain2017probes,elazar2021amnesic}.
Whereas prior mechanistic studies of VLAs focus primarily on individual policies~\cite{lu2025probing,swann2026sae,wulff2026instructions}, we read out the same action targets across all network depths of six VLA families and pair these readouts with test-time interventions that remove or replace context, directly linking internal representations to closed-loop performance.

\section{Method}
\label{sec:setting}

\subsection{Context Conditioning}
\label{sec:context}

We study textual context as a bridge between high-level planning and low-level action execution.
Appended to the task instruction at each action chunk, it passes task-relevant context from the high-level planner to the low-level policy, as summarized in \cref{fig:levels}.
We characterize this text along two dimensions: \emph{Content}, what the text states about the current scene, past events, and upcoming actions; and \emph{Format}, how that content is written.

\paragraph{Content.}
Inspired by human cognition~\cite{endsley1995,tulving1972} and agentic system frameworks~\cite{alwayson2026roadmap}, we sort content into four levels by how it relates to the current observation (\cref{fig:levels}a): \LvlDef{lvlone}{L1 Perception} states what the current view shows; \LvlDef{lvltwo}{L2 Knowledge} states commonsense properties of visible objects; \LvlDef{lvlthree}{L3 Memory} states what was observed or done before the current step; and \LvlDef{lvlfour}{L4 Prediction} states what the robot should do next, up to the 3D offset to the next grasp or release (\emph{L4 - Displacement}).
Across the four levels, we train nine content sub-types, with one policy per context condition.
Detailed definitions are in \cref{app:taxonomy}.

\paragraph{Format.}
The same content can be written at different precision (referring to targets by name, ordinal, quadrant, or coordinates), length ($\times$2 and $\times$4 rewrites, or task-unrelated padding), and structure (natural language, JSON, code), as in \cref{fig:levels}b.
Precision varies how specifically a target is identified, whereas length and structure express the same facts differently.

\subsection{Setup}
\label{sec:setup}
\label{sec:families}

\begin{figure}[!tp]
\centering
\includegraphics[width=\textwidth]{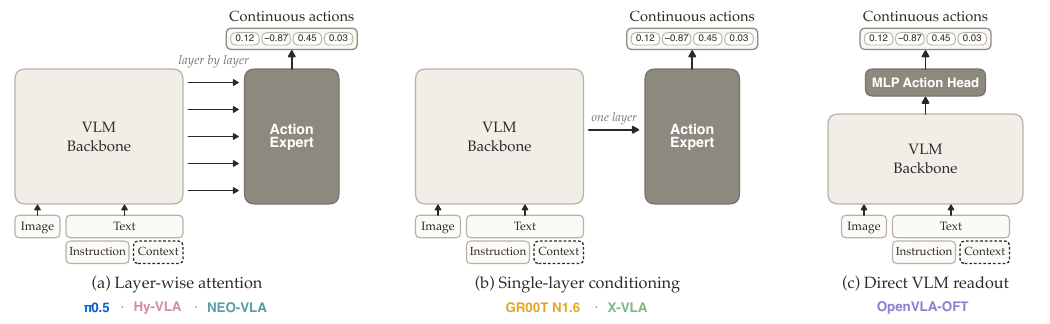}
\caption{\textbf{Three ways to read the VLM backbone:} (a) layer-wise attention, (b) single-layer conditioning, (c) direct VLM readout.
Dashed Context boxes mark the part we vary.}
\label{fig:arch}
\end{figure}

\paragraph{VLA architectures.}
Our study includes six VLA families: \piFive{}~\cite{pi05}, GR00T N1.6~\cite{groot16,groot}, Hy-VLA~\cite{hy}, X-VLA~\cite{xvla}, OpenVLA-OFT~\cite{oft} and NEO-VLA~\cite{neovla}.
They differ in how the action expert reads the vision-language backbone (\cref{fig:arch}): layer-wise attention (\piFive, Hy-VLA, NEO-VLA), single-layer conditioning (GR00T N1.6, X-VLA), or direct VLM readout (OpenVLA-OFT).

\paragraph{Benchmarks.}
Three main benchmarks test distinct demands beyond the task instruction.
LIBERO~\cite{libero} (40 tasks) is the fully observable control, where target objects and task progress remain in view.
RoboMME~\cite{robomme} (16 tasks) hides past events, such as an object's source plate or completed repetitions, with four tasks showing a task video before the episode.
RoboCasa365~\cite{robocasa,robocasaoriginal} (32 composite kitchen tasks) tests multi-stage manipulation across diverse scenes, with target objects named in the instruction and completed changes mostly in view.
LIBERO-Mem~\cite{chung2025rethinking} (10 tasks) adds hidden past events to LIBERO scenes, on which we primarily evaluate \LMem{} and \LPre{} contexts.
Unless specified, we use one training seed and evaluate 800 episodes on LIBERO and RoboMME, 200 on LIBERO-Mem and 640 on RoboCasa365.
We use the largest observed standard deviation of paired gains across seeds as a reference for training variability (2.6 points on LIBERO, 2.9 on RoboMME). For RoboCasa365 the 3.8-point reference comes from a separate 16-task evaluation (\cref{app:variance}).
We look for effects that exceed this reference in multiple families.

\paragraph{Training.}
From each benchmark's fixed demonstration trajectories, rule-based generators produce the textual context for every frame from simulator state.
We post-train one policy per context condition from each family's robot-pretrained base model and evaluate its final checkpoint with that context; the instruction-only baseline receives only the task instruction.
Policies are post-trained for 30k steps (20k for GR00T N1.6) using only action-prediction supervision, with context strictly as input: \piFive, Hy-VLA, X-VLA, and NEO-VLA fine-tune all parameters; GR00T N1.6 freezes the vision encoder and tunes the top four language-model layers and action head; and OpenVLA-OFT uses LoRA. Within each family, every condition shares the same recipe and varies only the textual context, raising the text-token limit solely for lengthened texts; full hyperparameters are detailed in \cref{app:families}.

\subsection{Probing Action Information}
\label{sec:probing}

\begin{figure}[!tp]
\centering
\includegraphics[width=\textwidth]{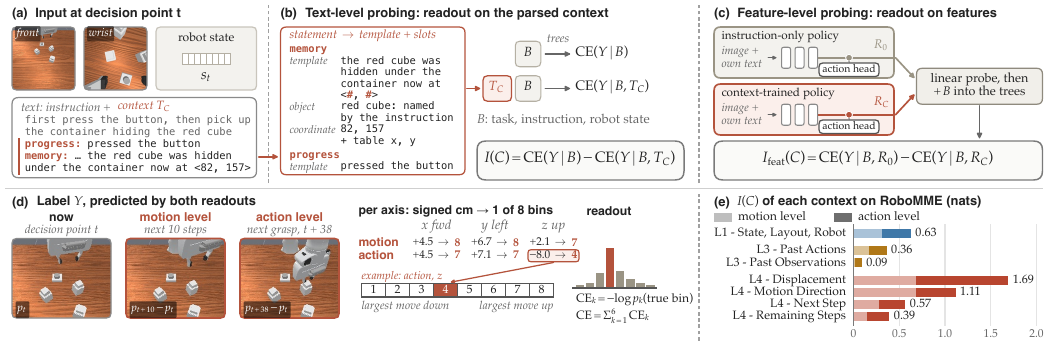}
\caption{\textbf{Text-level and feature-level probes for action information.} (a) The inputs at one decision point.
(b) Text-level probing parses each context statement into a template and its slots and predicts Y beyond the baseline B of task, instruction and robot state, without accessing a policy.
(c) Feature-level probing applies the same readout to the features of a context-trained policy against those of the instruction-only policy of the same family.
(d) The target label Y discretizes motion-level and action-level displacements into eight quantile bins per axis.
(e) Example \ic values on RoboMME.}
\label{fig:probing}
\end{figure}

\paragraph{Action-relevant information.}
To measure how much a context tells about upcoming motion, we derive a rule-based label $Y$ from each demonstration identically across benchmarks at two granularities (\cref{fig:probing}d): \emph{motion-level}, the 3D end-effector displacement over the next 10 control steps, and \emph{action-level}, the displacement to the next grasp or release (or episode end after the last one).
Discretizing $x$, $y$, and $z$ at each granularity into 8 quantile bins gives six labels $Y_1,\dots,Y_6$, each predicted by its own classifier $q_k$.
Uncertainty about $Y$ given input $X$ is the held-out cross-entropy summed over all six labels in nats per decision point~\cite{hewitt2021conditional,xu2020usable}: $\mathrm{CE}(Y \mid X) = \sum_{k=1}^{6} \mathbb{E}[-\log q_k(Y_k \mid X)]$.
Both probes include a shared baseline input $B$ (task, instruction, and robot state) and report the difference in this uncertainty between two inputs (\cref{fig:probing}b, c).

\paragraph{Text-level probing.}
Before policy training, we parse the context into a representation $T_C$ of templates and slot values, such as objects, counts, and coordinates, without accessing any policy (\cref{fig:probing}b).
Using gradient-boosted trees, we compare prediction from $B$ against prediction from $(B, T_C)$: $I(C) = \mathrm{CE}(Y \mid B) - \mathrm{CE}(Y \mid B, T_C)$
(example values in \cref{fig:probing}e).
Because \ic does not condition on the image, it does not account for redundancy or complementarity between the text and the image.

\paragraph{Feature-level probing.}
We compare the decodability of the same labels from context-trained and instruction-only policies of the same family (\cref{fig:probing}c).
Linear-probe outputs from policy features are combined with $B$ and passed to a gradient-boosted tree readout as in \ic.
For features $R_C$ and $R_0$ from the two policies, respectively, we define $I_\text{feat}(C) = \mathrm{CE}(Y \mid B, R_0) - \mathrm{CE}(Y \mid B, R_C)$, in nats per decision point.
We probe the action-head input and backbone layers; at each layer, hidden states are averaged over image-token and text-token positions separately.
\ifeat characterizes where context training makes action information more decodable than in the instruction-only policy.
Readout details, per-granularity breakdowns, and validity checks appear in \cref{app:information}.

\section{Experiments}
\label{sec:experiments}
\label{sec:findings}

Our experiments proceed in three stages.
First, we evaluate context effects from benchmark-level comparisons down to per-task and cross-architecture analyses, paired with text-level probing (\cref{sec:exp-main}).
Next, we perform feature-level probing inside trained policies to explain visual redundancy and cross-family differences (\cref{sec:exp-probing}).
Finally, we separate content from format, data scale, and training-format dependence (\cref{sec:exp-info}).

\subsection{Does Context Help, and What Content Matters Most?}
\label{sec:exp-main}

\begin{table}[!tp]
\centering
\caption{\textbf{Main results across content sub-types.} Success gain in points of post-training with a single sub-type over the instruction-only policy of the same family, where Instr. reports baseline success in percent.
Shading marks changes of 1--2$\times$, 2--5$\times$ and $\geq$5$\times$ the benchmark's largest seed SD.}
\label{tab:main}
\small
\setlength{\tabcolsep}{3.4pt}
\renewcommand{\arraystretch}{1.14}
\renewcommand\cellset{\footnotesize\renewcommand\arraystretch{1}\setlength\extrarowheight{0pt}}
\begin{cvlafit}\begin{tabular}{@{}llrcccccccc>{\columncolor{white}[\tabcolsep][0pt]}c@{}}
\toprule
 & & & \multicolumn{2}{c}{\textbf{\textcolor{lvlone}{L1 Perception}}} & \multicolumn{1}{c}{\makebox[0pt]{\textbf{\textcolor{lvltwo}{L2 Knowledge}}}} & \multicolumn{2}{c}{\textbf{\textcolor{lvlthree}{L3 Memory}}} & \multicolumn{4}{c}{\textbf{\textcolor{lvlfour}{L4 Prediction}}} \\
\cmidrule(lr){4-5}\cmidrule(lr){6-6}\cmidrule(lr){7-8}\cmidrule(l){9-12}
 & Family & Instr. & \makecell{Appearance} & \makecell{State,\\layout,\\robot} & \makecell{Object\\properties} & \makecell{Past\\actions} & \makecell{Past\\observations} & \makecell{Next\\step} & \makecell{Remaining\\steps} & \makecell{Motion\\direction} & \makecell{Displacement} \\
\midrule
\multirow{6}{*}{\rotatebox[origin=c]{90}{\footnotesize LIBERO}} & \piFive & 95.5 & $+0.4$ & $+1.8$ & $+2.4$ & $+2.5$ & $+0.9$ & $+2.1$ & $+1.8$ & \cellcolor{gainpos!14}$+2.9$ & \cellcolor{gainpos!14}$+3.1$ \\
 & GR00T & 94.6 & $0.0$ & $+1.5$ & $0.0$ & $+0.1$ & \cellcolor{gainneg!14}$-4.8$ & $-1.1$ & $+0.1$ & $+0.6$ & $+0.5$ \\
 & Hy-VLA & 94.9 & $+0.6$ & $+1.6$ & $-0.4$ & $+0.5$ & $-0.9$ & $+0.1$ & $+1.5$ & $+2.0$ & \cellcolor{gainpos!14}$+2.9$ \\
 & X-VLA & 88.8 & $-0.5$ & $-0.3$ & \cellcolor{gainneg!14}$-3.6$ & $-2.1$ & $-2.4$ & $-2.3$ & $-0.8$ & \cellcolor{gainneg!14}$-3.2$ & $-1.1$ \\
 & OFT & 91.4 & $+1.1$ & $-1.4$ & \cellcolor{gainneg!14}$-5.0$ & \cellcolor{gainneg!30}$-7.8$ & \cellcolor{gainpos!14}$+3.4$ & $-1.1$ & $+2.5$ & $+1.5$ & \cellcolor{gainneg!14}$-2.9$ \\
 & NEO-VLA & 94.9 & $+1.1$ & $+0.6$ & $+1.3$ & $-0.9$ & $+1.4$ & $+1.6$ & $+0.4$ & $-0.1$ & $+1.5$ \\
\midrule
\multirow{6}{*}{\rotatebox[origin=c]{90}{\footnotesize RoboMME}} & \piFive & 15.1 & $+1.9$ & $+0.5$ & $-0.3$ & \cellcolor{gainpos!30}$+9.3$ & \cellcolor{gainpos!52}$+29.4$ & \cellcolor{gainpos!52}$+32.0$ & \cellcolor{gainpos!30}$+13.5$ & \cellcolor{gainpos!52}$+19.8$ & \cellcolor{gainpos!52}$+48.5$ \\
 & GR00T & 10.4 & $+1.8$ & $+2.5$ & $+2.0$ & \cellcolor{gainpos!30}$+10.3$ & \cellcolor{gainpos!30}$+9.4$ & \cellcolor{gainpos!52}$+30.6$ & \cellcolor{gainpos!52}$+15.6$ & \cellcolor{gainpos!30}$+10.6$ & \cellcolor{gainpos!52}$+54.3$ \\
 & Hy-VLA & 20.0 & $+0.8$ & $-0.9$ & $-0.4$ & \cellcolor{gainpos!14}$+4.4$ & \cellcolor{gainpos!30}$+12.6$ & \cellcolor{gainpos!52}$+22.8$ & \cellcolor{gainpos!30}$+8.0$ & \cellcolor{gainpos!30}$+10.1$ & \cellcolor{gainpos!52}$+54.3$ \\
 & X-VLA & 16.0 & $+0.8$ & $+0.1$ & $-0.4$ & \cellcolor{gainpos!30}$+6.9$ & \cellcolor{gainpos!14}$+4.0$ & \cellcolor{gainpos!52}$+19.8$ & \cellcolor{gainpos!30}$+11.4$ & \cellcolor{gainpos!30}$+12.1$ & \cellcolor{gainpos!52}$+46.8$ \\
 & OFT & 6.0 & $-0.1$ & \cellcolor{gainpos!14}$+3.0$ & \cellcolor{gainpos!14}$+2.9$ & $+1.8$ & $+1.4$ & $+1.6$ & \cellcolor{gainpos!30}$+7.4$ & \cellcolor{gainpos!30}$+12.0$ & \cellcolor{gainpos!52}$+22.9$ \\
 & NEO-VLA & 9.0 & $-2.5$ & $+1.5$ & \cellcolor{gainneg!14}$-2.9$ & \cellcolor{gainpos!14}$+4.4$ & \cellcolor{gainpos!30}$+8.0$ & \cellcolor{gainpos!52}$+25.6$ & \cellcolor{gainpos!30}$+11.4$ & \cellcolor{gainpos!30}$+14.0$ & \cellcolor{gainpos!52}$+48.8$ \\
\midrule
\multirow{4}{*}{\rotatebox[origin=c]{90}{\footnotesize RoboCasa365}} & \piFive & 62.0 & $-0.9$ & $+2.7$ & $+1.3$ & $-0.5$ & $+1.7$ & \cellcolor{gainpos!14}$+5.8$ & $+2.2$ & \cellcolor{gainpos!14}$+7.3$ & \cellcolor{gainpos!14}$+5.3$ \\
 & GR00T & 39.5 & $-0.3$ & $+3.3$ & $-0.3$ & $-0.2$ & $+3.1$ & \cellcolor{gainpos!14}$+6.7$ & $+3.4$ & \cellcolor{gainpos!14}$+6.7$ & \cellcolor{gainpos!30}$+11.3$ \\
 & Hy-VLA & 26.2 & $+0.2$ & $+3.0$ & \cellcolor{gainpos!14}$+3.8$ & $+2.8$ & \cellcolor{gainpos!14}$+4.7$ & \cellcolor{gainpos!30}$+7.8$ & $+2.3$ & \cellcolor{gainpos!30}$+11.6$ & \cellcolor{gainpos!52}$+19.1$ \\
 & NEO-VLA & 49.2 & $-0.5$ & $+3.0$ & $+0.5$ & \cellcolor{gainpos!14}$+4.7$ & $+3.3$ & $+3.6$ & \cellcolor{gainpos!14}$+4.5$ & \cellcolor{gainpos!14}$+3.9$ & \cellcolor{gainpos!30}$+8.6$ \\
\bottomrule
\end{tabular}\end{cvlafit}
\end{table}

\begin{figure}[!b]
\centering
\includegraphics[width=0.92\textwidth]{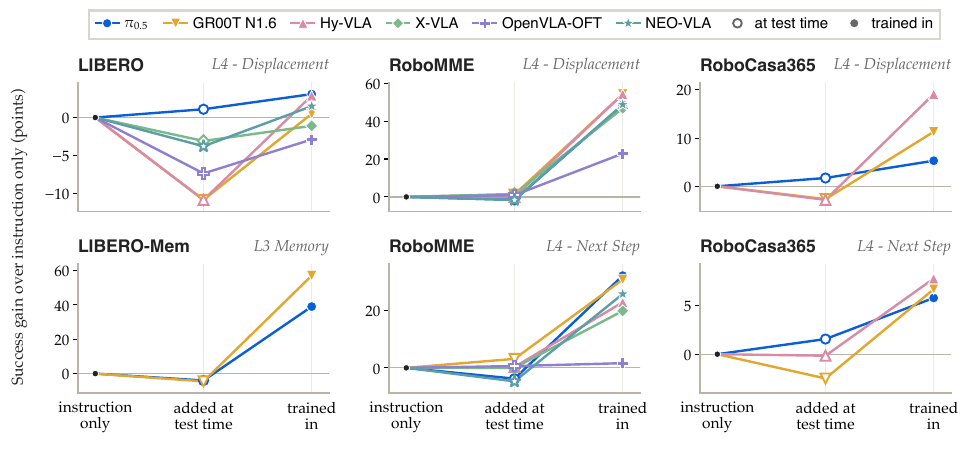}
\caption{\textbf{Adding context at test time vs.\ during training.} Success gain in points over each family's instruction-only baseline for context added at test time (hollow) versus trained in (filled).}
\label{fig:testtime}
\label{tab:testtime}
\end{figure}

\label{sec:inference}
\smallskip\noindent\textbf{Untrained context yields no gain at test time.}
The most direct way to use planner context is to add it at inference without retraining the policy.
When instruction-only policies receive extra context at test time (\cref{fig:testtime}), success rises by at most 3.1 points across all families and texts, and \emph{L4 - Displacement} on LIBERO lowers success in five of six families by up to 10.9 points.
Post-training with the same texts adds up to $+57.0$ points.

\label{sec:training}
\smallskip\noindent\textbf{Gains come from hidden history or unresolved actions, not visible details.}
\cref{tab:main} reports policies post-trained with each single content sub-type, revealing a clean split by what the policy cannot obtain from its own inputs.
Restating visible scene details (\LPer{} and \LKno{}) adds at most $+3.8$ points across all benchmarks, including RoboMME and RoboCasa365 where baselines are far from saturated; this rules out ceiling effects and shows that visible text fails because it duplicates the camera view.

By contrast, \LMem{} tracks partial observability directly: it delivers large gains where past events are hidden from the current frame (up to $+29.4$ points on RoboMME and $+57.0$ on LIBERO-Mem), yet barely moves where completed changes remain visible (within $-4.8$ to $+3.1$ on LIBERO and at most $+4.7$ on RoboCasa365).
\LPre{} instead bridges planning and control gaps: specifying the next step or 3D displacement bypasses both memory recall and multi-step decision-making, lifting five families by up to $+54.3$ points on RoboMME and up to $+19.1$ on RoboCasa365.
Two families depart from these trends: NEO-VLA does not gain on LIBERO-Mem, and OpenVLA-OFT, the only family without a dedicated action expert, gains roughly half as much from \emph{L4 - Displacement} on RoboMME.
We analyze these task- and family-level patterns below and probe the underlying architectural differences in \cref{sec:exp-probing}.

\begin{figure}[t]
\centering
\includegraphics[width=\textwidth]{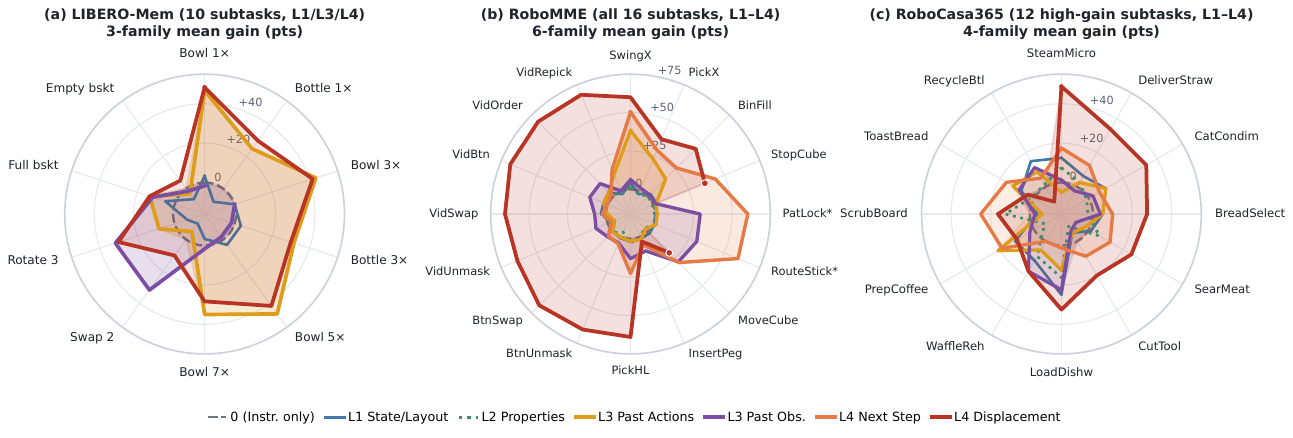}
\caption{\textbf{Per-subtask paired gain profiles across L1--L4 contexts.} Dashed inner circle: instruction-only baseline (0 gain); polygons: all-family mean post-training gain (points) on (a) all 10 LIBERO-Mem subtasks (3-family mean), (b) all 16 RoboMME subtasks (6-family mean; red displacement curve breaks where omitted on \texttt{PatLock*} and \texttt{RouteStick*}), and (c) the 12 highest-gain RoboCasa365 subtasks (4-family mean).}
\label{fig:subtask-radar}
\end{figure}

\smallskip\noindent\textbf{Effective context matches the missing task variable, not task difficulty.}
\cref{fig:subtask-radar} decomposes the benchmark averages of \cref{tab:main} by subtask (\cref{app:per-task}).
Gains are not simply larger on low-baseline tasks: \texttt{DeliverStraw} and \texttt{PackIdenticalLunches} share the same instruction-only baseline on RoboCasa365 yet differ by more than 30 points under \emph{L4 - Displacement}.
Instead, each effective sub-type supplies a distinct latent variable missing from the current frame, producing a clean double dissociation across benchmarks: \emph{L3 - Past Actions} acts as an event counter that unlocks put-back tasks on LIBERO-Mem (\cref{fig:subtask-radar}a) and counting tasks on RoboMME (\cref{fig:subtask-radar}b), whereas \emph{L3 - Past Observations} restores hidden object identity and layout to unlock swap tasks on LIBERO-Mem, routing and relocation tasks (\texttt{PatternLock}, \texttt{MoveCube}) on RoboMME, and out-of-view placement (\texttt{LoadDishwasher}) on RoboCasa365 (\cref{fig:subtask-radar}c).
On LIBERO-Mem, both \piFive{} and GR00T gain more from past actions on put-back tasks and more from past observations on swap and rotation tasks (\cref{tab:iv-data-libero}).

\smallskip\noindent\textbf{Explicit action guidance beats recalled observations, but shifts the burden onto the planner.}
Among single-field contexts, \emph{L4 - Displacement} has the broadest reach: on RoboMME's eight occlusion and video target-selection tasks, six-family mean success reaches 80.9\% with \emph{L4 - Displacement} versus only 22.2\% with \emph{L3 - Past Observations}.
This gap reflects where reasoning happens: given \emph{L3 - Past Observations}, the policy must still parse the recalled text, re-localize the target in the image, and plan a reach, whereas \emph{L4 - Displacement} offloads that entire cross-modal chain onto the planner and hands the action head direct action guidance as a 3D target vector.
The same property defines its boundary: a single 3D offset cannot represent multi-waypoint routing (\texttt{PatternLock}, \texttt{RouteStick}), where symbolic \emph{L4 - Next Step} dominates, or multi-stage contact (\texttt{InsertPeg}), which requires combined memory and prediction.
This sets up a central dual-system trade-off: fine-grained action guidance is easiest for the VLA to consume, yet hardest for a real VLM planner to predict accurately.

\smallskip\noindent\textbf{Action guidance yields consistent gains, whereas memory diverges across architectures.}
Across the 14 RoboMME tasks where displacement applies, median pairwise rank correlation across the six VLA families reaches $\rho = 0.66$ for \emph{L4 - Displacement} versus only $\rho = 0.18$ for \emph{L3 - Past Observations} (\cref{app:per-task}).
This asymmetry reflects the abstraction level of the mapping each text demands.
Translating an explicit 3D displacement vector into end-effector deltas is a direct, low-abstraction mapping that all families learn in the same task order, even when OpenVLA-OFT captures roughly half the amplitude of flow-matching and diffusion policies.
Converting abstract \emph{L3 - Past Observations} into the right action instead requires sustained visual-language binding across the backbone and action head, which succeeds broadly only in a few architectures, notably \piFive on RoboMME and both \piFive and GR00T on LIBERO-Mem.
We examine how each architecture routes these signals internally in \cref{sec:exp-probing}.

\smallskip\noindent\textbf{How well does text-level information predict gains?}
Before policy training, we can measure \ic from text. Its rank correlation with success gain is 0.76 across 146 RoboMME policies and 0.53 on RoboCasa365.
Excluding prediction content reduces the RoboMME correlation to 0.28 and reverses its sign on RoboCasa365 (\cref{app:info-tokens}).
Because \ic scores text without the image, it also separates visual redundancy from complementarity: \emph{L1 - State, Layout, Robot} carries 0.63 nats in text by listing visible object locations yet adds almost no gain once the cameras are present, whereas \emph{L3 - Past Observations} carries only 0.09 nats on its own, since recalled events specify an action only when grounded in the current image, yet unlocks large gains in trained policies (\cref{app:ic}).
Pairing this pre-training text readout with feature-level probing inside trained policies (\cref{sec:exp-probing}) lets us test directly how VLAs encode both redundant and complementary text alongside camera observations.

\takeaway{Tell the action model what it cannot see or infer, and train it in.}{%
Text that restates the visible scene adds at most 3.8 points, whereas hidden history adds up to 57.0 and next-action prediction up to 54.3; which field helps depends on the variable each task hides, and only once the policy is trained with the text.}

\subsection{Where Does Context Go Inside a VLA?}
\label{sec:vl}
\label{sec:exp-probing}

The black-box results and text-level readouts in \cref{sec:exp-main} leave two open questions: first, does \LPer{} fail to help despite carrying 0.63 nats because VLAs ignore it, or because they encode it redundantly with vision? Second, why do identical \LMem{} and \LPre{} texts produce sharply different gains across VLA architectures?
Feature-level probing directly answers both.

\begin{figure}[t]
\centering
\includegraphics[width=1\textwidth]{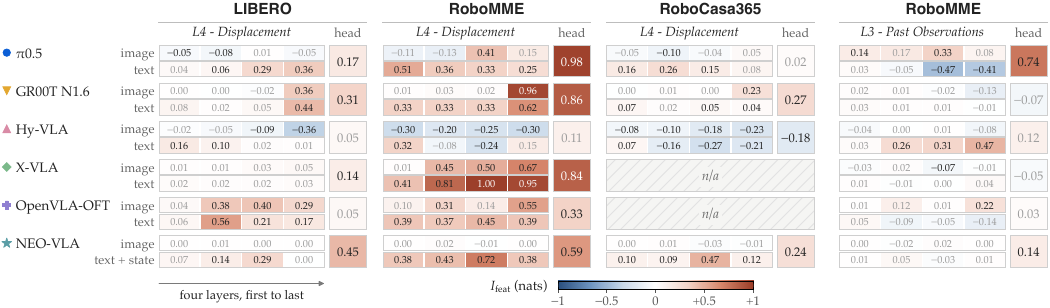}
\caption{\textbf{Feature-level readouts.} \ifeat for each family as two strips over four depths of the backbone, image tokens above and text tokens below, and a square for the action-head input; every cell carries its value.
Groups: \emph{L4 - Displacement} on three benchmarks and \emph{L3 - Past Observations} on RoboMME. A value in grey has an interval that includes 0. n/a: no usable policy.}
\label{fig:probe-results}
\end{figure}

\label{sec:relations}
\label{sec:whichpart}
\smallskip\noindent\textbf{Every backbone encodes trained context, including zero-gain perception text.}
As illustrated in \cref{fig:probe-results}, with \emph{L4 - Displacement} on RoboMME, first-layer text tokens carry 0.32 to 0.51 nats of \ifeat across all six families, showing that every backbone reads trained text early in the network.
Crucially, readable information does not guarantee execution gain~\cite{elazar2021amnesic}: \emph{L1 - State, Layout, Robot} reaches the GR00T action-head input at 0.25 nats on RoboMME, yet no family gains more than 3.0 points.
This rules out the hypothesis that VLAs ignore perception text and confirms that \LPer{} fails not because the model misses it, but because camera images already provide the same decision information.

\smallskip\noindent\textbf{Gains across families track how much context survives to the action head.}
Whether an architecture benefits from context depends on how much signal survives across the interface from the backbone to action generation (\cref{fig:arch}).
Under \emph{L4 - Displacement}, four families with dedicated flow or diffusion action experts (\piFive, GR00T, X-VLA, and NEO-VLA) decode 0.59 to 0.98 nats at the action-head input, matching their $+46.8$ to $+54.3$ point gains in \cref{tab:main}.
By contrast, OpenVLA-OFT encodes up to 0.55 nats inside its backbone yet retains only 0.33 nats at its action-head input (and drops from 0.56 to 0.05 nats on LIBERO; \cref{app:layers}), receiving roughly half the gain ($+22.9$).
We hypothesize that reading actions directly from LoRA-adapted tokens in the VLA's VLM backbone without a dedicated multi-layer action expert incurs greater feature-level loss of context before action prediction, whereas a separate denoising expert can repeatedly attend to the backbone's context representations.
Hy-VLA already carries action information in early visual features from six frames. Its action-head readout adds only 0.11 nats despite a 54.3-point gain.
A policy can even benefit when the probe detects no additional information, as for \piFive{} with a frozen backbone on RoboMME (\cref{app:layers}).

\label{sec:attention}
\smallskip\noindent\textbf{Architectural design shapes token routing, memory use, and format sensitivity.}
Consistent with \cref{fig:arch}, action-expert families route context through two distinct backbone pathways that both carry explicit guidance effectively.
Single-layer conditioning families (GR00T, X-VLA) fuse context into image tokens before the action head, reaching 0.96 nats in GR00T's deepest image tokens under RoboMME \emph{L4 - Displacement}.
Layer-wise attention families instead retain context primarily in text tokens, reaching 0.72 nats in NEO-VLA, whose images-first causal mask prevents image tokens from attending to text and leaves image-token readouts near zero.
Under \emph{L3 - Past Observations}, where the VLA itself must reason from recalled facts and the current view to infer the next action, five of six families, spanning both single-layer interfaces and causally masked layer-wise models (Hy-VLA, NEO-VLA), stay at or below 0.14 nats at the action head ($+1.4$ to $+12.6$ points), whereas only \piFive reaches 0.74 nats ($+29.4$).
Finally, trained text reshapes action-head inputs even when it brings no task gain: in \piFive, whose action expert reads all prefix tokens at every layer, even task-unrelated text shifts the action-head readout by 0.49 nats.
Because the action module adapts to the presence of trained text regardless of utility, removing or reformatting it at deployment can still disrupt execution, as we test next.

\takeaway{Complete the reasoning in the planner; pass explicit action guidance rather than raw memory.}{%
Every VLA's backbone reads trained text early, confirming that visible text fails from redundancy rather than neglect, yet most VLAs struggle to reason internally from descriptive history (\LMem{}) to actions, losing the signal before the action head ($\le 0.14$ nats in five of six families, versus $0.74$ in \piFive). Translating memory into explicit next-action guidance (\LPre{}) in the planner preserves signal to the action head across architectures.}

\subsection{How Do Format, Data Scale, and Training Matter?}
\label{sec:exp-info}
\label{sec:exp-interventions}

Having established what content helps and how models encode it, we separate content from format, demonstration scale, and training-format dependence.

\begin{figure}[t]
\centering
\includegraphics[width=\textwidth]{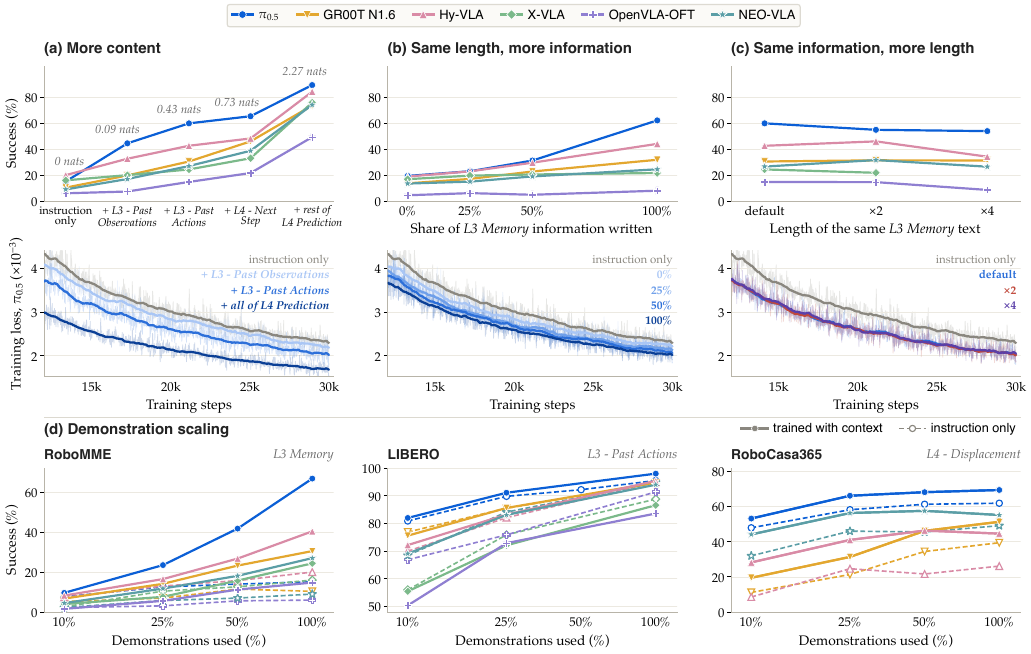}
\caption{\textbf{Scaling information, text length, and training demonstrations.} \textbf{(a--c)} RoboMME success across six families (top) and \piFive training loss (middle, instruction-only in grey) for (a) cumulative content labelled with \ic, (b) 0 to 100\% of \LMem{} at fixed length, and (c) \LMem{} at 1$\times$, 2$\times$, and 4$\times$ length. \textbf{(d)} Success across demonstration shares trained with context (solid) versus instruction only (dashed) on RoboMME (\LMem{}), LIBERO (\emph{L3 - Past Actions}), and RoboCasa365 (\emph{L4 - Displacement}).}
\label{fig:info-gain}
\label{fig:controls-main}
\label{fig:data}
\end{figure}

\smallskip\noindent\textbf{More information raises success, longer text does not.}
Across trained RoboMME policies, success gain tracks \ic rather than token count (\cref{app:info-tokens}).
Adding content step by step on RoboMME lifts success across all families while lowering training loss (\cref{fig:info-gain}a), and two matched controls separate information from length (\cref{fig:info-gain}b, c): at a fixed length of roughly 74 tokens, raising the share of \LMem{} information from 0\% to 100\% steadily lifts success and lowers training loss; holding content fixed, 2$\times$ and 4$\times$ meaning-preserving rewrites yield no consistent gain across all four benchmarks ($-8.4$ to $+1$ point at 4$\times$), and the three RoboMME training loss curves coincide.
Padding with task-unrelated sentences helps only GR00T and NEO-VLA (\cref{tab:reliance}).
For both, replacing the passage at test time with an equal-length placeholder hurts more than removing it. Preserving length alone cannot explain the gain (\cref{tab:padsplit}).

\begin{table}[t]
\centering
\caption{\textbf{Format effects and policy reliance by family.} \textbf{Left, RoboMME.} Change in points from the default format. Precision varies how the next step names targets. Length and structure modify natural-language memory. A dash marks an untrained condition. \textbf{Right.} On RoboMME, \emph{Gain} compares memory and instruction only on 800 episodes. \emph{Removed} compares 320 episodes without memory to all 800 baseline episodes (paired results in \cref{tab:removed}). \emph{Follows} is the percentage of decidable first choices following a counterfactual. On LIBERO, we remove status text or change its format relative to matched text. \emph{No images} gives the share of the vision loss recovered by displacement (0 for OFT).}
\label{tab:reliance}
\footnotesize
\setlength{\tabcolsep}{3.0pt}
\renewcommand{\arraystretch}{1.12}
\begin{cvlafit}\begin{tabular}{@{}lccccccc@{\hspace{10pt}}cccccc@{}}
\toprule
 & \multicolumn{7}{c}{\textbf{Format, trained in (RoboMME)}} & \multicolumn{6}{c}{\textbf{Test-time reliance}} \\
\cmidrule(lr){2-8}\cmidrule(l){9-14}
 & \multicolumn{2}{c}{Precision ({\scriptsize L4})} & \multicolumn{3}{c}{Length ({\scriptsize L3})} & \multicolumn{2}{c}{Structure ({\scriptsize L3})} & \multicolumn{3}{c}{RoboMME ({\scriptsize L3 Mem.})} & \multicolumn{3}{c}{LIBERO ({\scriptsize Status / L4})} \\
\cmidrule(lr){2-3}\cmidrule(lr){4-6}\cmidrule(lr){7-8}\cmidrule(lr){9-11}\cmidrule(l){12-14}
Family & Ordinals & Coord. & $\times2$ & $\times4$ & Padded & JSON & Code & Gain & \makecell[b]{Removed\\[-2pt]{\scriptsize(vs.\ base)}} & \makecell[b]{Follows\\[-2pt](\%)} & \makecell[b]{Removed\\[-2pt]{\scriptsize(status)}} & \makecell[b]{Cross-\\[-2pt]format} & \makecell[b]{No images\\[-2pt](\%)} \\
\midrule
\piFive & \cellcolor{gainpos!30}$+13.5$ & \cellcolor{gainpos!52}$+29.6$ & \cellcolor{gainneg!14}$-5.0$ & \cellcolor{gainneg!30}$-6.0$ & \cellcolor{gainneg!30}$-12.5$ & \cellcolor{gainneg!14}$-5.3$ & $-2.8$ & \cellcolor{gainpos!52}$+48.4$ & \cellcolor{gainneg!30}$-9.5$ & 88 & $-0.4$ & \cellcolor{gainneg!30}$-5.5$ & 77 \\
GR00T & \cellcolor{gainpos!30}$+11.6$ & \cellcolor{gainpos!52}$+22.9$ & $+0.9$ & $+0.8$ & \cellcolor{gainpos!14}$+4.2$ & \cellcolor{gainpos!14}$+3.5$ & $+0.9$ & \cellcolor{gainpos!52}$+21.5$ & \cellcolor{gainneg!14}$-4.8$ & 59 & \cellcolor{gainneg!52}$-17.6$ & \cellcolor{gainneg!52}$-32.0$ & 67 \\
Hy-VLA & \cellcolor{gainpos!52}$+14.5$ & \cellcolor{gainpos!52}$+37.5$ & \cellcolor{gainpos!14}$+3.4$ & \cellcolor{gainneg!30}$-8.4$ & $-2.4$ & $+0.6$ & $+0.7$ & \cellcolor{gainpos!52}$+23.1$ & $-2.5$ & 49 & \cellcolor{gainneg!52}$-19.9$ & \cellcolor{gainneg!52}$-25.8$ & 80 \\
X-VLA & \cellcolor{gainpos!30}$+7.9$ & \cellcolor{gainpos!14}$+2.9$ & $-2.6$ & \textcolor{black!35}{--} & \textcolor{black!35}{--} & $-2.1$ & $-2.1$ & \cellcolor{gainpos!30}$+9.3$ & $-1.2$ & 38 & \cellcolor{gainneg!14}$-2.6$ & \cellcolor{gainneg!52}$-21.1$ & 57 \\
OFT & \cellcolor{gainpos!52}$+17.9$ & \cellcolor{gainpos!52}$+25.8$ & $-0.1$ & \cellcolor{gainneg!30}$-6.1$ & \cellcolor{gainneg!30}$-7.6$ & \cellcolor{gainpos!14}$+3.7$ & $+1.2$ & \cellcolor{gainpos!14}$+5.7$ & $-2.2$ & 35 & \cellcolor{gainneg!52}$-90.7$ & \cellcolor{gainneg!52}$-42.3$ & 0 \\
NEO-VLA & \cellcolor{gainpos!30}$+11.3$ & \cellcolor{gainpos!52}$+33.1$ & \cellcolor{gainpos!14}$+5.0$ & $-0.1$ & \cellcolor{gainpos!52}$+21.0$ & $-1.6$ & $-1.0$ & \cellcolor{gainpos!52}$+18.0$ & $-2.4$ & 49 & \cellcolor{gainneg!14}$-5.1$ & \cellcolor{gainneg!30}$-10.6$ & 82 \\
\bottomrule
\end{tabular}\end{cvlafit}
\end{table}

\label{sec:form}
\label{sec:minimal}
\smallskip\noindent\textbf{Changing format alone adds nothing; precision helps only when it disambiguates targets.}
When training and evaluation share the same structure, JSON and code offer no consistent advantage over plain natural language on either RoboMME (\cref{tab:reliance}) or RoboCasa365 (within 1.3 points).
Format matters only along precision, which changes task information: for \emph{L4 - Next Step} on RoboMME, ordinals beat object names across all six families and coordinates add further gains in five (\cref{tab:reliance}).
By contrast, changing the precision of visually observable content shifts success by at most 2.8 points, and on \emph{L3 - Past Observations}, image quadrants beat coordinates in GR00T and Hy-VLA whereas \piFive prefers coordinates.

\label{sec:exp-data}
\smallskip\noindent\textbf{More demonstrations do not replace unobserved information.}
\cref{fig:info-gain}d scales demonstrations from 10\% to 100\%.
On RoboMME, the gain from \LMem{} widens rather than shrinks with more data (up to 51.6 points at 100\%), matching the full-data instruction-only baseline with 2$\times$ to 7$\times$ fewer demonstrations.
On fully observable LIBERO, \emph{L3 - Past Actions} adds nothing at any data share, whereas on RoboCasa365, \emph{L4 - Displacement} maintains a steady advantage across all data shares.

\label{sec:reliance}
\smallskip\noindent\textbf{Trained policies follow helpful context, dropping sharply and even below baseline when it is wrong or missing.}
When counterfactual memory names another valid target, \piFive{} follows it on 88\% of decidable first choices (\cref{tab:reliance}).
On the same 280 episodes, success falls 15.9 points below instruction only. With memory removed, \piFive{} and GR00T fall 9.9 and 4.0 points below instruction only on 320 paired episodes (\cref{tab:removed}).
When camera images are removed on LIBERO, status text stays at or below 1.6\% success, whereas \emph{L4 - Displacement} recovers 57\% to 82\% of lost success across five families.
Helpful context thus demands accuracy at deployment.

\smallskip\noindent\textbf{Even zero-gain context locks policies into training-format reliance.}
Conversely, redundant text offers no upside when correct yet still creates fragility.
On LIBERO, status text brings zero in-distribution gain, yet removing it at test time drops OpenVLA-OFT by 90.7 points and both Hy-VLA and GR00T by nearly 20 points (\cref{tab:reliance}).
Evaluated across natural language, JSON, and code, 64 of 66 cross-format cells fall below their training format, losing 5.5 to 42.3 points on average.
Utility and reliance thus diverge: fields that add nothing to success still bind the policy to their presence and format, setting up a direct failure mode once paired with an imperfect planner.

\takeaway{Write short, plain text and drop zero-gain fields; redundant context is a net liability.}{%
Gains follow new action-relevant information rather than 2--4$\times$ rewrites, JSON or code formatting, or data scaling, and higher precision helps only where it disambiguates targets. Yet even zero-gain text locks policies into strong format reliance (64 of 66 cross-format cells drop, and removal costs over 17 points in three families) while raising planner error rates at deployment (\cref{sec:scheme}).}

\section{Closing the Loop with a VLM Planner}
\label{sec:scheme}

In practice, textual context comes from a learned VLM planner rather than simulator ground truth.
Combining the properties established in \cref{sec:experiments}, a dual-process system must reconcile strong policy dependence on trained text with inevitable planner errors.
We annotate training demonstrations across the three benchmarks using rule-based generators and fine-tune Qwen3.5-9B and Qwen3.5-27B~\cite{qwen35} as planners.
Each planner is then rolled out sequentially over the training demonstrations from its own preceding output, and the VLA is post-trained on the resulting context while reusing the instruction-only demonstrations and action labels.
At deployment, the planner periodically updates context from the task instruction, recent camera views, and its own prior output.

\begin{table}[t]
\centering
\caption{\textbf{Closed-loop evaluation with a VLM planner.} Success (\%) and change $\Delta$ in points from the instruction-only baseline in each batch. Panels (a) and (b) cover seven RoboMME tasks, 350 episodes per row. For a same-batch comparison of 9B and 27B in (a), see \cref{tab:loop-robomme}b. Panel (c) covers 78 LIBERO-Plus rephrasings with code. Policies in (b) and (c) train on ground truth.}
\label{tab:loop}
\footnotesize
\setlength{\tabcolsep}{3pt}
\renewcommand{\arraystretch}{0.9}
\begin{cvlafit}\begin{tabular}{@{}lcc|cc@{}}
\toprule
\textbf{System} & \textbf{\piFive} & $\boldsymbol{\Delta}$ & \textbf{GR00T} & $\boldsymbol{\Delta}$ \\
\midrule
\multicolumn{5}{@{}l}{\textbf{(a) RoboMME, full context}} \\
Instruction only (9B batch) & 17.1 &  & 9.7 &  \\
\hspace{0.5em}+ Qwen3.5-9B, trained on ground truth & 15.4 & \textcolor{gainneg}{\textbf{\textminus1.7}} & 1.4 & \textcolor{gainneg}{\textbf{\textminus8.3}} \\
\hspace{0.5em}+ Qwen3.5-9B, trained on its text & 52.0 & \textcolor{gainpos}{\textbf{+34.9}} & 25.1 & \textcolor{gainpos}{\textbf{+15.4}} \\
\addlinespace[1pt]
Instruction only (joint batch) & 15.7 &  & 8.6 &  \\
\hspace{0.5em}+ Qwen3.5-27B, trained on its text & 50.0 & \textcolor{gainpos}{\textbf{+34.3}} & 29.4 & \textcolor{gainpos}{\textbf{+20.9}} \\
\midrule
\multicolumn{5}{@{}l}{\textbf{(b) RoboMME, next step only}} \\
Instruction-only policy & 16.3 &  & 8.3 &  \\
\hspace{0.5em}+ Qwen3.5-9B & 32.9 & \textcolor{gainpos}{\textbf{+16.6}} & 28.9 & \textcolor{gainpos}{\textbf{+20.6}} \\
\hspace{0.5em}+ Qwen3.5-27B & 25.4 & \textcolor{gainpos}{\textbf{+9.1}} & 24.9 & \textcolor{gainpos}{\textbf{+16.6}} \\
\hspace{0.5em}+ ground-truth next step & 45.7 & \textcolor{gainpos}{\textbf{+29.4}} & 46.9 & \textcolor{gainpos}{\textbf{+38.6}} \\
\midrule
\multicolumn{5}{@{}l}{\textbf{(c) LIBERO-Plus, status in code format}} \\
Instruction-only policy & 83.3 &  & 70.5 &  \\
\hspace{0.5em}+ Qwen3.5-9B & 98.7 & \textcolor{gainpos}{\textbf{+15.4}} & 82.1 & \textcolor{gainpos}{\textbf{+11.6}} \\
\hspace{0.5em}+ Qwen3.5-27B & 100.0 & \textcolor{gainpos}{\textbf{+16.7}} & 91.0 & \textcolor{gainpos}{\textbf{+20.5}} \\
\bottomrule
\end{tabular}\end{cvlafit}
\vspace{-4pt}
\end{table}

\label{sec:writer}
\smallskip\noindent\textbf{Planners follow the format but often repeat content errors.}
With a ground-truth previous block, both planners follow the training format on all 200 held-out samples.
When 9B instead reads its own previous output on RoboMME, it matches the current subgoal and progress fields in 76\% to 92\% of calls, memory in 43\% and displacement in 28\% (\cref{tab:planner-acc}).
After an incorrect next-step prediction, 9B and 27B remain wrong at the next call in 95\% and 96\% of cases, respectively (\cref{app:planner-persistence}).

\smallskip\noindent\textbf{Training on planner output improves execution with full context.}
On seven RoboMME tasks (\cref{tab:loop}a), both policies trained on ground truth score below instruction only with 9B.
Training on the deployed planner's outputs raises success by 15.4 to 34.9 points over instruction only.
The advantage over ground-truth training persists when we switch planner sizes at deployment (\cref{tab:loop-robomme}b).
On RoboCasa365, training on planner output closes most of a roughly 28-point deficit but gives no clear gain over instruction only (\cref{tab:loop-other}).

\smallskip\noindent\textbf{Larger planners do not consistently improve execution.}
When the policy receives only the current subgoal and instruction, training on ground-truth subgoals already yields gains with either planner (\cref{tab:loop}b). Moving from 9B to 27B lowers success by 4.0 to 7.5 points in this setting.
With full context, correcting geometry fields also improves the planner's subsequent stage predictions (\cref{tab:lines-loop}c). Both the policy and planner receive the corrections, so these gains reflect the whole closed loop.
On LIBERO-Plus, 27B matches or exceeds 9B with code (\cref{tab:loop}c), where structured predicates replace the rephrased instruction (\cref{app:code-style}).

\takeaway{Match VLA training to the context the planner provides.}{%
On seven RoboMME tasks, both policies benefit from training on full planner outputs with either planner. When the policy receives just the current subgoal, it can benefit from either planner even after training on ground-truth subgoals.}

\section{Conclusion}
\label{sec:conclusion}

We studied what a high-level planner should pass across the text interface to a low-level VLA policy, disentangling context content, phrasing, length, and training distribution across six VLA families and three benchmarks.
Our experiments establish four empirical rules: context takes effect only when trained into the policy, gains come from supplying unobserved history or unresolved next actions rather than restating visible details, redundant text is not free because even zero-gain context locks policies into format dependence while raising planner error rates, and training on planner outputs improves execution with full context on the seven RoboMME tasks tested. When the planner passes only the current subgoal alongside the instruction, policies trained on ground-truth subgoals also benefit.
Together, these findings turn planner-to-VLA interface design from ad-hoc prompting into a principled recipe: tell the action model only what it cannot see or infer on its own, keep it concise, and align training with the deployed planner's distribution.

\clearpage

\bibliographystyle{plainnat}
\bibliography{main}

\clearpage
\appendix
\crefalias{section}{appendix}
\crefalias{subsection}{subappendix}
\crefalias{subsubsection}{subappendix}
\setcounter{topnumber}{4}
\renewcommand{\topfraction}{0.92}
\addtocontents{toc}{\protect\setcounter{tocdepth}{2}}
\setcounter{tocdepth}{2}
{\sffamily\bfseries\fontsize{17}{21}\selectfont\color{cvlaaccent}Appendix\par}
\vspace{2pt}
\appendixcontents

\section{Context Taxonomy}
\label{app:taxonomy}
This section gives the full definitions of the context levels and sub-types of \cref{sec:context}.

\begin{table}[!tp]
\centering
\caption{\textbf{Sub-types of the four levels}, each with its definition and an example copied from the texts of \cref{tab:samples}.}
\label{tab:fields}
\small
\setlength{\tabcolsep}{4pt}
\begin{cvlafit}\begin{tabular}{@{}ll>{\raggedright\arraybackslash}p{0.43\textwidth}>{\raggedright\arraybackslash\ttfamily\footnotesize}p{0.29\textwidth}@{}}
\toprule
Level & Sub-type & What the text states & \multicolumn{1}{l}{\rmfamily\small Example} \\
\midrule
\LPer & Appearance & what each object looks like (color; plus shape and material; plus pose and state) & a white and black bowl; a white and red plate \\
 & Object state & the current state of objects (pressed or not, open or closed, held or not) & the toaster oven door is closed \\
 & Spatial layout & where the objects are (names, image quadrants or coordinates) & the black bowl is right of the plate \\
 & Robot state & the robot itself (gripper position, open or closed) & the gripper is closed, holding the black bowl \\
\addlinespace
\LKno & Object properties & commonsense properties of a visible object (\eg whether it can go in the microwave) & the plate is washable and microwavable \\
\addlinespace
\LMem & Past actions & how far the task has got: which steps are done, how many repetitions & pressed 2 buttons \\
 & Past observations & what was seen earlier and is no longer visible (where an object was hidden, which object was highlighted) & the blue cube was hidden under the container now at \char60{}90, 166\char62{} \\
 & Demonstration & what the opening demonstration video showed (4 imitation tasks) & -- \\
\addlinespace
\LPre & Next step & the sub-task to carry out now (object by name, ordinal or coordinates) & pick up the container that hides the blue cube \\
 & Remaining steps & the sub-tasks that follow & put down the container, then pick up the container that hides the green cube \\
 & Motion direction & the direction of the next motion & move above it, then lower the gripper \\
 & Displacement & the offset to the next grasp or release point (centimetres, or coarse directions) & move 4 cm forward and 14 cm down \\
\bottomrule
\end{tabular}\end{cvlafit}
\end{table}

\begin{table}[!tp]
\centering
\caption{\textbf{What each policy reads}: the instruction and the context appended to it on one training frame per benchmark, copied from the training text. After each text: prompt length in tokens, and \ic{} in nats where measured separately. Angle brackets are pixel coordinates.}
\label{tab:samples}
\footnotesize
\setlength{\tabcolsep}{4pt}
\begin{cvlafit}\begin{tabular}{@{}>{\raggedright\arraybackslash}p{0.108\textwidth}*{3}{>{\raggedright\arraybackslash\ttfamily\scriptsize}p{0.280\textwidth}}@{}}
\toprule
Sub-type & \multicolumn{1}{l}{\rmfamily\footnotesize LIBERO} & \multicolumn{1}{l}{\rmfamily\footnotesize RoboMME} & \multicolumn{1}{l}{\rmfamily\footnotesize RoboCasa365} \\
\midrule
Instruction & pick up the black bowl on the cookie box and place it on the plate & first press both buttons on the table, then pick up the container hiding the blue cube, finally pick up another container hiding the green cube & Pick up the kebab skewer and baguette bread, and place them inside the toaster oven. Close the toaster oven door and start by setting the timer. \\
\midrule
Instruction only & {\rmfamily\itshape none} {\rmfamily\scriptsize (15 tokens)} & {\rmfamily\itshape none} {\rmfamily\scriptsize (27 tokens)} & {\rmfamily\itshape none} {\rmfamily\scriptsize (30 tokens)} \\
\addlinespace
Appearance & Objects: a white and black bowl; a white and red plate. {\rmfamily\scriptsize (30 tokens, \ic{}~$=$~0.02)} & objects: two white and gray buttons; three white containers; a blue cube; a green cube; a red cube {\rmfamily\scriptsize (51 tokens, \ic{}~$=$~0.02)} & Objects: the white plate; the red and green kebab skewer; the brown and yellow baguette; the beige toaster oven. {\rmfamily\scriptsize (55 tokens)} \\
State, layout, robot & layout: the black bowl is right of the plate\newline robot: the gripper is closed, holding the black bowl {\rmfamily\scriptsize (39 tokens)} & status: the button at \char60{}63, 105\char62{} is not pressed; the button at \char60{}65, 146\char62{} is not pressed; the containers at \char60{}93, 92\char62{}, \char60{}95, 130\char62{} and \char60{}90, 166\char62{} are on the table\newline layout: the buttons are at \char60{}63, 105\char62{} and \char60{}65, 146\char62{}; the containers are at \char60{}93, 92\char62{}, \char60{}95, 130\char62{} and \char60{}90, 166\char62{}\newline robot: the gripper is open; the gripper is at x=0.55, y=0.12, z=0.19 m {\rmfamily\scriptsize (188 tokens, \ic{}~$=$~0.63)} & status: the toaster oven door is closed; the toaster oven rack is in; the toaster oven is off\newline layout: the plate is on the counter, at the bottom left\newline robot: the gripper is open {\rmfamily\scriptsize (74 tokens, \ic{}~$=$~0.01)} \\
\addlinespace
Object properties & Properties: the bowl can hold food, can be filled and emptied; the plate holds food for eating, can be loaded and emptied. {\rmfamily\scriptsize (43 tokens, \ic{}~$=$~0.01)} & properties: the button is a pressable mechanical control that can be pressed to trigger an action; the container is a hollow vessel that can hold or cover objects; the cube is a rigid solid block that can be grasped and stacked {\rmfamily\scriptsize (73 tokens, \ic{}~$=$~0.03)} & Object properties: the plate is washable and microwavable; the kebab skewer is not washable and microwavable; the baguette is not washable and not microwavable. {\rmfamily\scriptsize (65 tokens, \ic{}~$=$~0.00)} \\
\addlinespace
Past actions & progress: picked up the black bowl\newline memory: none {\rmfamily\scriptsize (27 tokens, \ic{}~$=$~0.11)} & progress: pressed 2 buttons {\rmfamily\scriptsize (34 tokens, \ic{}~$=$~0.36)} & progress: slid toaster oven rack out; put baguette in toaster oven; put kebab skewer in toaster oven; slid toaster oven rack in; closed toaster oven {\rmfamily\scriptsize (62 tokens, \ic{}~$=$~0.09)} \\
Past observations & Past: the black bowl was at \char60{}188, 118\char62{}. {\rmfamily\scriptsize (33 tokens, \ic{}~$=$~0.09)} & memory: the blue cube was hidden under the container now at \char60{}90, 166\char62{}; the green cube was hidden under the container now at \char60{}93, 92\char62{}; the red cube was hidden under the container now at \char60{}95, 130\char62{} {\rmfamily\scriptsize (86 tokens, \ic{}~$=$~0.09)} & memory: kebab skewer in toaster oven (closed); baguette in toaster oven (closed) {\rmfamily\scriptsize (49 tokens, \ic{}~$=$~0.00)} \\
\addlinespace
Next step & Current step: place the black bowl on the plate. {\rmfamily\scriptsize (27 tokens, \ic{}~$=$~0.10)} & subgoal: pick up the container that hides the blue cube {\rmfamily\scriptsize (40 tokens, \ic{}~$=$~0.57)} & subtask: set the toaster oven timer {\rmfamily\scriptsize (39 tokens, \ic{}~$=$~0.19)} \\
Remaining steps & Remaining plan: the black bowl on the plate. {\rmfamily\scriptsize (26 tokens, \ic{}~$=$~0.10)} & next: put down the container, then pick up the container that hides the green cube {\rmfamily\scriptsize (45 tokens, \ic{}~$=$~0.39)} & remaining plan: start the toaster oven by setting the timer {\rmfamily\scriptsize (42 tokens, \ic{}~$=$~0.11)} \\
Motion direction & action: move to the plate: left, down {\rmfamily\scriptsize (26 tokens, \ic{}~$=$~0.17)} & motion: move above it, then lower the gripper {\rmfamily\scriptsize (39 tokens, \ic{}~$=$~1.12)} & displacement: move forward, right and down {\rmfamily\scriptsize (39 tokens, \ic{}~$=$~0.38)} \\
Displacement & action: move to the plate: 13 cm left, 6 cm down {\rmfamily\scriptsize (33 tokens, \ic{}~$=$~0.22)} & displacement: move 4 cm forward and 14 cm down {\rmfamily\scriptsize (41 tokens, \ic{}~$=$~1.69)} & displacement: move 20 cm forward, 15 cm right and 15 cm down {\rmfamily\scriptsize (51 tokens, \ic{}~$=$~0.78)} \\
\midrule
\multicolumn{4}{@{}l}{LIBERO-Mem, instruction \texttt{\scriptsize pick up the bowl and place it back on the plate} {\scriptsize (11 tokens)}} \\
\multicolumn{4}{@{}>{\raggedright\arraybackslash}p{0.97\textwidth}@{}}{Past actions: {\ttfamily\scriptsize progress: picked up the bowl 1 time {\rmfamily\scriptsize (21 tokens, \ic{}~$=$~0.14)}}} \\
\multicolumn{4}{@{}>{\raggedright\arraybackslash}p{0.97\textwidth}@{}}{Past observations: {\ttfamily\scriptsize memory: the bowl came from the plate now at \char60{}170, 133\char62{} {\rmfamily\scriptsize (32 tokens, \ic{}~$=$~0.16)}}} \\
\multicolumn{4}{@{}>{\raggedright\arraybackslash}p{0.97\textwidth}@{}}{Past actions and observations: {\ttfamily\scriptsize progress: picked up the bowl 1 time\newline memory: the bowl came from the plate now at \char60{}170, 133\char62{} {\rmfamily\scriptsize (42 tokens, \ic{}~$=$~0.23)}}} \\
\bottomrule
\end{tabular}\end{cvlafit}
\end{table}

\begin{table}[!tp]
\centering
\caption{\textbf{Format variants of the same content}, on the RoboMME frame of \cref{tab:samples}. The $\times$4 text is given in full and the padded text in three parts, marked [...]. The padding consists of facts that are true, fixed for the task and unrelated to the episode, and it is cut where the prompt reaches its length. Tokens: length of the whole prompt.}
\label{tab:samples-format}
\footnotesize
\begin{cvlafit}\begin{tabular}{@{}l>{\raggedright\arraybackslash\ttfamily\scriptsize}p{0.70\textwidth}r@{}}
\toprule
Format & \multicolumn{1}{l}{\rmfamily\footnotesize Context appended to the instruction} & Tokens \\
\midrule
Memory text, default & progress: pressed 2 buttons\newline memory: the blue cube was hidden under the container now at \char60{}90, 166\char62{}; the green cube was hidden under the container now at \char60{}93, 92\char62{}; the red cube was hidden under the container now at \char60{}95, 130\char62{} & 93 \\
Memory text, $\times$2 & progress: so far the robot has pressed 2 buttons\newline memory: it is the case that the blue cube was hidden under the container. This is the state as it stands at this point. The container is now at \char60{}90, 166\char62{}; and it is the case that the green cube was hidden under the container. This is the state as it stands at this point. The container is now at \char60{}93, 92\char62{}; and it is the case that the red cube was hidden under the container. This is the state as it stands at this point. The container is now at \char60{}95, 130\char62{} & 160 \\
Memory text, $\times$4 & progress: as of now, it is the case that the robot has pressed 2 buttons\newline memory: it is the case that the blue cube was hidden under the container. As it stands, the container is located at \char60{}90, 166\char62{}. This is the state as it stands at this point. The positioning of the container is as recorded. The hiding of the cube is noted. This is the state as it stands; and also, it is the case that the green cube was hidden under the container. As it stands, the container is located at \char60{}93, 92\char62{}. This is the state as it stands at this point. The positioning of the container is as recorded. The hiding of the cube is noted. This is the state as it stands; and also, it is the case that the red cube was hidden under the container. As it stands, the container is located at \char60{}95, 130\char62{}. This is the state as it stands at this point. The positioning of the container is as recorded. The hiding of the cube is noted. This is the state as it stands & 257 \\
Memory text, padded & progress: pressed 2 buttons\newline memory: the blue cube was hidden under the container now at \char60{}90, 166\char62{}; the green cube was hidden under the container now at \char60{}93, 92\char62{}; the red cube was hidden under the container now at \char60{}95, 130\char62{} ; the robot model is the panda with a wrist camera from the maniskill library; the episode is part of the robomme benchmark; the camera images are sharp and free of blur; the scene contains no liquids; the robot arm is mounted at a fixed height; the simulator advances in small fixed steps; [...] the table is a static object; the physics engine of the simulator is sapien; the objects do not deform when touched; the objects in the scene are simulated as rigid bodies; the table stands on a large flat ground plane; the scene is simulated with the maniskill framework; the simulator advances in small fixed steps; [...] gravity pulls loose objects toward the ground; the gripper fingers are rigid links; the arm is a & 1009 \\
Memory text, JSON & \char123{}\char34{}progress\char34{}:\char34{}pressed 2 buttons\char34{},\char34{}memory\char34{}:\char34{}the blue cube was hidden under the container now at \char60{}90, 166\char62{}; the green cube was hidden under the container now at \char60{}93, 92\char62{}; the red cube was hidden under the container now at \char60{}95, 130\char62{}\char34{}\char125{} & 95 \\
Memory text, code & (:progress \char34{}pressed 2 buttons\char34{}) (:memory \char34{}the blue cube was hidden under the container now at \char60{}90, 166\char62{}; the green cube was hidden under the container now at \char60{}93, 92\char62{}; the red cube was hidden under the container now at \char60{}95, 130\char62{}\char34{}) & 95 \\
Next step, by name & subgoal: pick up the container that hides the blue cube & 40 \\
Next step, by ordinal & subgoal: pick up the container 3rd from the left that hides the blue cube & 46 \\
Next step, by coordinates & subgoal: pick up the container at \char60{}90, 166\char62{} that hides the blue cube & 50 \\
\bottomrule
\end{tabular}\end{cvlafit}
\end{table}

\begin{table}[!tp]
\centering
\caption{\textbf{Status text on LIBERO in natural language and in code style.} Middle frame of the first training demonstration of one task from each of three suites. Each row is the whole prompt, copied from the published text. Tokens: length of the prompt under the \piFive{} tokenizer.}
\label{tab:code-style}
\footnotesize
\begin{cvlafit}\begin{tabular}{@{}ll>{\raggedright\arraybackslash\ttfamily\scriptsize}p{0.66\textwidth}r@{}}
\toprule
Suite & Format & \multicolumn{1}{l}{\rmfamily\footnotesize Prompt} & Tokens \\
\midrule
\multirow{2}{*}{LIBERO-Spatial} & {\rmfamily\footnotesize Natural language} & pick up the black bowl between the plate and the ramekin and place it on the plate. Scene: the black bowl is above the plate. Progress: done - none; remaining - the black bowl on the plate. Holding: nothing. & 48 \\
 & {\rmfamily\footnotesize Code style} & (:instruction (:init (On akita\_black\_bowl\_1 main\_table\_between\_plate\_ramekin\_region)) (:goal (And (On akita\_black\_bowl\_1 plate\_1)))) (:scene (Above akita\_black\_bowl\_1 plate\_1)) (:progress (:done) (:remaining (On akita\_black\_bowl\_1 plate\_1))) (:holding) & 85 \\
\addlinespace
\multirow{2}{*}{LIBERO-Goal} & {\rmfamily\footnotesize Natural language} & open the middle drawer of the cabinet. Scene: the middle drawer is partly open. Progress: done - none; remaining - open the middle drawer. Holding: nothing. & 34 \\
 & {\rmfamily\footnotesize Code style} & (:instruction (:init) (:goal (And (Open wooden\_cabinet\_1\_middle\_region)))) (:scene (PartlyOpen wooden\_cabinet\_1\_middle\_region)) (:progress (:done) (:remaining (Open wooden\_cabinet\_1\_middle\_region))) (:holding) & 58 \\
\addlinespace
\multirow{2}{*}{LIBERO-Long} & {\rmfamily\footnotesize Natural language} & pick up the book and place it in the back compartment of the caddy. Scene: the book is above the back compartment of the caddy. Progress: done - none; remaining - the book in the back compartment of the caddy. Holding: the book. & 51 \\
 & {\rmfamily\footnotesize Code style} & (:instruction (:init) (:goal (And (In black\_book\_1 desk\_caddy\_1\_back\_contain\_region)))) (:scene (Above black\_book\_1 desk\_caddy\_1\_back\_contain\_region)) (:progress (:done) (:remaining (In black\_book\_1 desk\_caddy\_1\_back\_contain\_region))) (:holding black\_book\_1) & 86 \\
\bottomrule
\end{tabular}\end{cvlafit}
\end{table}

\paragraph{Context categories.}
\cref{tab:fields} defines the twelve content sub-types by level.
We assign a text to a level by three questions asked in order.
If it says what to do next, it is \LPre.
Otherwise, if it can be known only from what was observed earlier, it is \LMem.
Otherwise, if it is directly in the current camera images or the robot state, it is \LPer, and if not, it is \LKno.
The main paper trains nine of them alone: \emph{object state}, \emph{spatial layout} and \emph{robot state} are trained together as one text, and \emph{demonstration}, which exists only on the four imitation tasks of RoboMME, is not trained alone.
\cref{tab:samples} illustrates the different context sub-types using the actual texts from one training frame per benchmark.
At the start of each action chunk, the policy receives the task instruction followed by the newly generated context for its sub-type.

\paragraph{Context annotation.}
We annotate every frame of the training demonstrations (see \cref{tab:data} for frame counts by benchmark).
To reconstruct each demonstration, we replay the recorded actions on LIBERO and RoboMME and restore the recorded simulator states frame by frame on LIBERO-Mem and RoboCasa365.
At each frame, we record the positions and states of task objects and fixtures, their visibility and image coordinates, the gripper position and opening, whether the robot is holding an object, and the progress of each sub-task.

For each context sub-type, a rule-based generator converts these records into text, with all field values filled programmatically.
A language model is used only offline to generate fixed descriptions of object appearance (LIBERO and RoboCasa365) and properties (LIBERO and RoboMME).
It also rewrites the templates for lengthened texts without access to the actual field values.

To prevent information leakage, we restrict episode-specific information to what the robot has observed up to the current frame, including observations from previous frames and the opening task video.
For example, in RoboCasa365, if a cabinet occupies at least 20 pixels in the image from any one camera, we count it as visible in that frame.
If the cabinet door was open when the robot last saw it, the context generator retains the state ``open'' until the cabinet is visible again.
We apply the same visibility criterion to all fixtures and retain the last observed state of each part while the fixture is out of view.

We verify each generator with two checks.
First, truncating an episode at frame $t$ must leave the context at $t$ unchanged.
Second, modifying simulator states that the robot has never observed must have no effect on the generated context.
During evaluation, the same generators run online, updating their internal state after every environment step and regenerating the context at each policy call.

\paragraph{Format variants and code-style status text.}\label{app:examples}\label{app:code-style}
\cref{tab:samples-format} shows the precision, length and structure variants on one frame.
The $\times$4 text states each fact of the default text once and surrounds it with sentences that add nothing, and the padded text keeps the default text and appends facts about the simulator, the robot and the scene that hold in every episode of the task.
\emph{L1 - Appearance} additionally comes in three tiers of detail: color only, color with shape and material, and these with pose and state.
On RoboMME and RoboCasa365, the code-style variant keeps the instruction sentence and writes each field in S-expression syntax, as in the code row of \cref{tab:samples-format}.
On LIBERO and LIBERO-Plus, the status text instead writes its code-style variant in the predicate notation of the LIBERO task-definition files (\cref{tab:code-style}): the natural-language prompt appends scene, progress and holding sentences to the instruction, whereas the code-style prompt writes the same three fields with task-definition identifiers (such as \texttt{akita\_black\_bowl\_1}) and replaces the instruction sentence with the initial and goal predicates of the task.
In ground-truth text, this predicate block comes directly from the task definition and therefore remains unchanged when the surface instruction is rephrased on LIBERO-Plus.

\section{Experimental Setup}
\label{app:setup}
This section details the setup of \cref{sec:setup}, with the full hyperparameters (\cref{app:families}) and the seed variance behind the noise floor (\cref{app:variance}).

\subsection{Benchmarks and Evaluation Protocol}
\label{app:benchmarks}

{\setlength{\intextsep}{6pt plus 1pt minus 1pt}
\begin{table}[!htp]
\centering
\captionsetup{singlelinecheck=false,skip=4pt}
\caption{\textbf{Evaluation protocol by benchmark.} Limits are in environment steps and vary by suite on LIBERO and by task on LIBERO-Mem. A dash marks a family that was not evaluated on that benchmark.}
\label{tab:protocol}
\footnotesize
\setlength{\aboverulesep}{2pt}
\setlength{\belowrulesep}{2pt}
\setlength{\tabcolsep}{2.7pt}
\begin{tabular*}{\linewidth}{@{\extracolsep{\fill}}lrrrccccccc@{}}
\toprule
\multirow{2}{*}[-2pt]{Benchmark} & \multicolumn{4}{c}{Evaluation setup} & \multicolumn{6}{c@{}}{Actions executed per policy call} \\
\cmidrule(lr){2-5}\cmidrule(l){6-11}
 & Tasks & Ep./task & Total ep. & Step limit & \piFive & GR00T N1.6 & Hy-VLA & X-VLA & OpenVLA-OFT & NEO-VLA \\
\midrule
LIBERO & 40 & 20 & 800 & 220--520 & 5 & 5 & 5 & 5 & 5 & 16 \\
LIBERO-Mem & 10 & 20 & 200 & 200--675 & 5 & 5 & 5 & 5 & 5 & 16 \\
RoboMME & 16 & 50 & 800 & 1,300 & 5 & 16 & 10 & 30 & 5 & 16 \\
RoboCasa365 & 32 & 20 & 640 & by task & 5 & 5 & 5 & -- & -- & 16 \\
\midrule
\multicolumn{5}{@{}l}{Predicted action chunk length} & 10 & 16 & 20 & 30 & 10 & 30 \\
\bottomrule
\end{tabular*}
\end{table}

\begin{table}[!htp]
\centering
\captionsetup{singlelinecheck=false,skip=4pt}
\caption{\textbf{Replanning interval on RoboMME (seed 0).} Bold marks the settings used in the other tables. We measure the gain from memory text in percentage points on episodes shared by both policies.}
\label{tab:exec}
\footnotesize
\setlength{\aboverulesep}{2pt}
\setlength{\belowrulesep}{2pt}
\setlength{\tabcolsep}{3pt}
\begin{tabular*}{\linewidth}{@{\extracolsep{\fill}}lcrrrrrrr@{}}
\toprule
\multirow{2}{*}[-2pt]{Family} & \multirow{2}{*}[-2pt]{\makecell{Actions\\per call}} & \multicolumn{2}{c}{Instruction only} & \multicolumn{2}{c}{Memory text} & \multicolumn{3}{c@{}}{Paired gain} \\
\cmidrule(lr){3-4}\cmidrule(lr){5-6}\cmidrule(l){7-9}
 & & Episodes & Success (\%) & Episodes & Success (\%) & Episodes & Estimate & 95\% CI \\
\midrule
GR00T & 5 & 800 & 5.9 & 800 & 13.0 & 800 & $+7.1$ & $[+4.9, +9.5]$ \\
 & 8 & 640 & 7.8 & 480 & 19.0 & 320 & $+10.6$ & $[+6.2, +15.0]$ \\
 & \textbf{16} & 800 & 10.4 & 800 & 30.5 & 800 & $+20.1$ & $[+17.1, +23.2]$ \\
\addlinespace[2pt]
X-VLA & 5 & 800 & 9.9 & 800 & 15.4 & 800 & $+5.5$ & $[+2.9, +8.2]$ \\
 & 10 & 800 & 14.1 & 800 & 22.0 & 800 & $+7.9$ & $[+5.2, +10.6]$ \\
 & \textbf{30} & 800 & 16.0 & 800 & 24.4 & 800 & $+8.4$ & $[+5.5, +11.1]$ \\
\addlinespace[2pt]
OpenVLA-OFT & \textbf{5} & 160 & 7.5 & 320 & 15.0 & -- & -- & -- \\
 & 10 & 160 & 9.4 & 320 & 15.3 & -- & -- & -- \\
\bottomrule
\end{tabular*}
\end{table}}

\paragraph{Benchmark setup.}\label{app:pairing}
\cref{tab:protocol} lists the evaluation episodes.
LIBERO~\cite{libero} uses the 20 official initial states of each task, RoboMME~\cite{robomme} the first 50 episodes per task of its official test split, and RoboCasa365~\cite{robocasa} 20 episodes for each of the 32 composite tasks that the policies are trained on.
Nine of the 16 RoboMME tasks play a video at reset: the four imitation tasks, where it is a demonstration of the task, and the five tasks whose names begin with Video (VideoRepick, VideoPlaceButton, VideoPlaceOrder, VideoUnmask and VideoUnmaskSwap).
On LIBERO-Mem~\cite{chung2025rethinking}, the last 20 demonstrations of each task are held out of training and give the initial states.
LIBERO-Plus is used for evaluation only.
Its 477 cases are 55, 56, 183 and 183 cases from LIBERO-Spatial, LIBERO-Object, LIBERO-Goal and LIBERO-Long and cover all seven perturbation dimensions.
They use the step limits of standard LIBERO for the four suites, 220, 280, 300 and 520 steps, after ten steps without motion that let the scene settle.
Every case runs once per policy, with the environment seed and the sampling seed of the policy derived from the case.
The main tables report every condition at its final checkpoint, and all conditions of a benchmark run the same episodes with the same seeds.
On RoboCasa365, ten of the 32 tasks can open with a different scene at each reset of the same seed because the simulator orders candidate counters by memory address; fixing this order and evaluating an instruction-only reference alongside each context policy pairs all 32 tasks by episode, and closed-loop evaluations likewise pair each arm against the instruction-only baseline of the same evaluation batch.

\paragraph{Evaluation protocol.}
Each family executes a fixed number of actions per policy call (\cref{tab:protocol}).
On a benchmark, the instruction-only policy and all context policies of a family execute the same number, so every gain is measured at one execution length.
On RoboMME, the lengths of GR00T, X-VLA and OpenVLA-OFT were chosen by comparing several lengths on the test episodes with the seed-0 policies trained on the instruction alone and on the memory text (\cref{tab:exec}).
GR00T and X-VLA execute their whole predicted chunk, which gives both policies their highest success.
For both families, the gain of the memory text is above zero at every length and largest at the chosen one.
For OpenVLA-OFT, 10 actions instead of 5 change success by $+1.9$ $[-2.5, +6.2]$ points for the policy trained on the instruction alone, on 160 test episodes, and by $+0.3$ $[-3.8, +4.4]$ for the policy trained on the memory text, on 320.
Both intervals include zero, and OpenVLA-OFT executes 5 actions.
The other lengths in \cref{tab:protocol} were fixed before evaluation.
The families therefore observe the scene at different intervals, from every 5 actions for \piFive{} to every 30 for X-VLA on RoboMME, and the gain of each family is measured at its own interval.
X-VLA and OpenVLA-OFT did not reach a usable policy on RoboCasa365 and are not evaluated there.
Episodes that end in a simulator or server error are run again.
The few that keep erroring are left out of the count, and none of them is in the main results tables.

\subsection{Model Families and Training Recipes}
\label{app:families}
\label{sec:supp-families}

\begin{table}[!tp]
\centering
\caption{\textbf{Post-training recipe of each family.} Each family starts from its robot-pretrained base model. The State column indicates whether the policy receives the robot state. The lower panel lists the optimizer settings and default training text limits, measured in tokens using each family's tokenizer. All families use AdamW with $\epsilon = 10^{-8}$. NEO-VLA starts from the averaged weights of its second pre-training stage and does not average weights during post-training.}
\label{tab:recipes}
\footnotesize
\setlength{\tabcolsep}{4pt}
\begin{tabularx}{\textwidth}{@{}lllr>{\raggedright\arraybackslash}X>{\raggedright\arraybackslash}Xc@{}}
\toprule
Family & Initial weights & Steps & Batch & Learning rate & Trained parameters & State \\
\midrule
\piFive & \piFive{} base & 30k & 256 & $5\times10^{-5}$, constant after a 10k-step warm-up & all & no \\
GR00T N1.6 & GR00T N1.6, 3B & 20k & 640 & $10^{-4}$, warm-up over 5\% of the steps & top four language-model layers and action head, vision encoder frozen & yes \\
Hy-VLA & Hy-Embodied-0.5-VLA & 30k & 256 & $5\times10^{-5}$, 1k-step warm-up, cosine decay & all & no \\
X-VLA & X-VLA base, 0.9B & 30k & 256 & $10^{-4}$, and $10^{-5}$ for the language model and soft prompts, with a 1k-step warm-up & soft prompts and action heads for the first 1k steps, then all & no \\
OpenVLA-OFT & OpenVLA, 7B & 30k & 256 & $5\times10^{-4}$, divided by 10 at step 20k & LoRA of rank 32 on the backbone and the action head, no FiLM & no \\
NEO-VLA & NEO-VLA stage 2, 2B & 30k & 128 & $5\times10^{-5}$ for the action expert and $2.5\times10^{-5}$ for the backbone, with a 1k-step warm-up and cosine decay & all, image-text co-training off & yes \\
\midrule
\end{tabularx}\par\nointerlineskip
\setlength{\tabcolsep}{5pt}
\begin{tabular*}{\textwidth}{@{\extracolsep{\fill}}lcccccccc@{}}
\addlinespace[2pt]
 & \multicolumn{4}{c}{Text limit (tokens)} & \multicolumn{4}{c}{AdamW} \\
\cmidrule(lr){2-5}\cmidrule(l){6-9}
Family & LIBERO & \makecell{LIBERO-\\Mem} & RoboMME & \makecell{Robo-\\Casa365} & $(\beta_1, \beta_2)$ & \makecell{Weight\\decay} & \makecell{Gradient\\clipping} & \makecell{Weight\\average} \\
\midrule
\piFive & 200 & 200 & 120 & 152 & (0.9, 0.95) & $10^{-10}$ & 1.0 & 0.999 \\
GR00T N1.6 & none & none & none & none & (0.9, 0.999) & $10^{-5}$ & 1.0 & no \\
Hy-VLA & 128 & 128 & 128 & 192 & (0.9, 0.95) & $10^{-10}$ & 1.0 & no \\
X-VLA & 256 & 256 & 256 & 256 & (0.9, 0.95) & $10^{-2}$ & 1.0 & no \\
OpenVLA-OFT & 256 & 256 & 256 & 320 & (0.9, 0.999) & $10^{-2}$ & none & no \\
NEO-VLA & 256 & 256 & 256 & 256 & (0.9, 0.95) & $10^{-8}$ & 1.0 & no \\
\bottomrule
\end{tabular*}
\end{table}

\paragraph{Model setup.}
\looseness=-1
\cref{tab:recipes} summarizes the post-training recipes for the six VLA families in \cref{fig:arch}.
Among the causal backbones, GR00T places text before images, whereas Hy-VLA and NEO-VLA place images first.
The GR00T action expert accesses the 16th of 28 backbone layers through cross-attention.
Within each family, we keep the post-training recipe fixed across context conditions, except for adjustments to the text limits described below.
For the longer LIBERO runs, we also train the instruction-only baseline for the same number of steps as the corresponding context policies.
All policies are trained using only the action loss.
We use eight H100 GPUs for all families except \piFive{}, which uses four or eight H100 GPUs with the same global batch size.

\paragraph{Text length limits.}
The released training code for \piFive{} and OpenVLA-OFT truncates prompts that exceed the default limits in \cref{tab:recipes}.
We retain the full prompt for every training condition we run.
GR00T does not impose a fixed text-length limit during training and dynamically pads each batch to its longest prompt.
For longer prompts, we raise the training limit without changing the global batch size, up to 1{,}032 tokens for \piFive, 1{,}048 for Hy-VLA, 1{,}152 for OpenVLA-OFT and 1{,}280 for NEO-VLA.
We omit conditions that exceed the available capacity.
For example, at most 332 of the 512 positions in X-VLA's action transformer can hold text tokens, while the $\times4$ memory rewrite requires 353.

Since changing the maximum text length may itself affect performance, we also train control policies on the default-length text under the same raised limit wherever possible.
\cref{tab:padsplit} reports these comparisons for padded memory text on RoboMME.
For OpenVLA-OFT, no matched control is available. We compare the padded text under a 1{,}152-token limit with the default text under a 256-token limit.

\paragraph{Training data and subsets.}\label{app:data}

\cref{tab:data} gives the number of training demonstrations.
We replay every demonstration and exclude those that fail on replay, 51 on LIBERO, 36 on RoboMME and 34 on LIBERO-Mem.
On LIBERO, RoboMME and RoboCasa365, five demonstrations per task are held out for validation and never trained on.
For the 10\%, 25\% and 50\% settings, the demonstrations of each task are put in a fixed hashed order and the first part is taken, so each subset contains the smaller ones.
At a given share, every family and every context trains on the same subset, with the same number of training steps as at 100\%.
On RoboCasa365, all training frames are re-rendered from the recorded simulator states and stored without loss, so that training and evaluation images come from the same renderer.

{\setlength{\intextsep}{8pt plus 2pt minus 2pt}
\begin{table}[!htp]
\centering
\captionsetup{singlelinecheck=false}
\caption{\textbf{Training data by benchmark.} Frame counts refer to the full training set.}
\label{tab:data}
\fontsize{8.5}{10.2}\selectfont
\begin{tabular*}{\linewidth}{@{\extracolsep{\fill}}lrrrrr@{}}
\toprule
\multirow{2}{*}[-2pt]{Benchmark} & \multicolumn{4}{c}{Training demonstrations by data share} & \multirow{2}{*}[-2pt]{Frames (100\%)} \\
\cmidrule(lr){2-5}
 & 100\% & 50\% & 25\% & 10\% & \\
\midrule
LIBERO & 1,442 & 721 & 360 & 143 & 229,655 \\
LIBERO-Mem & 970 & 486 & 243 & 98 & 323,847 \\
RoboMME & 1,484 & 747 & 373 & 152 & 439,354 \\
RoboCasa365 & 16,021 & 8,017 & 4,014 & 1,613 & 12,604,828 \\
\bottomrule
\end{tabular*}
\end{table}}

\subsection{Seed Variance and Intervals}
\label{app:variance}

\begin{table}[!bp]
\centering
\caption{\textbf{Success rates and gains paired by training seed.} Means and standard deviations across seeds, with 800 test episodes per seed. Bold marks the largest standard deviation of the paired gain on each benchmark.}
\label{tab:seeds}
\footnotesize
\setlength{\tabcolsep}{4pt}
\begin{tabular*}{\linewidth}{@{\extracolsep{\fill}}llrcrrr@{}}
\toprule
Benchmark & Family & Data & Seeds & Instruction only (\%) & With context (\%) & Gain (points) \\
\midrule
\multirow[t]{2}{*}{\makecell[tl]{\textbf{LIBERO}\\\textit{Status text}}} &
  \piFive & 100\% & 3 & $96.6 \pm 1.0$ & $97.1 \pm 0.8$ & $+0.5 \pm 1.6$ \\
 &  & 50\% & 3 & $92.4 \pm 1.4$ & $94.3 \pm 1.1$ & $+2.0 \pm 0.3$ \\
 &  & 25\% & 5 & $89.7 \pm 1.1$ & $90.1 \pm 1.2$ & $+0.4 \pm 1.4$ \\
 &  & 10\% & 5 & $81.4 \pm 0.8$ & $83.3 \pm 0.9$ & $+1.9 \pm 1.3$ \\
\addlinespace[3pt]
 & GR00T & 100\% & 3 & $94.5 \pm 0.1$ & $95.1 \pm 0.8$ & $+0.6 \pm 0.8$ \\
 &  & 25\% & 3 & $86.1 \pm 0.6$ & $84.5 \pm 0.2$ & $-1.5 \pm 0.7$ \\
 &  & 10\% & 3 & $76.1 \pm 1.0$ & $75.5 \pm 0.6$ & $-0.7 \pm 1.4$ \\
\addlinespace[3pt]
 & Hy-VLA & 100\% & 3 & $95.6 \pm 0.7$ & $95.5 \pm 0.5$ & $-0.1 \pm 1.2$ \\
 &  & 25\% & 3 & $83.0 \pm 0.7$ & $81.8 \pm 1.5$ & $-1.1 \pm 1.6$ \\
 &  & 10\% & 3 & $71.0 \pm 2.3$ & $73.7 \pm 1.4$ & $+2.7 \pm 1.7$ \\
\addlinespace[3pt]
 & X-VLA & 100\% & 3 & $87.9 \pm 1.1$ & $88.6 \pm 1.4$ & $+0.7 \pm 2.1$ \\
 & OpenVLA-OFT & 100\% & 3 & $92.9 \pm 1.3$ & $92.6 \pm 1.6$ & $-0.3 \pm \mathbf{2.6}$ \\
\midrule
\multirow[t]{3}{*}{\makecell[tl]{\textbf{RoboMME}\\\textit{Memory text}\\\textit{with coordinates}}} &
  \piFive & 100\% & 5 & $15.7 \pm 1.3$ & $64.1 \pm 2.0$ & $+48.4 \pm \mathbf{2.9}$ \\
 & GR00T & 100\% & 5 & $10.9 \pm 0.4$ & $32.4 \pm 1.3$ & $+21.5 \pm 1.2$ \\
 & Hy-VLA & 100\% & 5 & $18.7 \pm 1.1$ & $41.8 \pm 1.1$ & $+23.1 \pm 2.0$ \\
 & X-VLA & 100\% & 3 & $15.6 \pm 0.7$ & $24.9 \pm 0.5$ & $+9.3 \pm 0.9$ \\
 & OpenVLA-OFT & 100\% & 3 & $6.5 \pm 0.5$ & $12.2 \pm 2.2$ & $+5.7 \pm 2.7$ \\
\bottomrule
\end{tabular*}
\end{table}

\paragraph{Seed variance and noise floor.}
\cref{tab:seeds} covers 17 conditions on LIBERO and RoboMME, each trained with three to five seeds.
For each seed, we subtract the success rate of the instruction-only policy from that of the context policy trained with the same seed.
We then compute the standard deviation of these paired gains across seeds.
The largest observed values, 2.6 points on LIBERO and 2.9 on RoboMME, provide a reference for training variability. They do not define a significance threshold.

The main RoboCasa365 evaluation uses seed~0 on 32 tasks.
The 3.8-point reference comes from a separate multi-seed evaluation of Hy-VLA trained on the full dataset, with 16 tasks and 320 episodes per seed.
It is the largest standard deviation of the paired gains in that evaluation.
For the variability of \piFive{} with longer text on RoboMME, see \cref{tab:length-seeds}.

\paragraph{Intervals.}
Unless stated otherwise, we match episodes by task and initial state and keep the episodes available for both policies.
We resample these pairs within each task 2{,}000 times to obtain a 95\% bootstrap interval for the difference.
For policies trained with multiple seeds, we first average each episode's outcome over seeds.
These intervals therefore capture uncertainty from the evaluation episodes alone. We report variation across training seeds separately in \cref{tab:seeds,tab:length-seeds}.

\section{Measuring Information}
\label{app:information}
This section details the measures of \cref{sec:probing}, with the readout settings, the results by granularity and the validity checks, and gives the layer-wise readouts behind \cref{sec:vl}.

\subsection{Text-Level Information}
\label{app:ic}
\paragraph{Labels and decision points.}
A gripper event is a row at which the gripper command changes sign and keeps the new sign for three rows, and after the last event the action-level target is the last row of the episode.
The end-effector position comes from the robot state on LIBERO and RoboCasa365 and from forward kinematics on RoboMME.
The bin edges are quantiles of the label over all decision points of a benchmark, so all folds and inputs share one label grid, which depends on the label alone.
The six cross-entropies are added, so the two correlated labels are both counted.
Decision points lie every 20 rows of a demonstration, 7{,}413 in 866 episodes on LIBERO, 8{,}922 in 592 on RoboMME and 12{,}611 in 320 on RoboCasa365, from the validation episodes and a sample of training episodes.

\paragraph{Text representation.}
The baseline input $B$ contains the task as a categorical feature, the raw robot state and the instruction. We encode the instruction and the context using the same text representation.
$T_C$ splits the context text, without the instruction, into sections and clauses.
For each of the first four clauses of a section, one categorical feature holds its template, with every number replaced by a placeholder, and four numeric features hold its first four numbers.
Words such as left and top become coarse coordinates, stated displacements and directions become signed values on three axes, and two slots hold the clauses about the objects that the instruction names.
On RoboMME, pixel coordinates are also mapped to table coordinates by a homography fitted on 590 image and gripper positions, with a residual of 1.6\,cm.
Binary features mark the 128 most frequent words.
We design this representation by hand and fit it without prediction labels. Thus \ic measures how much action information this representation and readout can extract from the text.

\paragraph{Readout.}
The readout is a gradient-boosted tree classifier with a learning rate of 0.12, at most 200 iterations, 15 leaves, at least 20 samples per leaf and an L2 penalty of 1.0.
Episodes go whole into five folds within each task.
For each test fold, one other fold selects the number of iterations and the other three train, so no decision point is scored by a model that saw its episode.
Each predicted probability is mixed with that of the smaller input at a weight of 0.02, which limits the cost of a confident error.
In each task, $(B, T_C)$ replaces $B$ only when it lowers the cross-entropy on the selection episodes by more than one standard error, and otherwise the task contributes zero.
Tasks with fewer than three selection episodes, which covers all of RoboCasa365, are decided together.
The interval of \ic resamples tasks and then episodes within them, 500 times.

\begin{table}[!tp]
\centering
\caption{\textbf{\ic by granularity.} The action and motion components sum to \ic in nats per decision point under the default readout. The action component accounts for 59\% to 71\% of \ic for displacement text. Only for motion direction on RoboMME is the motion component larger than the action component (0.686 vs.\ 0.429 nats).}
\label{tab:ic-granularity}
\footnotesize
\setlength{\tabcolsep}{4pt}
\begin{cvlafit}\begin{tabular}{@{}lccc@{}}
\toprule
Text & Action & Motion & \ic \\
\midrule
\multicolumn{4}{@{}l}{\textbf{LIBERO}} \\
Displacement, m & 0.195 & 0.101 & 0.296 \\
Displacement, cm & 0.141 & 0.081 & 0.221 \\
Displacement, directions & 0.089 & 0.076 & 0.166 \\
Past actions & 0.052 & 0.056 & 0.108 \\
Status text & 0.046 & 0.058 & 0.104 \\
Next step & 0.061 & 0.037 & 0.098 \\
Remaining steps & 0.049 & 0.047 & 0.097 \\
Perception text & 0.012 & 0.017 & 0.029 \\
\midrule
\multicolumn{4}{@{}l}{\textbf{RoboMME}} \\
All memory and prediction & 1.229 & 1.042 & 2.271 \\
Displacement, cm & 1.003 & 0.688 & 1.692 \\
Next step, coordinates & 0.780 & 0.514 & 1.294 \\
Motion direction & 0.429 & 0.686 & 1.115 \\
Perception text, coordinates & 0.316 & 0.312 & 0.628 \\
Next step, names & 0.285 & 0.282 & 0.568 \\
Memory text & 0.257 & 0.177 & 0.434 \\
Remaining steps & 0.251 & 0.142 & 0.393 \\
Past actions & 0.198 & 0.165 & 0.363 \\
Past observations, coordinates & 0.071 & 0.019 & 0.090 \\
\midrule
\multicolumn{4}{@{}l}{\textbf{RoboCasa365}} \\
Displacement, cm & 0.552 & 0.230 & 0.782 \\
Next step & 0.088 & 0.107 & 0.195 \\
Remaining steps & 0.062 & 0.051 & 0.113 \\
Past actions & 0.077 & 0.008 & 0.085 \\
Past actions and observations & 0.065 & 0.008 & 0.073 \\
Perception text & 0.013 & 0.001 & 0.015 \\
\bottomrule
\end{tabular}\end{cvlafit}
\end{table}

\subsection{Feature-Level Readout}
\label{app:readout}
\paragraph{Features and linear readout.}
For each policy we store token-averaged features of the backbone and of the input of the action head.
At a stored layer, the image tokens are averaged for each camera and the text tokens separately, without padding.
For \piFive{} these are the keys and values that the action expert reads at all 18 layers.
For NEO-VLA we store the values at the 28 of 40 layers that its action expert reads. The probe uses the history frame 20 rows before the current frame, while closed-loop evaluation uses the frame 16 rows earlier.
For GR00T, Hy-VLA, X-VLA and OpenVLA-OFT they are the hidden states at four evenly spaced layers from the first to the last.
These four layers enter the value of a policy, defined below, and the readouts at four depths in \cref{fig:probe-results,fig:layers-libero}.

For \cref{fig:layers-robomme}, the features of these four families are also extracted at every layer on RoboMME, from the same checkpoints and decision points.
At the four shared layers the two extractions differ by at most 0.08 nats, and the action-head input comes from the four-layer extraction.

We apply principal component analysis (PCA) to reduce each averaged feature vector to 16 dimensions, then apply PCA again to reduce the concatenated vector to 128 dimensions. Both fits exclude the test fold.
For each axis of a label, a logistic regression on the 128 dimensions gives the log-probabilities of the eight classes, out of fold on the training rows.
These log-probabilities are appended to $B$ and passed to the gradient-boosted trees of \cref{app:ic}.
The trees thus see the features only through a linear probe, so \ifeat measures the information that a linear readout of averaged and reduced features can extract.
The second reduction compresses the families with many stored vectors most, 216 to 252 for \piFive{} and 40 to 52 for Hy-VLA, against 15 to 28 for GR00T, X-VLA and OpenVLA-OFT.

\paragraph{Cross-fitting and two versions of \ifeat.}
The feature-level probe uses only validation episodes, because on its own training episodes the features of a policy carry the memorised actions.
These are 1{,}757 decision points in 200 episodes on LIBERO, 1{,}212 in 80 on RoboMME and 6{,}166 in 160 on RoboCasa365.
The folds are built as in \cref{app:ic}, so each decision point is scored by a probe trained and selected on other validation episodes.
With five validation episodes per task, the rule that adopts the larger input is applied once over all tasks.
$I_\text{feat}(C) = \mathrm{CE}(Y \mid B, R_0) - \mathrm{CE}(Y \mid B, R_C)$, where $R_C$ comes from the policy trained with context $C$ and given its own text, and $R_0$ from the instruction-only policy of the same family on the same decision points and folds.
The interval pairs the two readouts and resamples tasks and then episodes, 1{,}000 times.

Layer-wise readouts probe a single layer's image or text tokens, or the action-head input (\cref{app:layers}). The policy-level readout pools all stored features (\cref{app:validity}). The two are directly comparable only for \piFive{}, whose action-head input contains all stored features.

\subsection{Layer-wise Readouts}
\label{app:layers}
\label{sec:supp-layers}
\begin{figure}[!tp]
\centering
\includegraphics[width=\textwidth]{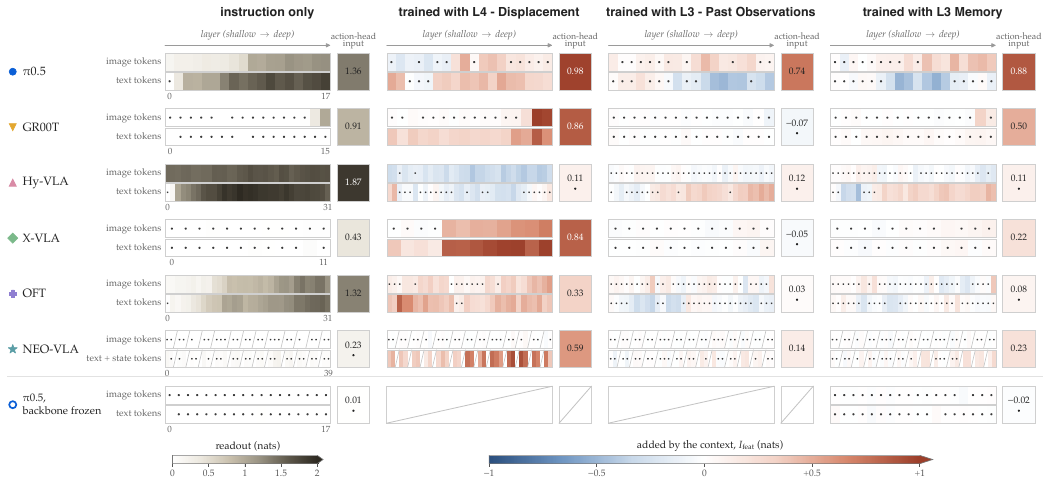}
\caption{\textbf{Where the information can be read, layer by layer, on RoboMME.} One row per family, with image tokens above text tokens and one block per layer, the action-head input last. The last row is \piFive{} with its backbone frozen. First column: the instruction-only policy, coloured by the information on the two action quantities beyond the instruction and robot state. Other columns: policies trained with displacement, past-observations and memory text, coloured by the information that the text adds (\ifeat). Nats per decision point, one training seed. A diagonal marks a layer not extracted or a missing policy, and a dot an interval that contains 0.}
\label{fig:layers-robomme}
\end{figure}

\begin{figure}[!tp]
\centering
{\footnotesize\textbf{(a) LIBERO}}\\[1pt]
\includegraphics[width=\textwidth]{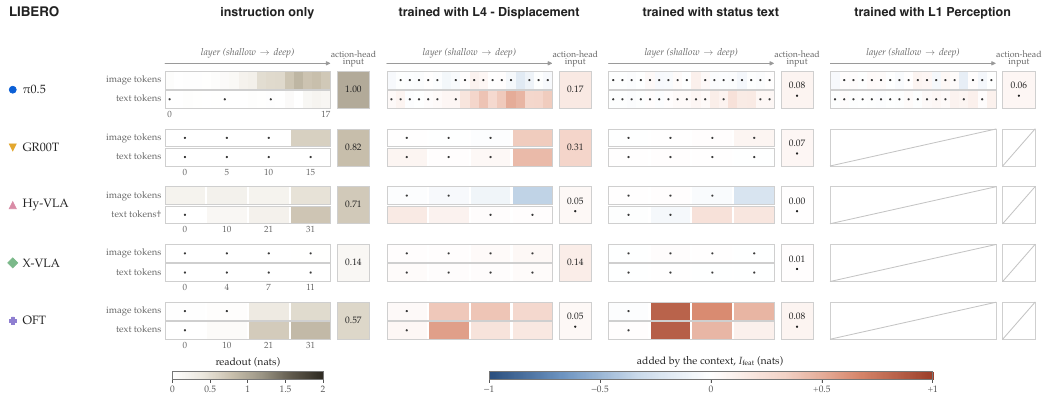}\\[4pt]
{\footnotesize\textbf{(b) RoboCasa365}}\\[1pt]
\includegraphics[width=\textwidth]{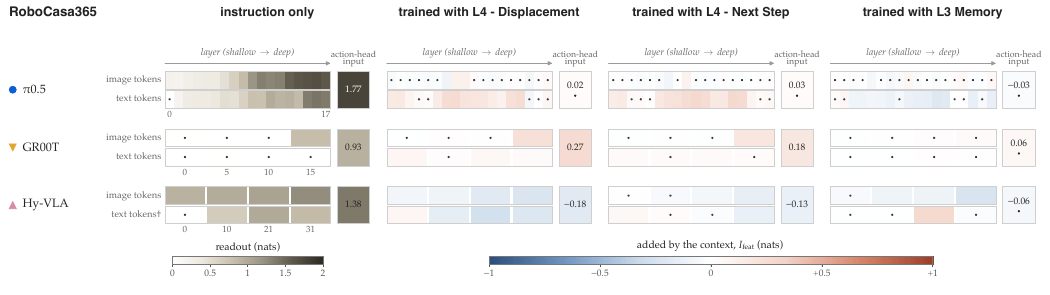}
\caption{\textbf{Layer-wise readouts on LIBERO and RoboCasa365.} Layout and colour scales as in \cref{fig:layers-robomme}, with all 18 layers for \piFive{} and four for the other families. The first column is the instruction-only policy, with intervals at layers 0, 6, 11 and 17 only for \piFive. Other columns: (a) displacement, status and perception text, the last for \piFive{} only, (b) displacement, next-step and memory text. $^{\dagger}$The text tokens of Hy-VLA also rise for the \emph{L2 - Object Properties} text on RoboCasa365, which carries no information, by up to 0.47 nats.}
\label{fig:layers-libero}
\label{fig:layers-robocasa}
\end{figure}

\paragraph{Where can the probe read out action information?}
On RoboMME, the probe recovers action information from the visual features of instruction-only Hy-VLA at every layer, from the middle layers onward for \piFive{} and OpenVLA-OFT, and only at the last two layers for GR00T (\cref{fig:layers-robomme}).
It recovers none at the backbone layers we probed for X-VLA or NEO-VLA. The lower strip for NEO-VLA combines text and robot-state tokens.

On LIBERO and RoboCasa365 the instruction-only NEO-VLA policy yields 0.08 and 0.29 nats at the action-head input, respectively. Both intervals exclude zero.
\cref{fig:layers-libero} shows how the readout changes between the backbone and the action head.
For OpenVLA-OFT on LIBERO, the probe reads up to 0.84 nats from the backbone for displacement and status text, but only 0.05 and 0.08 nats, respectively, at the action-head input.
On LIBERO, status text adds at most 0.08 nats at any action-head input. Displacement text adds 0.14 to 0.31 nats for \piFive{}, GR00T and X-VLA.
On RoboCasa365, displacement adds 0.27 nats at the GR00T action-head input, and the probe recovers no additional information from memory text at any location.

\paragraph{Can a policy benefit from text that the probe cannot read?}
On RoboCasa365, displacement text improves Hy-VLA success by 19.1 points even though \ifeat at the action-head input is $-0.18$ nats.
On RoboMME, we froze the vision encoder and language model of \piFive{} and trained only the action expert (0.43 of 3.35 billion parameters).
Memory text raised success from 10.1\% to 30.6\% (one training seed, 800 episodes), yet the readout at the action-head input showed no positive gain (\cref{fig:layers-robomme}, bottom row).
A policy can therefore benefit from text even when our linear probe fails to recover additional action information from the pooled, reduced features.

\subsection{Validity Checks}
\label{app:validity}
\begin{table}[!tp]
\centering
\caption{\textbf{\ic under other readout settings and labels, and gains by prediction content.} $\rho$: Spearman correlation of \ic with the success gain over trained policies, with a 95\% interval that resamples texts. Rank: rank correlation between the \ic of the texts under the setting and under the default of 8 bins, 15 leaves and a decision point every 20 rows. (a) changes one setting at a time, and the first row of (b) is the default label set. Intervals in (c) resample texts within each group. $\dagger$: another version of the RoboCasa365 texts.}
\label{tab:ic-validity}
\footnotesize
\setlength{\tabcolsep}{5pt}
\begin{cvlafit}\begin{tabular}{@{}lcccccc@{}}
\toprule
 & \multicolumn{2}{c}{LIBERO} & \multicolumn{2}{c}{RoboMME} & \multicolumn{2}{c}{RoboCasa365} \\
\cmidrule(lr){2-3}\cmidrule(lr){4-5}\cmidrule(lr){6-7}
 & $\rho$ & Rank & $\rho$ & Rank & $\rho$ & Rank \\
\midrule
\multicolumn{7}{@{}l}{\textbf{(a) Readout settings}} \\
Default & 0.24 {\tiny$[-0.09, 0.49]$} & -- & 0.76 {\tiny$[0.56, 0.87]$} & -- & 0.53 {\tiny$[-0.37, 0.89]$} & -- \\
4 bins & 0.25 {\tiny$[-0.09, 0.50]$} & 0.99 & 0.78 {\tiny$[0.60, 0.87]$} & 0.99 & 0.42 {\tiny$[-0.59, 0.89]$} & 0.88 \\
16 bins & 0.33 {\tiny$[0.03, 0.53]$} & 0.96 & 0.73 {\tiny$[0.51, 0.86]$} & 0.99 & 0.34 {\tiny$[-0.69, 0.87]$} & 0.90 \\
7 leaves & 0.21 {\tiny$[-0.15, 0.48]$} & 0.96 & 0.77 {\tiny$[0.58, 0.87]$} & 1.00 & 0.55 {\tiny$[-0.27, 0.90]$} & 0.95 \\
31 leaves & 0.20 {\tiny$[-0.16, 0.48]$} & 0.97 & 0.76 {\tiny$[0.56, 0.87]$} & 1.00 & 0.55 {\tiny$[-0.27, 0.90]$} & 0.95 \\
Second fold seed & 0.21 {\tiny$[-0.15, 0.48]$} & 0.96 & 0.77 {\tiny$[0.56, 0.87]$} & 1.00 & 0.57 {\tiny$[-0.22, 0.91]$} & 0.93 \\
Third fold seed & 0.25 {\tiny$[-0.09, 0.50]$} & 0.96 & 0.78 {\tiny$[0.58, 0.87]$} & 1.00 & 0.52 {\tiny$[-0.40, 0.89]$} & 0.98 \\
Decision point every 10 rows & 0.21 {\tiny$[-0.15, 0.48]$} & 0.96 & 0.77 {\tiny$[0.58, 0.87]$} & 1.00 & 0.52 {\tiny$[-0.40, 0.89]$} & 0.98 \\
Decision point every 40 rows & 0.25 {\tiny$[-0.09, 0.50]$} & 0.96 & 0.77 {\tiny$[0.57, 0.88]$} & 0.99 & 0.43 {\tiny$[-0.53, 0.89]$} & 0.90 \\
Permuted labels, largest $|\ic|$ (nats) & \multicolumn{2}{c}{0.013} & \multicolumn{2}{c}{0.007} & \multicolumn{2}{c}{0.002$^\dagger$} \\
\midrule
\multicolumn{7}{@{}l}{\textbf{(b) Labels}, $\rho$ with the default readout} \\
Both displacements & \multicolumn{2}{c}{0.24} & \multicolumn{2}{c}{0.76} & \multicolumn{2}{c}{0.53} \\
Both displacements and the remaining grasps & \multicolumn{2}{c}{0.29} & \multicolumn{2}{c}{0.76} & \multicolumn{2}{c}{0.46} \\
Action-level displacement only & \multicolumn{2}{c}{0.20} & \multicolumn{2}{c}{0.75} & \multicolumn{2}{c}{0.39} \\
Motion-level displacement only & \multicolumn{2}{c}{0.32} & \multicolumn{2}{c}{0.75} & \multicolumn{2}{c}{0.48} \\
Position of the next grasp or release & \multicolumn{2}{c}{0.04} & \multicolumn{2}{c}{0.62} & \multicolumn{2}{c}{0.78} \\
Subtask and stage annotations & \multicolumn{2}{c}{0.09} & \multicolumn{2}{c}{--} & \multicolumn{2}{c}{$-0.01$} \\
\midrule
\multicolumn{7}{@{}l}{\textbf{(c) Success gain by prediction content} (points)} \\
Texts with prediction content & \multicolumn{2}{c}{$+0.9$ {\tiny$[+0.2, +1.5]$}} & \multicolumn{2}{c}{$+39.6$ {\tiny$[+30.9, +49.1]$}} & \multicolumn{2}{c}{$+7.8$ {\tiny$[+3.4, +12.6]$}} \\
\quad texts, policies & \multicolumn{2}{c}{6, 30} & \multicolumn{2}{c}{16, 71} & \multicolumn{2}{c}{3, 9} \\
Texts without prediction content & \multicolumn{2}{c}{$-0.3$ {\tiny$[-0.9, +0.4]$}} & \multicolumn{2}{c}{$+9.9$ {\tiny$[+5.8, +14.7]$}} & \multicolumn{2}{c}{$+2.3$ {\tiny$[+1.3, +3.4]$}} \\
\quad texts, policies & \multicolumn{2}{c}{5, 22} & \multicolumn{2}{c}{16, 75} & \multicolumn{2}{c}{5, 14} \\
Difference & \multicolumn{2}{c}{$+1.2$ {\tiny$[+0.3, +2.0]$}} & \multicolumn{2}{c}{$+29.8$ {\tiny$[+20.5, +39.9]$}} & \multicolumn{2}{c}{$+5.5$ {\tiny$[+1.2, +10.2]$}} \\
\bottomrule
\end{tabular}\end{cvlafit}
\end{table}

\paragraph{How stable is the ranking of texts across readout settings?}
We first rank texts by \ic using the default settings. We then change one setting at a time, such as reducing the number of bins per axis from eight to four, and rank the texts again.
We vary the bin count, number of leaves, fold seed and spacing of decision points (\cref{tab:ic-validity}a).
For a spacing of 10 rows we rebuild the decision points on the same episodes. For 40 rows we keep every second point and refit the bin edges.
Rank measures agreement with the original ranking, with 1 indicating identical order.
It is at least 0.96 on LIBERO, 0.99 on RoboMME and 0.88 on RoboCasa365. The settings change the values in nats but leave the ordering largely intact.

\paragraph{Do more informative texts yield larger success gains?}
We compare the ranking by \ic with the ranking by success gain over the instruction-only policy.
Across readout settings, their Spearman correlation $\rho$ ranges from 0.73 to 0.78 on RoboMME and from 0.20 to 0.33 on LIBERO.
On RoboCasa365, with only eight texts, all estimates are positive but every 95\% interval includes zero.
The prediction target also matters. On RoboMME, replacing displacement with the position of the next grasp or release lowers $\rho$ from 0.76 to 0.62 (\cref{tab:ic-validity}b).
Thus more informative texts tend to yield larger gains on RoboMME. The relationship is weaker on LIBERO and uncertain on RoboCasa365.

\paragraph{What happens if we break the link between text and action?}
We keep the text and randomly permute the action labels within each task when training the readout.
A description of the current scene can then be paired with an action from a different moment.
If the readout relies on this correspondence, \ic should approach zero.
We test 11 texts on LIBERO, 25 of 32 texts on RoboMME and a separate version of the RoboCasa365 texts.
The largest absolute value of \ic is 0.013 nats. Once we break the pairing, the text contributes almost no additional information for predicting actions.

\paragraph{A comparison independent of the readout.}
We compare gains directly for texts with and without \LPre{} content (next step, remaining steps, motion direction or displacement).
The first group gains 1.2 points more on LIBERO, 29.8 on RoboMME and 5.5 on RoboCasa365 (\cref{tab:ic-validity}c).
The difference ranges from 17.3 to 35.5 points across the six families on RoboMME, with all intervals above zero.
All three families on RoboCasa365 show the same direction, but the comparison involves only three texts against five ($p=0.054$, exact permutation test).

Displacement text describes the physical quantity measured by the action-level label. The text uses the record up to the current frame, while the label measures the movement that follows (\cref{app:taxonomy}).
Excluding only texts that contain displacement leaves a correlation between \ic and gain of 0.56 $[+0.26,+0.75]$ on RoboMME (24 texts, 116 policies) and 0.28 $[-0.64,+0.82]$ on RoboCasa365 (seven texts).
\cref{app:info-tokens} examines what happens when we exclude all prediction content.

\paragraph{Sensitivity of \ifeat.}
\cref{tab:ifeat-validity} recomputes the value of each trained policy of five families on LIBERO and RoboMME with 4 and 16 bins and with an MLP in place of the linear probe.
On RoboMME the ranking of the policies is stable for four of the five families, with rank correlations of 0.87 to 0.99, and less so for Hy-VLA, with 0.47 to 0.67.
On LIBERO, only GR00T retains a stable ranking. Each family has 11 or 12 policies, with success gains within the observed variation across seeds.
This check assesses a single summary value per policy. It does not establish stability at individual layers.

\begin{table}[!tp]
\centering
\caption{\textbf{\ifeat under other readout settings.} Rank correlation between the \ifeat of the trained policies of a family under the setting and under the default of 8 bins and a linear probe. One value per policy, read from all stored features together. $n$: policies.}
\label{tab:ifeat-validity}
\footnotesize
\setlength{\tabcolsep}{2.6pt}
\begin{cvlafit}\begin{tabular}{@{}lcccccccc@{}}
\toprule
 & \multicolumn{4}{c}{LIBERO} & \multicolumn{4}{c}{RoboMME} \\
\cmidrule(lr){2-5}\cmidrule(lr){6-9}
 & $n$ & 4 bins & 16 bins & MLP & $n$ & 4 bins & 16 bins & MLP \\
\midrule
\piFive & 12 & 0.64 & 0.60 & 0.83 & 37 & 0.89 & 0.89 & 0.96 \\
GR00T & 11 & 0.94 & 0.94 & 0.98 & 33 & 0.96 & 0.97 & 0.99 \\
Hy-VLA & 11 & 0.47 & 0.63 & 0.85 & 29 & 0.57 & 0.47 & 0.67 \\
X-VLA & 11 & 0.78 & 0.74 & 0.91 & 31 & 0.96 & 0.96 & 0.97 \\
OpenVLA-OFT & 11 & 0.65 & 0.77 & 0.70 & 25 & 0.89 & 0.87 & 0.93 \\
\bottomrule
\end{tabular}\end{cvlafit}
\end{table}

\section{Additional Results for Section 4}
\label{app:results}
We first compare context types by task (\cref{app:per-task}), then examine information, text length and the amount of demonstration data (\cref{app:info-tokens,app:scaling}).
\cref{app:testtime} examines what happens when we add, reformat, remove or corrupt text at test time. \cref{app:shift} tests how these effects change under distribution shift.

\subsection{Results by Sub-type and by Task}
\label{app:per-task}

\paragraph{Intervals and per-task results.}
\cref{tab:ci-libero,tab:ci-robomme,tab:ci-robocasa365} give paired 95\% intervals for the gains in \cref{tab:main}, with resampling stratified by task (\cref{app:variance}).
Some small gains on LIBERO have intervals that exclude zero yet fall within the observed variation across training seeds.
\cref{tab:task-gains,tab:task-robocasa} break down gains by suite on LIBERO and by task on RoboMME and RoboCasa365.

The same text can have very different effects across tasks.
On RoboMME, past actions add 38.3 points on SwingXtimes and 22.7 on PickXtimes, two tasks that require counting. They add less than 5 points on twelve tasks.
Past observations add 28.0 to 30.7 points on MoveCube, PatternLock and RouteStick.
Displacement adds at least 36 points on twelve tasks but at most 3.3 on InsertPeg, PatternLock and RouteStick.
The changes for \LPer{} and \LKno{} stay within 7.0 points on every task.
On the seven tasks without video at reset, the gains average 16.1 points for memory, 25.9 for the next step and 53.5 for displacement across six families (seed~0, 350 episodes per family and text).

On LIBERO, all suite-level changes are within 2.0 points except for past actions on the Goal suite ($-5.7$).
On RoboCasa365 we evaluate only 20 episodes per task and family, so individual task estimates are noisy (\cref{tab:task-robocasa}).

\begin{table}[!tp]
\centering
\caption{\textbf{Texts that combine sub-types.} Success gain in points over the instruction-only policy of the same family, 100\% data. The memory text gives past actions and past observations, and the LIBERO status text the visible scene state, the past actions and the remaining steps. Episodes per policy: 800 on LIBERO and RoboMME, 200 on LIBERO-Mem and 640 on RoboCasa365, the last two paired by episode. Seeds: mean of 3 on LIBERO and mean $\pm$ standard deviation of 5 for the RoboMME memory text (3 for X-VLA and OFT), and one for NEO-VLA and all other cells. n/a: no usable training. $^{\ast}$Against a co-evaluated instruction-only policy, 95\% interval $[+62.3, +68.6]$. $^{\ddagger}$Reaches 74.1\% ($95\%$ interval $[+62.9, +69.1]$ against a co-evaluated instruction-only policy), trained under a raised limit of 1{,}280 tokens at the same batch size.}
\label{tab:main-combined}
\footnotesize
\setlength{\tabcolsep}{4pt}
\begin{cvlafit}\begin{tabular}{@{}lccccccc@{}}
\toprule
 & LIBERO & LIBERO-Mem & \multicolumn{3}{c}{RoboMME} & \multicolumn{2}{c}{RoboCasa365} \\
\cmidrule(lr){2-2}\cmidrule(lr){3-3}\cmidrule(lr){4-6}\cmidrule(lr){7-8}
Family & \makecell{status\\text} & \makecell{memory\\text} & \makecell{memory\\text} & \makecell{displacement\\text} & \makecell{all memory and\\prediction} & \makecell{memory\\text} & \makecell{displacement\\text} \\
\midrule
\piFive & $+0.5$ & $+39.0$ & $+48.4 \pm 2.9$ & $+48.5$ & $+74.3$ & $+0.2$ & $+5.3$ \\
GR00T   & $+0.6$ & $+57.0$ & $+21.5 \pm 1.2$ & $+54.3$ & $+63.3$ & $-0.5$ & $+11.3$ \\
Hy-VLA  & $-0.1$ & $+8.0$ & $+23.1 \pm 2.0$ & $+54.3$ & $+65.5^{\ast}$ & $+0.6$ & $+19.1$ \\
X-VLA   & $+0.7$ & $+21.5$ & $+9.3 \pm 0.9$  & $+46.8$ & $+59.9$ & n/a & n/a \\
OFT     & $-0.3$ & $+22.0$ & $+5.7 \pm 2.7$  & $+22.9$ & $+43.3$ & n/a & n/a \\
NEO-VLA & $+1.9$ & $+2.0$  & $+18.0$       & $+48.8$ & $+65.9^{\ddagger}$ & $+3.0$ & $+8.6$ \\
\bottomrule
\end{tabular}\end{cvlafit}
\end{table}

\begin{table}[!tp]
\centering
\caption{\textbf{Main results on LIBERO with 95\% intervals.} Success gain in points over the instruction-only policy of the same family, paired as in \cref{app:variance}. Bold marks an interval that excludes zero.}
\label{tab:ci-libero}
\footnotesize
\setlength{\tabcolsep}{3pt}
\begin{cvlafit}\begin{tabular}{@{}l*{9}{c}@{}}
\toprule
Family & Appear. & State & Prop. & Past act. & Past obs. & Next & Remain. & Motion & Disp. \\
\midrule
\piFive & \makecell{$+0.4$\\{\tiny$[-1.4, +2.1]$}} & \makecell{$+1.8$\\{\tiny$[0.0, +3.5]$}} & \makecell{$\mathbf{+2.4}$\\{\tiny$[+0.8, +4.0]$}} & \makecell{$\mathbf{+2.5}$\\{\tiny$[+1.0, +4.0]$}} & \makecell{$+0.9$\\{\tiny$[-0.6, +2.4]$}} & \makecell{$\mathbf{+2.1}$\\{\tiny$[+0.4, +3.8]$}} & \makecell{$\mathbf{+1.8}$\\{\tiny$[+0.1, +3.4]$}} & \makecell{$\mathbf{+2.9}$\\{\tiny$[+1.4, +4.4]$}} & \makecell{$\mathbf{+3.1}$\\{\tiny$[+1.8, +4.6]$}} \\
GR00T & \makecell{$0.0$\\{\tiny$[-1.8, +1.8]$}} & \makecell{$+1.5$\\{\tiny$[-0.1, +3.3]$}} & \makecell{$0.0$\\{\tiny$[-1.9, +1.9]$}} & \makecell{$+0.1$\\{\tiny$[-2.0, +2.0]$}} & \makecell{$\mathbf{-4.8}$\\{\tiny$[-7.0, -2.6]$}} & \makecell{$-1.1$\\{\tiny$[-3.0, +0.8]$}} & \makecell{$+0.1$\\{\tiny$[-2.0, +2.1]$}} & \makecell{$+0.6$\\{\tiny$[-1.3, +2.5]$}} & \makecell{$+0.5$\\{\tiny$[-1.1, +2.3]$}} \\
Hy-VLA & \makecell{$+0.6$\\{\tiny$[-1.0, +2.3]$}} & \makecell{$\mathbf{+1.6}$\\{\tiny$[+0.1, +3.3]$}} & \makecell{$-0.4$\\{\tiny$[-2.0, +1.4]$}} & \makecell{$+0.5$\\{\tiny$[-1.3, +2.3]$}} & \makecell{$-0.9$\\{\tiny$[-2.6, +1.0]$}} & \makecell{$+0.1$\\{\tiny$[-1.6, +1.9]$}} & \makecell{$+1.5$\\{\tiny$[0.0, +3.1]$}} & \makecell{$\mathbf{+2.0}$\\{\tiny$[+0.4, +3.8]$}} & \makecell{$\mathbf{+2.9}$\\{\tiny$[+1.5, +4.5]$}} \\
X-VLA & \makecell{$-0.5$\\{\tiny$[-2.8, +1.9]$}} & \makecell{$-0.3$\\{\tiny$[-2.8, +2.4]$}} & \makecell{$\mathbf{-3.6}$\\{\tiny$[-6.3, -1.0]$}} & \makecell{$-2.1$\\{\tiny$[-4.8, +0.6]$}} & \makecell{$-2.4$\\{\tiny$[-4.8, +0.1]$}} & \makecell{$-2.3$\\{\tiny$[-4.9, +0.4]$}} & \makecell{$-0.8$\\{\tiny$[-3.3, +1.8]$}} & \makecell{$\mathbf{-3.2}$\\{\tiny$[-5.8, -0.6]$}} & \makecell{$-1.1$\\{\tiny$[-3.5, +1.4]$}} \\
OFT & \makecell{$+1.1$\\{\tiny$[-1.1, +3.3]$}} & \makecell{$-1.4$\\{\tiny$[-3.6, +0.8]$}} & \makecell{$\mathbf{-5.0}$\\{\tiny$[-7.5, -2.6]$}} & \makecell{$\mathbf{-7.8}$\\{\tiny$[-10.4, -5.3]$}} & \makecell{$\mathbf{+3.4}$\\{\tiny$[+1.1, +5.6]$}} & \makecell{$-1.1$\\{\tiny$[-3.3, +0.9]$}} & \makecell{$\mathbf{+2.5}$\\{\tiny$[+0.4, +4.8]$}} & \makecell{$+1.5$\\{\tiny$[-0.5, +3.6]$}} & \makecell{$\mathbf{-2.9}$\\{\tiny$[-5.1, -0.6]$}} \\
NEO-VLA & \makecell{$+1.1$\\{\tiny$[-0.6, +2.9]$}} & \makecell{$+0.6$\\{\tiny$[-1.3, +2.5]$}} & \makecell{$+1.3$\\{\tiny$[-0.5, +3.0]$}} & \makecell{$-0.9$\\{\tiny$[-2.8, +0.9]$}} & \makecell{$+1.4$\\{\tiny$[-0.5, +3.1]$}} & \makecell{$+1.6$\\{\tiny$[-0.3, +3.4]$}} & \makecell{$+0.4$\\{\tiny$[-1.5, +2.3]$}} & \makecell{$-0.1$\\{\tiny$[-2.1, +1.6]$}} & \makecell{$+1.5$\\{\tiny$[-0.3, +3.3]$}} \\
\bottomrule
\end{tabular}\end{cvlafit}
\end{table}

\begin{table}[!tp]
\centering
\caption{\textbf{Main results on RoboMME with 95\% intervals.} Success gain in points over the instruction-only policy of the same family, paired as in \cref{app:variance}. Bold marks an interval that excludes zero.}
\label{tab:ci-robomme}
\footnotesize
\setlength{\tabcolsep}{3pt}
\begin{cvlafit}\begin{tabular}{@{}l*{9}{c}@{}}
\toprule
Family & Appear. & State & Prop. & Past act. & Past obs. & Next & Remain. & Motion & Disp. \\
\midrule
\piFive & \makecell{$+1.9$\\{\tiny$[-0.5, +4.4]$}} & \makecell{$+0.5$\\{\tiny$[-2.0, +3.0]$}} & \makecell{$-0.3$\\{\tiny$[-2.5, +2.0]$}} & \makecell{$\mathbf{+9.3}$\\{\tiny$[+6.6, +12.0]$}} & \makecell{$\mathbf{+29.4}$\\{\tiny$[+26.3, +32.4]$}} & \makecell{$\mathbf{+32.0}$\\{\tiny$[+28.9, +35.0]$}} & \makecell{$\mathbf{+13.5}$\\{\tiny$[+10.8, +16.5]$}} & \makecell{$\mathbf{+19.8}$\\{\tiny$[+16.9, +22.5]$}} & \makecell{$\mathbf{+48.5}$\\{\tiny$[+45.6, +51.4]$}} \\
GR00T & \makecell{$+1.8$\\{\tiny$[-0.4, +3.9]$}} & \makecell{$\mathbf{+2.5}$\\{\tiny$[+0.3, +4.9]$}} & \makecell{$+2.0$\\{\tiny$[-0.4, +4.3]$}} & \makecell{$\mathbf{+10.3}$\\{\tiny$[+7.8, +12.6]$}} & \makecell{$\mathbf{+9.4}$\\{\tiny$[+6.8, +11.9]$}} & \makecell{$\mathbf{+30.6}$\\{\tiny$[+27.8, +33.5]$}} & \makecell{$\mathbf{+15.6}$\\{\tiny$[+13.1, +18.3]$}} & \makecell{$\mathbf{+10.6}$\\{\tiny$[+7.9, +13.4]$}} & \makecell{$\mathbf{+54.3}$\\{\tiny$[+51.1, +57.1]$}} \\
Hy-VLA & \makecell{$+0.8$\\{\tiny$[-1.9, +3.1]$}} & \makecell{$-0.9$\\{\tiny$[-3.8, +1.8]$}} & \makecell{$-0.4$\\{\tiny$[-2.8, +2.1]$}} & \makecell{$\mathbf{+4.4}$\\{\tiny$[+1.5, +7.1]$}} & \makecell{$\mathbf{+12.6}$\\{\tiny$[+9.6, +15.6]$}} & \makecell{$\mathbf{+22.8}$\\{\tiny$[+19.9, +25.5]$}} & \makecell{$\mathbf{+8.0}$\\{\tiny$[+5.0, +11.0]$}} & \makecell{$\mathbf{+10.1}$\\{\tiny$[+7.1, +13.1]$}} & \makecell{$\mathbf{+54.3}$\\{\tiny$[+51.4, +57.3]$}} \\
X-VLA & \makecell{$+0.8$\\{\tiny$[-2.0, +3.4]$}} & \makecell{$+0.1$\\{\tiny$[-2.5, +2.6]$}} & \makecell{$-0.4$\\{\tiny$[-3.0, +2.1]$}} & \makecell{$\mathbf{+6.9}$\\{\tiny$[+4.0, +9.8]$}} & \makecell{$\mathbf{+4.0}$\\{\tiny$[+1.1, +6.8]$}} & \makecell{$\mathbf{+19.8}$\\{\tiny$[+16.5, +23.0]$}} & \makecell{$\mathbf{+11.4}$\\{\tiny$[+8.6, +14.4]$}} & \makecell{$\mathbf{+12.1}$\\{\tiny$[+9.0, +15.0]$}} & \makecell{$\mathbf{+46.8}$\\{\tiny$[+43.8, +49.8]$}} \\
OFT & \makecell{$-0.1$\\{\tiny$[-2.3, +2.0]$}} & \makecell{$\mathbf{+3.0}$\\{\tiny$[+0.6, +5.4]$}} & \makecell{$\mathbf{+2.9}$\\{\tiny$[+0.6, +5.1]$}} & \makecell{$+1.8$\\{\tiny$[-0.5, +3.9]$}} & \makecell{$+1.4$\\{\tiny$[-0.8, +3.5]$}} & \makecell{$+1.6$\\{\tiny$[-0.6, +3.9]$}} & \makecell{$\mathbf{+7.4}$\\{\tiny$[+4.9, +9.9]$}} & \makecell{$\mathbf{+12.0}$\\{\tiny$[+9.3, +14.6]$}} & \makecell{$\mathbf{+22.9}$\\{\tiny$[+19.5, +26.1]$}} \\
NEO-VLA & \makecell{$\mathbf{-2.5}$\\{\tiny$[-4.8, -0.4]$}} & \makecell{$+1.5$\\{\tiny$[-0.9, +3.8]$}} & \makecell{$\mathbf{-2.9}$\\{\tiny$[-5.3, -0.6]$}} & \makecell{$\mathbf{+4.4}$\\{\tiny$[+1.6, +7.1]$}} & \makecell{$\mathbf{+8.0}$\\{\tiny$[+5.0, +11.0]$}} & \makecell{$\mathbf{+25.6}$\\{\tiny$[+22.5, +28.8]$}} & \makecell{$\mathbf{+11.4}$\\{\tiny$[+8.5, +14.1]$}} & \makecell{$\mathbf{+14.0}$\\{\tiny$[+11.0, +17.0]$}} & \makecell{$\mathbf{+48.8}$\\{\tiny$[+45.6, +51.8]$}} \\
\bottomrule
\end{tabular}\end{cvlafit}
\end{table}

\begin{table}[!tp]
\centering
\caption{\textbf{Main results on RoboCasa365 with 95\% intervals.} Success gain in points over the instruction-only policy of the same family, paired as in \cref{app:variance}. Bold marks an interval that excludes zero.}
\label{tab:ci-robocasa365}
\footnotesize
\setlength{\tabcolsep}{3pt}
\begin{cvlafit}\begin{tabular}{@{}l*{9}{c}@{}}
\toprule
Family & Appear. & State & Prop. & Past act. & Past obs. & Next & Remain. & Motion & Disp. \\
\midrule
\piFive & \makecell{$-0.9$\\{\tiny$[-5.0, +3.4]$}} & \makecell{$+2.7$\\{\tiny$[-1.7, +6.7]$}} & \makecell{$+1.3$\\{\tiny$[-3.0, +5.3]$}} & \makecell{$-0.5$\\{\tiny$[-4.4, +3.6]$}} & \makecell{$+1.7$\\{\tiny$[-2.2, +5.8]$}} & \makecell{$\mathbf{+5.8}$\\{\tiny$[+1.7, +10.0]$}} & \makecell{$+2.2$\\{\tiny$[-1.9, +6.1]$}} & \makecell{$\mathbf{+7.3}$\\{\tiny$[+3.3, +11.4]$}} & \makecell{$\mathbf{+5.3}$\\{\tiny$[+0.9, +9.5]$}} \\
GR00T & \makecell{$-0.3$\\{\tiny$[-4.4, +3.6]$}} & \makecell{$+3.3$\\{\tiny$[-1.1, +7.5]$}} & \makecell{$-0.3$\\{\tiny$[-4.4, +3.8]$}} & \makecell{$-0.2$\\{\tiny$[-4.2, +3.9]$}} & \makecell{$+3.1$\\{\tiny$[-0.9, +7.2]$}} & \makecell{$\mathbf{+6.7}$\\{\tiny$[+2.5, +11.3]$}} & \makecell{$+3.4$\\{\tiny$[-0.8, +7.7]$}} & \makecell{$\mathbf{+6.7}$\\{\tiny$[+2.5, +10.9]$}} & \makecell{$\mathbf{+11.3}$\\{\tiny$[+7.0, +15.6]$}} \\
Hy-VLA & \makecell{$+0.2$\\{\tiny$[-3.8, +4.1]$}} & \makecell{$+3.0$\\{\tiny$[-1.1, +7.0]$}} & \makecell{$+3.8$\\{\tiny$[-0.2, +7.8]$}} & \makecell{$+2.8$\\{\tiny$[-1.3, +6.7]$}} & \makecell{$\mathbf{+4.7}$\\{\tiny$[+0.9, +8.4]$}} & \makecell{$\mathbf{+7.8}$\\{\tiny$[+3.8, +12.0]$}} & \makecell{$+2.3$\\{\tiny$[-1.6, +6.4]$}} & \makecell{$\mathbf{+11.6}$\\{\tiny$[+7.5, +15.9]$}} & \makecell{$\mathbf{+19.1}$\\{\tiny$[+14.8, +23.4]$}} \\
NEO-VLA & \makecell{$-0.5$\\{\tiny$[-4.8, +4.1]$}} & \makecell{$+3.0$\\{\tiny$[-1.3, +7.0]$}} & \makecell{$+0.5$\\{\tiny$[-3.8, +4.7]$}} & \makecell{$\mathbf{+4.7}$\\{\tiny$[+0.5, +9.1]$}} & \makecell{$+3.3$\\{\tiny$[-0.9, +7.7]$}} & \makecell{$+3.6$\\{\tiny$[-1.1, +8.1]$}} & \makecell{$\mathbf{+4.5}$\\{\tiny$[+0.3, +8.8]$}} & \makecell{$+3.9$\\{\tiny$[-0.5, +8.4]$}} & \makecell{$\mathbf{+8.6}$\\{\tiny$[+4.4, +13.0]$}} \\
\bottomrule
\end{tabular}\end{cvlafit}
\end{table}

\begin{table}[!tp]
\centering
\caption{\textbf{Gains by task on LIBERO and RoboMME.} Success gain in points over the instruction-only policy, averaged over the six families. LIBERO rows average the ten tasks of a suite, with 20 episodes per task and family. RoboMME rows have 50 episodes per task and family. Columns as in \cref{tab:main}.}
\label{tab:task-gains}
\footnotesize
\setlength{\tabcolsep}{4pt}
\begin{cvlafit}\begin{tabular}{@{}l*{9}{c}@{}}
\toprule
 & Appear. & State & Prop. & Past act. & Past obs. & Next & Remain. & Motion & Disp. \\
\midrule
\multicolumn{10}{@{}l}{\textbf{LIBERO}, by suite} \\
\quad Long & $+0.1$ & $+2.0$ & $-0.8$ & $+0.1$ & $-1.4$ & $+0.7$ & $+1.8$ & $+1.4$ & $+0.3$ \\
\quad Goal & $-0.3$ & $+0.1$ & $-2.0$ & $-5.7$ & $+0.2$ & $-1.0$ & $+0.9$ & $-0.4$ & $+0.4$ \\
\quad Object & $+0.8$ & $+0.5$ & $0.0$ & $+1.5$ & $-0.1$ & $-0.3$ & $+0.2$ & $+0.4$ & $+1.2$ \\
\quad Spatial & $+1.3$ & $0.0$ & $-0.8$ & $-1.0$ & $-0.3$ & $+0.3$ & $+0.8$ & $+1.0$ & $+0.8$ \\
\midrule
\multicolumn{10}{@{}l}{\textbf{RoboMME}, by task} \\
\quad BinFill & $+2.7$ & $+2.3$ & $+0.3$ & $+16.3$ & $+1.7$ & $+26.3$ & $+16.7$ & $+19.3$ & $+44.0$ \\
\quad ButtonUnmask & $+2.0$ & $+1.0$ & $-3.3$ & $+0.3$ & $+4.3$ & $+5.0$ & $+0.3$ & $+9.7$ & $+65.3$ \\
\quad ButtonUnmaskSwap & $+3.7$ & $+0.3$ & $+1.3$ & $+0.7$ & $+5.0$ & $+4.3$ & $+1.0$ & $+12.7$ & $+68.0$ \\
\quad InsertPeg & $+1.0$ & $+1.3$ & $+0.7$ & $+2.0$ & $+10.0$ & $+5.7$ & $+1.7$ & $+0.7$ & $+3.3$ \\
\quad MoveCube & $-7.0$ & $+1.7$ & $-3.3$ & $-2.3$ & $+28.0$ & $+28.7$ & $+31.3$ & $+9.7$ & $+19.7$ \\
\quad PatternLock & $-0.3$ & $+0.7$ & $-0.3$ & $+1.3$ & $+29.3$ & $+60.3$ & $0.0$ & $+0.7$ & $+1.3$ \\
\quad PickHighlight & $+1.3$ & $+2.0$ & $+2.7$ & $+1.7$ & $+13.0$ & $+22.7$ & $+1.7$ & $+7.7$ & $+64.0$ \\
\quad PickXtimes & $-3.7$ & $-2.0$ & $-2.0$ & $+22.7$ & $+2.0$ & $+29.0$ & $+30.0$ & $+34.7$ & $+36.7$ \\
\quad RouteStick & $+2.3$ & $+1.0$ & $+2.7$ & $+2.0$ & $+30.7$ & $+59.7$ & $+1.7$ & $0.0$ & $+0.7$ \\
\quad StopCube & $+0.7$ & $+2.3$ & $-0.7$ & $+2.0$ & $+1.7$ & $+43.7$ & $+28.7$ & $+35.7$ & $+36.3$ \\
\quad SwingXtimes & $+1.0$ & $+4.3$ & $+1.7$ & $+38.3$ & $+6.3$ & $+50.3$ & $+45.0$ & $+45.3$ & $+60.0$ \\
\quad VideoPlaceButton & $+1.0$ & $+3.0$ & $+1.3$ & $+3.0$ & $+12.7$ & $+0.3$ & $+1.0$ & $+6.0$ & $+68.7$ \\
\quad VideoPlaceOrder & $+0.7$ & $+3.7$ & $+1.3$ & $+4.0$ & $+12.0$ & $+2.0$ & $+4.0$ & $+6.0$ & $+69.0$ \\
\quad VideoRepick & $-0.7$ & $-2.0$ & $-1.0$ & $+12.0$ & $+0.3$ & $+15.3$ & $+15.3$ & $+17.0$ & $+68.0$ \\
\quad VideoUnmask & $0.0$ & $-5.0$ & $-1.3$ & $-4.7$ & $+8.3$ & $-2.7$ & $-4.0$ & $-1.0$ & $+63.7$ \\
\quad VideoUnmaskSwap & $+2.0$ & $+3.3$ & $+2.7$ & $-1.0$ & $+7.3$ & $+2.3$ & $+5.0$ & $+5.7$ & $+65.7$ \\
\bottomrule
\end{tabular}\end{cvlafit}
\end{table}

\begin{table}[!tp]
\centering
\caption{\textbf{Gains by task on RoboCasa365.} Success gain in points over the instruction-only policy evaluated together with each context policy, averaged over \piFive, GR00T, Hy-VLA and NEO-VLA, with 20 episodes per task and family. Columns as in \cref{tab:main}.}
\label{tab:task-robocasa}
\footnotesize
\setlength{\tabcolsep}{4pt}
\begin{cvlafit}\begin{tabular}{@{}l*{9}{c}@{}}
\toprule
Task & Appear. & State & Prop. & Past act. & Past obs. & Next & Remain. & Motion & Disp. \\
\midrule
ArrangeBreadBasket & $-2.5$ & $+5.0$ & $+3.8$ & $+2.5$ & $+3.8$ & $-3.8$ & $-7.5$ & $-2.5$ & $+10.0$ \\
ArrangeTea & $+5.0$ & $-5.0$ & $+10.0$ & $+2.5$ & $+2.5$ & $+7.5$ & $0.0$ & $+3.8$ & $+16.3$ \\
BreadSelection & $+5.0$ & $+5.0$ & $-2.5$ & $+5.0$ & $+3.8$ & $+10.0$ & $+5.0$ & $+30.0$ & $+27.5$ \\
CategorizeCondiments & $+5.0$ & $+10.0$ & $-1.3$ & $+10.0$ & $+2.5$ & $+6.3$ & $+6.3$ & $+10.0$ & $+33.8$ \\
CuttingToolSelection & $-11.3$ & $-5.0$ & $-8.8$ & $-5.0$ & $-6.3$ & $+8.8$ & $+1.3$ & $+5.0$ & $+20.0$ \\
DeliverStraw & $+3.8$ & $+6.3$ & $+2.5$ & $+2.5$ & $-2.5$ & $+12.5$ & $-5.0$ & $+16.3$ & $+33.8$ \\
GarnishPancake & $-3.8$ & $-12.5$ & $-10.0$ & $-3.8$ & $-3.8$ & $-5.0$ & $-1.3$ & $-12.5$ & $-3.8$ \\
GatherTableware & $+8.8$ & $-2.5$ & $+7.5$ & $0.0$ & $+12.5$ & $+7.5$ & $+2.5$ & $-2.5$ & $-3.8$ \\
GetToastedBread & $-6.3$ & $+7.5$ & $+1.3$ & $+12.5$ & $+8.8$ & $+16.3$ & $+10.0$ & $+3.8$ & $+3.8$ \\
HeatKebabSandwich & $-10.0$ & $-1.3$ & $-3.8$ & $-3.8$ & $+1.3$ & $+6.3$ & $-1.3$ & $+8.8$ & $+6.3$ \\
KettleBoiling & $-7.5$ & $0.0$ & $+1.3$ & $-6.3$ & $+6.3$ & $+7.5$ & $+1.3$ & $-5.0$ & $-1.3$ \\
LoadDishwasher & $+5.0$ & $+25.0$ & $+16.3$ & $+12.5$ & $+22.5$ & $+1.3$ & $+7.5$ & $+2.5$ & $+32.5$ \\
MakeIceLemonade & $+11.3$ & $+2.5$ & $+2.5$ & $+3.8$ & $+8.8$ & $+3.8$ & $-1.3$ & $+6.3$ & $-7.5$ \\
PackIdenticalLunches & $+11.3$ & $+3.8$ & $+5.0$ & $-6.3$ & $+1.3$ & $+1.3$ & $+2.5$ & $-5.0$ & $+2.5$ \\
PanTransfer & $-12.5$ & $-2.5$ & $-7.5$ & $-3.8$ & $-2.5$ & $+10.0$ & $-1.3$ & $+15.0$ & $+8.8$ \\
PortionHotDogs & $-10.0$ & $-2.5$ & $0.0$ & $+2.5$ & $+6.3$ & $0.0$ & $-3.8$ & $+7.5$ & $-3.8$ \\
PreSoakPan & $0.0$ & $0.0$ & $+1.3$ & $-7.5$ & $0.0$ & $+1.3$ & $-6.3$ & $+15.0$ & $+3.8$ \\
PrepareCoffee & $-1.3$ & $+11.3$ & $-6.3$ & $+21.3$ & $+2.5$ & $+18.8$ & $+1.3$ & $0.0$ & $+10.0$ \\
RecycleBottlesByType & $0.0$ & $+15.0$ & $+1.3$ & $+8.8$ & $+11.3$ & $+5.0$ & $-1.3$ & $+5.0$ & $-8.8$ \\
RinseSinkBasin & $-3.8$ & $-10.0$ & $+6.3$ & $+7.5$ & $+5.0$ & $+1.3$ & $-3.8$ & $+18.8$ & $+12.5$ \\
ScrubCuttingBoard & $+6.3$ & $-3.8$ & $+12.5$ & $-6.3$ & $-2.5$ & $+25.0$ & $+18.8$ & $+17.5$ & $+16.3$ \\
SearingMeat & $-2.5$ & $+1.3$ & $+6.3$ & $-2.5$ & $-7.5$ & $+12.5$ & $+10.0$ & $+7.5$ & $+25.0$ \\
SeparateFreezerRack & $-2.5$ & $-10.0$ & $-12.5$ & $+6.3$ & $+6.3$ & $+1.3$ & $-3.8$ & $+7.5$ & $+2.5$ \\
SetUpCuttingStation & $-1.3$ & $+5.0$ & $-5.0$ & $+5.0$ & $-5.0$ & $+3.8$ & $+7.5$ & $+10.0$ & $+5.0$ \\
StackBowlsCabinet & $0.0$ & $+5.0$ & $-3.8$ & $0.0$ & $-1.3$ & $+1.3$ & $+5.0$ & $+2.5$ & $-1.3$ \\
SteamInMicrowave & $+6.3$ & $+12.5$ & $+7.5$ & $-5.0$ & $+1.3$ & $+17.5$ & $+23.8$ & $+25.0$ & $+48.8$ \\
StirVegetables & $+10.0$ & $+7.5$ & $+8.8$ & $+5.0$ & $+10.0$ & $+13.8$ & $+5.0$ & $+8.8$ & $+5.0$ \\
StoreLeftoversInBowl & $-16.3$ & $-2.5$ & $+7.5$ & $-5.0$ & $0.0$ & $-6.3$ & $+6.3$ & $-1.3$ & $+3.8$ \\
WaffleReheat & $+5.0$ & $+11.3$ & $+8.8$ & $+5.0$ & $+17.5$ & $0.0$ & $+7.5$ & $+11.3$ & $+17.5$ \\
WashFruitColander & $+5.0$ & $+11.3$ & $-7.5$ & $+5.0$ & $+6.3$ & $+1.3$ & $+8.8$ & $+12.5$ & $+11.3$ \\
WashLettuce & $+1.3$ & $0.0$ & $-1.3$ & $+1.3$ & $0.0$ & $+5.0$ & $+7.5$ & $+6.3$ & $+11.3$ \\
WeighIngredients & $-10.0$ & $+7.5$ & $+1.3$ & $-8.8$ & $-6.3$ & $0.0$ & $-1.3$ & $+8.8$ & $+16.3$ \\
\bottomrule
\end{tabular}\end{cvlafit}
\end{table}

\begin{table}[!tp]
\centering
\caption{\textbf{Memory texts on LIBERO-Mem, by family and task group.} Gain in points over the instruction-only policy, paired by episode (20 episodes per task, one training seed per arm), with the 95\% interval. Bold marks an interval that excludes zero.}
\label{tab:iv-data-libero}
\footnotesize
\setlength{\tabcolsep}{6pt}
\begin{cvlafit}\begin{tabular}{@{}llll@{}}
\toprule
Family and tasks & Past actions & Past observations & Both \\
\midrule
\piFive, all ten tasks & $\mathbf{+22.0}$ {\tiny$[+15.0, +28.5]$} & $\mathbf{+10.0}$ {\tiny$[+4.0, +15.5]$} & $\mathbf{+39.0}$ {\tiny$[+31.5, +45.5]$} \\
\quad six put-back tasks & $\mathbf{+35.0}$ {\tiny$[+24.2, +45.0]$} & $-4.2$ {\tiny$[-11.7, +3.3]$} & $\mathbf{+45.0}$ {\tiny$[+35.0, +55.0]$} \\
\quad two swap and rotation tasks & $+2.5$ {\tiny$[-12.5, +17.5]$} & $\mathbf{+57.5}$ {\tiny$[+40.0, +72.5]$} & $\mathbf{+57.5}$ {\tiny$[+40.0, +72.5]$} \\
\quad two basket tasks & $+2.5$ {\tiny$[0.0, +7.5]$} & $+5.0$ {\tiny$[0.0, +12.5]$} & $+2.5$ {\tiny$[-5.0, +10.0]$} \\
\addlinespace
GR00T, all ten tasks & $\mathbf{+51.0}$ {\tiny$[+45.5, +56.5]$} & $\mathbf{+9.0}$ {\tiny$[+3.0, +14.5]$} & $\mathbf{+57.0}$ {\tiny$[+51.5, +62.5]$} \\
\quad six put-back tasks & $\mathbf{+77.5}$ {\tiny$[+70.0, +85.0]$} & $-5.0$ {\tiny$[-11.7, +0.8]$} & $\mathbf{+80.8}$ {\tiny$[+73.3, +87.5]$} \\
\quad two swap and rotation tasks & $+5.0$ {\tiny$[-7.5, +17.5]$} & $\mathbf{+42.5}$ {\tiny$[+22.5, +60.0]$} & $\mathbf{+25.0}$ {\tiny$[+12.5, +40.0]$} \\
\quad two basket tasks & $\mathbf{+17.5}$ {\tiny$[+7.5, +30.0]$} & $\mathbf{+17.5}$ {\tiny$[+7.5, +30.0]$} & $\mathbf{+17.5}$ {\tiny$[+7.5, +30.0]$} \\
\addlinespace
Hy-VLA, all ten tasks & $\mathbf{+9.0}$ {\tiny$[+4.5, +13.5]$} & $+3.5$ {\tiny$[-0.5, +7.0]$} & $\mathbf{+8.0}$ {\tiny$[+4.0, +12.5]$} \\
\quad six put-back tasks & $\mathbf{+5.8}$ {\tiny$[+2.5, +10.0]$} & $+0.8$ {\tiny$[0.0, +2.5]$} & $\mathbf{+8.3}$ {\tiny$[+4.2, +12.5]$} \\
\quad two swap and rotation tasks & $+7.5$ {\tiny$[-7.5, +22.5]$} & $\mathbf{+10.0}$ {\tiny$[+2.5, +20.0]$} & $-5.0$ {\tiny$[-20.0, +7.5]$} \\
\quad two basket tasks & $\mathbf{+20.0}$ {\tiny$[+10.0, +32.5]$} & $+5.0$ {\tiny$[-12.5, +22.5]$} & $\mathbf{+20.0}$ {\tiny$[+10.0, +32.5]$} \\
\addlinespace
X-VLA, all ten tasks & $\mathbf{+25.0}$ {\tiny$[+19.0, +31.0]$} & $+2.5$ {\tiny$[-2.0, +7.0]$} & $\mathbf{+21.5}$ {\tiny$[+15.5, +28.0]$} \\
\quad six put-back tasks & $\mathbf{+39.2}$ {\tiny$[+30.0, +48.3]$} & $+4.2$ {\tiny$[-3.3, +10.8]$} & $\mathbf{+31.7}$ {\tiny$[+23.3, +40.8]$} \\
\quad two swap and rotation tasks & $+10.0$ {\tiny$[0.0, +22.5]$} & $0.0$ {\tiny$[-7.5, +7.5]$} & $\mathbf{+15.0}$ {\tiny$[+2.5, +27.5]$} \\
\quad two basket tasks & $-2.5$ {\tiny$[-12.5, +5.0]$} & $0.0$ {\tiny$[-7.5, +7.5]$} & $-2.5$ {\tiny$[-10.0, +5.0]$} \\
\addlinespace
OFT, all ten tasks & $\mathbf{+9.5}$ {\tiny$[+3.5, +15.0]$} & $-1.0$ {\tiny$[-6.5, +4.5]$} & $\mathbf{+22.0}$ {\tiny$[+15.0, +28.0]$} \\
\quad six put-back tasks & $\mathbf{+18.3}$ {\tiny$[+11.7, +25.8]$} & $+5.0$ {\tiny$[-1.7, +11.7]$} & $\mathbf{+30.8}$ {\tiny$[+21.7, +40.0]$} \\
\quad two swap and rotation tasks & $+2.5$ {\tiny$[-12.5, +17.5]$} & $-7.5$ {\tiny$[-22.5, +7.5]$} & $+12.5$ {\tiny$[-5.0, +30.0]$} \\
\quad two basket tasks & $-10.0$ {\tiny$[-22.5, +2.5]$} & $-12.5$ {\tiny$[-25.0, 0.0]$} & $+5.0$ {\tiny$[0.0, +12.5]$} \\
\addlinespace
NEO-VLA, all ten tasks & $-0.5$ {\tiny$[-5.5, +4.5]$} & $-3.5$ {\tiny$[-7.0, 0.0]$} & $+2.0$ {\tiny$[-3.5, +7.5]$} \\
\quad six put-back tasks & $+1.7$ {\tiny$[-4.2, +7.5]$} & $-1.7$ {\tiny$[-6.7, +3.3]$} & $+5.0$ {\tiny$[-1.7, +11.7]$} \\
\quad two swap and rotation tasks & $-2.5$ {\tiny$[-10.0, +5.0]$} & $-5.0$ {\tiny$[-15.0, +5.0]$} & $-2.5$ {\tiny$[-12.5, +7.5]$} \\
\quad two basket tasks & $-5.0$ {\tiny$[-22.5, +12.5]$} & $-7.5$ {\tiny$[-17.5, 0.0]$} & $-2.5$ {\tiny$[-17.5, +12.5]$} \\
\bottomrule
\end{tabular}\end{cvlafit}
\end{table}

\paragraph{Which kind of memory helps on each task?}
\cref{tab:main-combined} reports gains from combining context types.
On LIBERO-Mem, the relative gains from past actions and past observations reverse across task groups (\cref{tab:iv-data-libero}).
On the six put-back tasks, GR00T gains 77.5 points with past actions and loses 5.0 with past observations relative to the instruction-only policy.
On the two swap and rotation tasks, the gains are 5.0 and 42.5 points, respectively.
We see the same reversal for \piFive{}, from $+35.0$ and $-4.2$ points to $+2.5$ and $+57.5$.
Each condition uses one training seed and 20 episodes per task.

Past actions help five families on the put-back tasks. NEO-VLA shows no clear gain in any task group.
On the swap and rotation tasks, past observations also help Hy-VLA, with no clear gain for X-VLA or OpenVLA-OFT.
Across all ten tasks, however, combining both types of memory raises OpenVLA-OFT success from 37.0\% with past actions alone to 49.5\%, a gain of 12.5 points $[+5.5,+20.0]$.

\paragraph{Does visible state add to displacement?}
On LIBERO-Mem, we independently vary whether the policy receives visible state (object state, spatial layout and robot state) and displacement.
Each policy is paired with its instruction-only baseline on 200 episodes by task and initial state.
For \piFive{}, GR00T and NEO-VLA, respectively, visible state alone changes success by $-2.0$ $[-8.0,+3.5]$, $-1.5$ $[-6.5,+3.5]$ and $-2.5$ $[-7.5,+3.0]$ points.
Displacement alone raises \piFive{} from 32.5\% to 56.5\% ($+24.0$ $[+18.0,+30.5]$) and GR00T from 27.5\% to 85.0\% ($+57.5$ $[+51.0,+63.5]$). NEO-VLA gains 2.0 points $[-2.5,+6.5]$.

Adding visible state to displacement leaves \piFive{} at 56.5\% and brings GR00T to 80.5\%.
With both texts, NEO-VLA gains 2.5 points $[-2.0,+7.0]$ over instruction only. We find no consistent additional gain from visible state.

\subsection{Information vs.\ Tokens}
\label{app:info-tokens}
\label{app:controls}
\label{sec:supp-controls}

\paragraph{Does \ic still predict gains when we exclude prediction content?}
Across 146 policies on RoboMME, the rank correlation of success gain with \ic is 0.76, compared with 0.03 for token count (\cref{tab:corr}).
Excluding all texts with \LPre{} content leaves 75 policies and lowers the correlation with \ic to 0.28 $[-0.18,+0.65]$.
The same restriction changes the correlation from 0.25 to $-0.23$ on LIBERO and from 0.53 to $-0.57$ on RoboCasa365.
Thus part of the overall association reflects the difference between texts with and without prediction content. Among texts without it, \ic does not reliably rank the gains.

\begin{table}[!tp]
\centering
\caption{\textbf{Rank correlation of the success gain with \ic and with the token count.} One cell is one policy trained with one context at 100\% data. The right block leaves out the contexts with \LPre{} content. The LIBERO-Mem row has the nine memory cells of \piFive, GR00T and NEO-VLA only.}
\label{tab:corr}
\footnotesize
\setlength{\tabcolsep}{3.5pt}
\begin{cvlafit}\begin{tabular}{@{}lrccrcc@{}}
\toprule
 & \multicolumn{3}{c}{All contexts} & \multicolumn{3}{c}{Without \LPre} \\
\cmidrule(lr){2-4}\cmidrule(lr){5-7}
Benchmark & Cells & \ic & Tokens & Cells & \ic & Tokens \\
\midrule
LIBERO & 58 & $+0.25$ & $+0.15$ & 25 & $-0.23$ & $+0.01$ \\
LIBERO-Mem & 9 & $+0.16$ & $+0.16$ & -- & -- & -- \\
RoboMME & 146 & $+0.76$ & $+0.03$ & 75 & $+0.28$ & $-0.33$ \\
RoboCasa365 & 23 & $+0.53$ & $-0.51$ & 14 & $-0.57$ & $+0.14$ \\
\bottomrule
\end{tabular}\end{cvlafit}
\end{table}

\begin{table}[!tp]
\centering
\caption{\textbf{Three training seeds of the lengthened memory text for \piFive{} on RoboMME.} Success in \%, 50 episodes per task. Hidden cube: ButtonUnmask, ButtonUnmaskSwap, VideoUnmask and VideoUnmaskSwap. The default length uses the raised text limit of the long texts.}
\label{tab:length-seeds}
\footnotesize
\setlength{\tabcolsep}{4pt}
\begin{cvlafit}\begin{tabular}{@{}llccc@{}}
\toprule
Training text & Seed & All 16 & Hidden cube (4) & Other (12) \\
\midrule
\multirow{3}{*}{Default length} & 0 & 59.9 & 70.5 & 56.3 \\
 & 1 & 62.2 & 72.0 & 59.0 \\
 & 2 & 63.0 & 70.5 & 60.5 \\
\midrule
\multirow{3}{*}{Rewritten $\times2$} & 0 & 54.9 & 53.0 & 55.5 \\
 & 1 & 43.8 & 14.5 & 53.5 \\
 & 2 & 32.6 & 17.0 & 37.8 \\
\midrule
\multirow{3}{*}{Rewritten $\times4$} & 0 & 53.9 & 51.0 & 54.8 \\
 & 1 & 53.0 & 55.0 & 52.3 \\
 & 2 & 53.0 & 55.5 & 52.2 \\
\midrule
\multirow{3}{*}{Padded} & 0 & 47.4 & 29.5 & 53.3 \\
 & 1 & 53.4 & 48.0 & 55.2 \\
 & 2 & 46.8 & 34.0 & 51.0 \\
\bottomrule
\end{tabular}\end{cvlafit}
\end{table}

\begin{table}[!tp]
\centering
\caption{\textbf{Padded memory text on RoboMME, by task group.} Success in \% with the default text and with the padded text, and the change in points, over all 16 tasks, the five tasks whose names begin with Video and the other eleven (800 episodes per policy: 250 and 550), seed 0. Changes are computed before rounding. Text limit: the limit in training, in tokens of the family's tokenizer. Except for OpenVLA-OFT, the two policies of a family share the text limit and are evaluated together on the same episodes. $^{a}$Same-batch difference under the shared 1{,}280-token limit (\cref{tab:reliance} compares against the 256-token default run). $^{b}$Default text under 256 tokens, evaluated separately, and padded text under 1{,}152.}
\label{tab:padsplit}
\footnotesize
\setlength{\tabcolsep}{4.5pt}
\begin{cvlafit}\begin{tabular}{@{}lcccccccccc@{}}
\toprule
 & & \multicolumn{3}{c}{Default text} & \multicolumn{3}{c}{Padded text} & \multicolumn{3}{c}{Change} \\
\cmidrule(lr){3-5}\cmidrule(lr){6-8}\cmidrule(l){9-11}
Family & Text limit & All 16 & Video (5) & Other (11) & All 16 & Video (5) & Other (11) & All 16 & Video (5) & Other (11) \\
\midrule
\piFive & 1{,}032 & 59.9 & 69.2 & 55.6 & 47.4 & 56.0 & 43.5 & $-12.5$ & $-13.2$ & $-12.2$ \\
GR00T & none & 31.9 & 32.4 & 31.6 & 36.1 & 44.0 & 32.5 & $+4.2$ & $+11.6$ & $+0.9$ \\
Hy-VLA & 1{,}048 & 42.6 & 35.6 & 45.8 & 40.2 & 30.4 & 44.7 & $-2.4$ & $-5.2$ & $-1.1$ \\
OpenVLA-OFT & 256, 1{,}152$^{b}$ & 14.8 & 15.6 & 14.4 & 7.1 & 8.0 & 6.7 & $-7.6$ & $-7.6$ & $-7.6$ \\
NEO-VLA & 1{,}280 & 26.8 & 19.6 & 30.0 & 45.1 & 59.6 & 38.5 & $+18.4^{a}$ & $+40.0$ & $+8.5$ \\
\bottomrule
\end{tabular}\end{cvlafit}
\end{table}

\paragraph{How we vary length.}
We rewrite the context fields to twice or four times their original length on RoboMME and four times their length on the other three benchmarks. These factors refer to the fields alone.
An offline language model rewrites the templates. A program fills in objects, counts and coordinates, then decodes each line to check that it preserves the original information.
On RoboMME, a rule-based expansion supplies neutral phrasing when no usable rewrite is available.

For the padding control on RoboMME, we repeat a set of 50 generic sentences about the robot, simulator and cameras to bring the prompt to roughly 1{,}000 tokens.
They contain no numbers, colours or task names. Every episode and frame of a given task receives the same passage, so the passage cannot distinguish episodes of that task.
For \piFive{}, the padded prompts also reach token positions beyond those seen in pretraining.

\paragraph{Rewritten texts.}
On RoboMME we train \piFive{} with the same raised text limit for all four conditions, using three seeds per condition (\cref{tab:length-seeds}).
All nine policies with longer text score below the lowest of the three default-length policies.
The standard deviation of success across seeds is 3.7 points with padding and 11.1 with the $2\times$ rewrite. These are deviations of individual success rates. \cref{tab:seeds} instead reports the variability of paired gains.

The three $2\times$ runs use identical text, code and training settings and reach the same training loss.
Yet on the 200 hidden-cube episodes, seeds 1 and 2 solve just 27 to 43 episodes at every evaluated checkpoint, close to the 27 to 36 solved by the instruction-only policy.
Seed~0 solves 48 at 10{,}000 steps and improves at every later checkpoint.

On the other three benchmarks, we evaluate the default and $4\times$ variants together on the same episodes. No rewrite gains more than 0.8 points over default length.
On LIBERO, after 90{,}000 steps, \piFive{} scores 97.8\% with the rewrite and 97.0\% with default length at the same raised limit, compared with 98.0\% at the original limit.
On LIBERO-Mem, rewriting memory changes success by $-5.5$ $[-11.0,-0.5]$ points for GR00T and $-3.5$ $[-11.0,+3.5]$ for \piFive{}. Raising the limit alone changes \piFive{} by 0.0 $[-7.0,+7.0]$ points.
On RoboCasa365, rewriting displacement changes success by $-2.3$ $[-6.3,+1.7]$, $-5.2$ $[-9.4,-0.9]$ and $-4.0$ $[-8.4,+0.2]$ points for \piFive{}, GR00T and Hy-VLA. These policies still exceed instruction only by 3.3, 11.1 and 13.7 points, respectively.

\paragraph{Padded texts.}
Of the five families in \cref{tab:padsplit}, only GR00T and NEO-VLA gain with padding, by 4.2 and 18.4 points.
Most of the gain comes from the five tasks whose names start with Video.
NEO-VLA gains 40.0 points on these five and 8.5 on the other eleven. Rewriting at $2\times$ and $4\times$ adds only 2.0 and 1.2 points on the five Video tasks.

Both NEO-VLA policies in \cref{tab:padsplit} use a 1{,}280-token limit. The 21.0-point gain in \cref{tab:reliance} uses a default policy with a 256-token limit.
Raising the limit alone changes success by $+0.4$ $[-2.8,+3.4]$ points, with no truncation at either limit. Only OpenVLA-OFT uses different limits for the two conditions in \cref{tab:padsplit}.

Replacing the passage at test time with an equal-length block of \texttt{none} yields 22.5\% success for NEO-VLA and 6.0\% for GR00T. Removing the passage yields 26.9\% and 21.4\%, respectively.
Preserving length alone is insufficient. Because the substitution also changes familiar text, this test cannot establish that the passage serves only as a task identifier.
With seed~0, \piFive{} trained on placeholders scores 55.2\%, compared with 47.4\% for the generic sentences and 59.9\% for default length at the same limit.

\subsection{Information, Data, and Loss Scaling}
\label{app:scaling}
\label{sec:supp-scaling}

\begin{figure}[!tp]
\centering
\includegraphics[width=\textwidth]{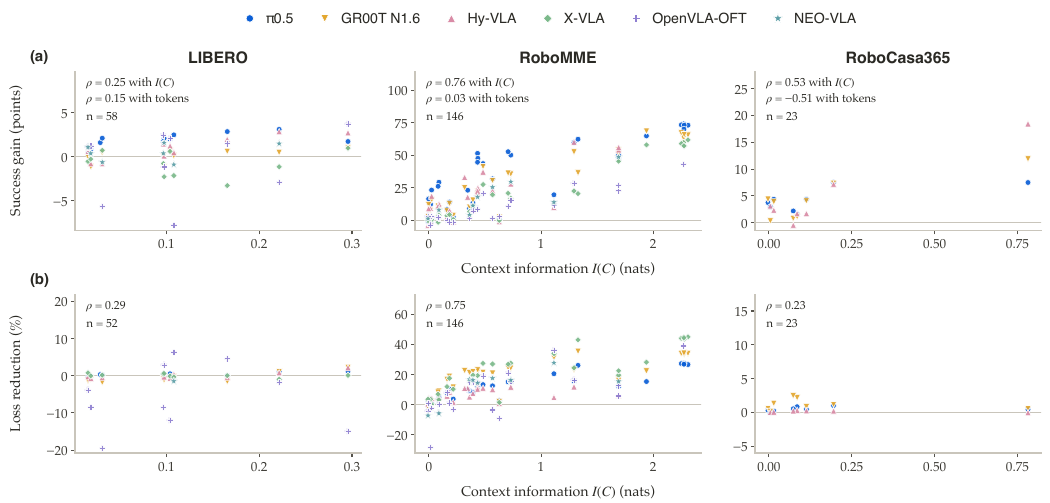}
\caption{\textbf{Scaling with context information.} Columns are benchmarks, one colour and marker per family.
(a) Success gain over the instruction-only policy of the same family against the information \ic of the text, one mark per family and text (100\% data, seed 0). $\rho$ is the rank correlation with \ic and with the token count.
(b) Drop in converged training loss relative to the instruction-only run of the same family and recipe, against \ic.}
\label{fig:scaling}
\end{figure}

\begin{table}[!tp]
\centering
\caption{\textbf{Paired intervals for data amount and information dose} (800 episodes). (a) RoboMME, memory text: \emph{Share of the demonstrations} is the context policy minus the instruction-only policy trained on the same share (seed 0); \emph{Share of the memory information} is the fixed-length dose policy minus the zero-dose policy (mean over three seeds for \piFive, GR00T and Hy-VLA, seed 0 otherwise; for X-VLA and OFT, 100\% and 0\% were evaluated separately on the same episodes and seeds). (b) LIBERO, past-actions text, seed 0, both policies trained on the same share of demonstrations. Points with the 95\% interval; bold excludes zero.}
\label{tab:iv-data}
\scriptsize
\setlength{\tabcolsep}{1.5pt}
\begin{cvlafit}\begin{tabular}{@{}llllllll@{}}
\toprule
\multicolumn{8}{@{}l}{\textbf{(a) RoboMME, memory text}} \\
 & \multicolumn{4}{c}{Share of the demonstrations} & \multicolumn{3}{c}{Share of the memory information} \\
\cmidrule(lr){2-5}\cmidrule(l){6-8}
Family & 10\% & 25\% & 50\% & 100\% & 25\% & 50\% & 100\% \\
\midrule
\piFive & $+2.0$ {\tiny$[-0.1, +4.1]$} & $\mathbf{+10.9}$ {\tiny$[+8.1, +13.8]$} & $\mathbf{+27.8}$ {\tiny$[+24.6, +30.9]$} & $\mathbf{+51.6}$ {\tiny$[+48.4, +54.6]$} & $\mathbf{+3.6}$ {\tiny$[+1.8, +5.4]$} & $\mathbf{+11.9}$ {\tiny$[+9.6, +14.1]$} & $\mathbf{+42.8}$ {\tiny$[+40.3, +45.2]$} \\
GR00T & $+1.5$ {\tiny$[-0.5, +3.5]$} & $\mathbf{+7.1}$ {\tiny$[+4.6, +9.6]$} & $\mathbf{+11.8}$ {\tiny$[+9.0, +14.6]$} & $\mathbf{+20.1}$ {\tiny$[+16.9, +23.1]$} & $\mathbf{+3.4}$ {\tiny$[+1.7, +5.1]$} & $\mathbf{+9.1}$ {\tiny$[+7.2, +11.1]$} & $\mathbf{+18.2}$ {\tiny$[+15.9, +20.4]$} \\
Hy-VLA & $+0.9$ {\tiny$[-1.1, +3.0]$} & $\mathbf{+3.5}$ {\tiny$[+0.9, +6.0]$} & $\mathbf{+11.0}$ {\tiny$[+8.3, +13.9]$} & $\mathbf{+20.4}$ {\tiny$[+17.5, +23.4]$} & $\mathbf{+4.0}$ {\tiny$[+2.4, +5.7]$} & $\mathbf{+10.7}$ {\tiny$[+8.5, +12.8]$} & $\mathbf{+25.2}$ {\tiny$[+23.1, +27.3]$} \\
X-VLA & $+1.4$ {\tiny$[0.0, +2.9]$} & $\mathbf{-2.9}$ {\tiny$[-4.9, -0.8]$} & $\mathbf{+3.1}$ {\tiny$[+0.6, +5.6]$} & $\mathbf{+8.4}$ {\tiny$[+5.5, +11.3]$} & $+2.8$ {\tiny$[-0.1, +5.9]$} & $\mathbf{+3.6}$ {\tiny$[+0.6, +6.8]$} & $\mathbf{+4.8}$ {\tiny$[+1.9, +7.6]$} \\
OFT & $-0.6$ {\tiny$[-1.8, +0.5]$} & $\mathbf{+2.5}$ {\tiny$[+0.9, +4.3]$} & $\mathbf{+5.6}$ {\tiny$[+3.4, +7.9]$} & $\mathbf{+8.8}$ {\tiny$[+6.1, +11.4]$} & $+1.6$ {\tiny$[-0.4, +3.6]$} & $+0.4$ {\tiny$[-1.4, +2.1]$} & $\mathbf{+3.5}$ {\tiny$[+1.5, +5.5]$} \\
NEO-VLA & $\mathbf{+2.3}$ {\tiny$[+0.6, +3.9]$} & $\mathbf{+6.0}$ {\tiny$[+3.5, +8.5]$} & $\mathbf{+11.1}$ {\tiny$[+8.5, +13.9]$} & $\mathbf{+18.0}$ {\tiny$[+15.1, +20.9]$} & $+1.5$ {\tiny$[-1.3, +4.3]$} & $\mathbf{+5.5}$ {\tiny$[+2.6, +8.4]$} & $\mathbf{+11.0}$ {\tiny$[+8.0, +13.9]$} \\
\midrule
\multicolumn{8}{@{}l}{\textbf{(b) LIBERO, past-actions text, by share of the demonstrations}} \\
Family & 10\% & 25\% & 100\% & & & & \\
\cmidrule(lr){1-4}
\piFive & $+1.1$ {\tiny$[-1.6, +4.0]$} & $+1.4$ {\tiny$[-1.0, +3.8]$} & $\mathbf{+2.5}$ {\tiny$[+1.0, +4.0]$} & & & & \\
GR00T & $-1.3$ {\tiny$[-3.6, +1.1]$} & $+0.1$ {\tiny$[-2.5, +2.6]$} & $+0.1$ {\tiny$[-2.0, +2.0]$} & & & & \\
Hy-VLA & $+2.3$ {\tiny$[-0.4, +4.9]$} & $+1.1$ {\tiny$[-1.4, +3.5]$} & $+0.5$ {\tiny$[-1.3, +2.3]$} & & & & \\
X-VLA & $-0.5$ {\tiny$[-3.6, +2.6]$} & $\mathbf{-3.8}$ {\tiny$[-6.8, -0.9]$} & $-2.1$ {\tiny$[-4.8, +0.6]$} & & & & \\
OFT & $\mathbf{-16.5}$ {\tiny$[-19.4, -13.8]$} & $-3.0$ {\tiny$[-6.0, 0.0]$} & $\mathbf{-7.8}$ {\tiny$[-10.4, -5.3]$} & & & & \\
NEO-VLA & $+0.6$ {\tiny$[-2.5, +3.8]$} & $-1.0$ {\tiny$[-3.6, +1.8]$} & $-0.9$ {\tiny$[-2.8, +0.9]$} & & & & \\
\bottomrule
\end{tabular}\end{cvlafit}
\end{table}

\cref{tab:iv-data} gives the paired intervals for the demonstration and memory fractions in \cref{fig:data}. At 100\% memory information, OpenVLA-OFT gains 1.0 point $[-1.0,+3.1]$ over an instruction-only policy evaluated in the same batch.

The $2\times$ to $7\times$ data-efficiency estimates in \cref{sec:exp-info} come from the seed~0 curves on RoboMME (\cref{fig:data}), with training steps held fixed.
For each family, we interpolate linearly in the logarithm of the demonstration fraction to estimate how much data the memory policy needs to match the full-data instruction-only policy.
We divide 100\% by this estimated fraction.

\subsection{Test-Time Interventions, Format Variants, and Corrupted Text}
\label{app:testtime}

\label{sec:supp-testtime}

\begin{table}[!tp]
\centering
\caption{\textbf{Context given only at test time, against training with it.} Test time: change in success in points when the instruction-only policy reads the text, paired by episode with the same policy reading only the instruction, with the 95\% interval. Bold marks an interval that excludes zero, and a value without brackets has no interval. Trained: gain of the policy trained with that text over the instruction-only policy, as in the main paper. For the memory text on RoboMME it is the mean over training seeds. $^\dagger$Mean over three to five training seeds.}
\label{tab:inference}
\label{tab:iv-testtime}
\footnotesize
\setlength{\tabcolsep}{8pt}
\begin{cvlafit}\begin{tabular}{@{}llr@{}}
\toprule
Family & Test time & Trained \\
\midrule
\multicolumn{3}{@{}l}{\emph{LIBERO}, displacement text, 800 episodes per arm} \\
\piFive & $+1.1$ {\tiny$[-0.5, +2.8]$} & $+3.1$ \\
GR00T & $\mathbf{-10.9}$ {\tiny$[-13.3, -8.5]$} & $+0.5$ \\
Hy-VLA & $\mathbf{-10.9}$ {\tiny$[-13.4, -8.4]$} & $+2.9$ \\
X-VLA & $\mathbf{-3.1}$ {\tiny$[-5.1, -1.3]$} & $-1.1$ \\
OpenVLA-OFT & $\mathbf{-7.4}$ {\tiny$[-10.0, -4.8]$} & $-2.9$ \\
NEO-VLA & $\mathbf{-3.8}$ {\tiny$[-6.0, -1.6]$} & $+1.5$ \\
\midrule
\multicolumn{3}{@{}l}{\emph{LIBERO-Mem}, memory text, 200 episodes per arm} \\
\piFive & $-4.0$ {\tiny$[-10.0, +2.0]$} & $+39.0$ \\
GR00T & $-4.5$ {\tiny$[-9.0, 0.0]$} & $+57.0$ \\
\midrule
\multicolumn{3}{@{}l}{\emph{RoboMME}, next-step text, 320 episodes per arm} \\
\piFive & $\mathbf{-3.8}$ {\tiny$[-6.9, -0.9]$} & $+32.0$ \\
GR00T & $+3.1$ {\tiny$[0.0, +5.9]$} & $+30.6$ \\
Hy-VLA & $+0.3$ {\tiny$[-2.2, +2.5]$} & $+22.8$ \\
X-VLA & $0.0$ & $+19.8$ \\
OpenVLA-OFT & $+0.6$ {\tiny$[-2.2, +3.4]$} & $+1.6$ \\
NEO-VLA & $-4.7$ & $+25.6$ \\
\midrule
\multicolumn{3}{@{}l}{\emph{RoboMME}, displacement text, 320 episodes per arm} \\
\piFive & $-1.6$ {\tiny$[-4.7, +1.6]$} & $+48.5$ \\
GR00T & $+1.3$ {\tiny$[-2.2, +5.0]$} & $+54.3$ \\
Hy-VLA & $0.0$ {\tiny$[-1.9, +1.9]$} & $+54.3$ \\
X-VLA & $+1.6$ & $+46.8$ \\
OpenVLA-OFT & $+0.9$ {\tiny$[-2.2, +3.8]$} & $+22.9$ \\
NEO-VLA & $-1.6$ & $+48.8$ \\
\midrule
\multicolumn{3}{@{}l}{\emph{RoboMME}, memory text, 320 episodes per arm} \\
\piFive & $-5.9^\dagger$ & $+48.4$ \\
GR00T & $+0.6^\dagger$ & $+21.5$ \\
Hy-VLA & $-3.0^\dagger$ & $+23.1$ \\
X-VLA & $0.0$ & $+9.3$ \\
OpenVLA-OFT & $0.0$ & $+5.7$ \\
NEO-VLA & $-4.1$ & $+18.0$ \\
\midrule
\multicolumn{3}{@{}l}{\emph{RoboCasa365}, next-step text, 640 episodes per arm} \\
\piFive & $+1.6$ {\tiny$[-2.7, +5.9]$} & $+5.8$ \\
GR00T & $-2.5$ {\tiny$[-6.6, +1.1]$} & $+6.7$ \\
Hy-VLA & $-0.2$ {\tiny$[-3.8, +3.4]$} & $+7.8$ \\
\midrule
\multicolumn{3}{@{}l}{\emph{RoboCasa365}, displacement text, 640 episodes per arm} \\
\piFive & $+1.7$ {\tiny$[-2.3, +5.8]$} & $+5.3$ \\
GR00T & $-2.7$ {\tiny$[-6.7, +1.4]$} & $+11.3$ \\
Hy-VLA & $-2.8$ {\tiny$[-6.3, +0.6]$} & $+19.1$ \\
\bottomrule
\end{tabular}\end{cvlafit}
\end{table}

\begin{table}[!tp]
\centering
\caption{\textbf{Format changes on RoboMME for every family.} Change in success in points against the default format of the same content, each policy trained and tested with its own text, with the 95\% interval over 800 episodes. Bold marks an interval that excludes zero, and a value without brackets has no interval. Ord.\ and Coord.: the next-step text with ordinals or coordinates, against object names. $\times$2, $\times$4 and Pad.: the memory text rewritten longer or padded, against its default length. JSON and Code: the memory text in that structure, against natural language averaged over seeds. The JSON cell of \piFive{} is seed 0. --: not run.}
\label{tab:format-full}
\label{tab:iv-format}
\footnotesize
\setlength{\tabcolsep}{1.5pt}
\begin{cvlafit}\begin{tabular}{@{}llllllll@{}}
\toprule
 & \multicolumn{2}{c}{Precision} & \multicolumn{3}{c}{Length} & \multicolumn{2}{c}{Structure} \\
\cmidrule(lr){2-3}\cmidrule(lr){4-6}\cmidrule(l){7-8}
Family & Ord. & Coord. & $\times$2 & $\times$4 & Pad. & JSON & Code \\
\midrule
\piFive & $\mathbf{+13.5}$ {\tiny$[+10.8, +16.3]$} & $\mathbf{+29.6}$ {\tiny$[+26.9, +32.2]$} & $\mathbf{-5.0}$ {\tiny$[-7.9, -1.9]$} & $\mathbf{-6.0}$ {\tiny$[-9.1, -2.9]$} & $\mathbf{-12.5}$ {\tiny$[-15.5, -9.3]$} & $\mathbf{-5.3}$ {\tiny$[-7.5, -3.1]$} & $\mathbf{-2.8}$ {\tiny$[-5.2, -0.6]$} \\
GR00T & $\mathbf{+11.6}$ {\tiny$[+8.6, +14.8]$} & $\mathbf{+22.9}$ {\tiny$[+19.9, +26.0]$} & $+0.9$ {\tiny$[-2.3, +4.0]$} & $+0.8$ {\tiny$[-2.3, +3.9]$} & $\mathbf{+4.2}$ {\tiny$[+1.1, +7.5]$} & $\mathbf{+3.5}$ {\tiny$[+1.0, +6.1]$} & $+0.9$ {\tiny$[-1.6, +3.3]$} \\
Hy-VLA & $\mathbf{+14.5}$ {\tiny$[+11.4, +17.8]$} & $\mathbf{+37.5}$ {\tiny$[+34.4, +40.6]$} & $\mathbf{+3.4}$ {\tiny$[+0.1, +6.8]$} & $\mathbf{-8.4}$ {\tiny$[-11.5, -5.3]$} & $-2.4$ {\tiny$[-5.4, +0.6]$} & $+0.6$ {\tiny$[-1.9, +3.1]$} & $+0.7$ \\
X-VLA & $\mathbf{+7.9}$ {\tiny$[+4.5, +11.3]$} & $+2.9$ {\tiny$[-0.5, +6.0]$} & $-2.6$ {\tiny$[-5.5, +0.3]$} & -- & -- & $-2.1$ {\tiny$[-4.6, +0.5]$} & $-2.1$ \\
OFT & $\mathbf{+17.9}$ {\tiny$[+14.8, +21.1]$} & $\mathbf{+25.8}$ {\tiny$[+22.5, +29.3]$} & $-0.1$ {\tiny$[-2.6, +2.5]$} & $\mathbf{-6.1}$ {\tiny$[-8.9, -3.5]$} & $\mathbf{-7.6}$ {\tiny$[-10.4, -5.0]$} & $\mathbf{+3.7}$ {\tiny$[+1.7, +5.8]$} & $+1.2$ \\
NEO-VLA & $\mathbf{+11.3}$ {\tiny$[+8.1, +14.5]$} & $\mathbf{+33.1}$ {\tiny$[+29.6, +36.8]$} & $\mathbf{+5.0}$ {\tiny$[+2.1, +7.9]$} & $-0.1$ {\tiny$[-3.0, +2.8]$} & $\mathbf{+21.0}$ {\tiny$[+17.5, +24.5]$} & $-1.6$ {\tiny$[-4.6, +1.4]$} & $-1.0$ \\
\bottomrule
\end{tabular}\end{cvlafit}
\end{table}

\begin{table}[!tp]
\centering
\caption{\textbf{Reliance on the trained text.} Differences in points with the 95\% interval. Bold marks an interval that excludes zero, and a value without brackets has no interval. RoboMME, memory text, mean over training seeds: Gain is the policy trained with the text against the instruction-only policy on 800 episodes. Removed and Counterfactual are the same policy with its text removed or replaced by counterfactual text, paired with the instruction-only policy on the same 320 and 280 episodes. LIBERO, 800 episodes: Status text removed is the policy trained with the status text and tested without it, against the same policy with its text. Other format is the mean change over the cross-format cells of the family, against the same policy in its own format, and holds the instruction alone for Hy-VLA. $^\ast$Against all 800 episodes of the instruction-only policy. --: not available.}
\label{tab:iv-reliance}
\label{tab:removed}
\footnotesize
\setlength{\tabcolsep}{4pt}
\begin{cvlafit}\begin{tabular}{@{}lcllllll@{}}
\toprule
 & \multicolumn{4}{c}{RoboMME, memory text} & \multicolumn{2}{c}{LIBERO} \\
\cmidrule(lr){2-5}\cmidrule(l){6-7}
Family & Seeds & Gain & Removed & Counterfactual & \makecell[l]{Status text\\removed} & \makecell[l]{Other\\format} \\
\midrule
\piFive & 5 & $\mathbf{+48.4}$ {\tiny$[+46.1, +50.6]$} & $\mathbf{-9.9}$ {\tiny$[-12.8, -6.9]$} & $\mathbf{-15.9}$ {\tiny$[-19.6, -12.4]$} & $-0.4$ {\tiny$[-1.3, +0.6]$} & $\mathbf{-5.5}$ {\tiny$[-6.2, -4.7]$} \\
GR00T & 5 & $\mathbf{+21.5}$ {\tiny$[+19.6, +23.5]$} & $\mathbf{-4.0}$ {\tiny$[-6.4, -1.6]$} & $\mathbf{-5.5}$ {\tiny$[-8.4, -2.8]$} & $\mathbf{-17.6}$ {\tiny$[-19.4, -15.9]$} & $\mathbf{-32.0}$ {\tiny$[-33.4, -30.6]$} \\
Hy-VLA & 5 & $\mathbf{+23.1}$ {\tiny$[+21.3, +25.0]$} & $-2.1$ {\tiny$[-4.4, +0.3]$} & $\mathbf{-3.8}$ {\tiny$[-6.4, -1.2]$} & $\mathbf{-19.9}$ {\tiny$[-21.4, -18.3]$} & $\mathbf{-25.8}$ {\tiny$[-27.1, -24.4]$} \\
X-VLA & 3 & $\mathbf{+9.3}$ {\tiny$[+7.4, +11.1]$} & $-1.2$ {\tiny$[-3.8, +1.3]$} & $-1.7$ {\tiny$[-4.4, +1.1]$} & $\mathbf{-2.6}$ {\tiny$[-4.0, -1.2]$} & $\mathbf{-21.1}$ {\tiny$[-22.1, -20.1]$} \\
OpenVLA-OFT & 3 & $\mathbf{+5.7}$ {\tiny$[+4.2, +7.2]$} & $-1.2$ {\tiny$[-3.0, +0.7]$} & $+1.4$ {\tiny$[-1.3, +3.9]$} & $\mathbf{-90.7}$ {\tiny$[-91.8, -89.5]$} & $\mathbf{-42.3}$ {\tiny$[-43.2, -41.4]$} \\
NEO-VLA & 1 & $\mathbf{+18.0}$ {\tiny$[+15.1, +20.9]$} & $-2.4^\ast$ & -- & $-5.1$ & $\mathbf{-10.6}$ {\tiny$[-11.6, -9.7]$} \\
\bottomrule
\end{tabular}\end{cvlafit}
\end{table}

\paragraph{Test-time context and format.}
\cref{tab:inference} compares adding text only at test time with using it in both training and testing (\cref{fig:testtime}).
\cref{tab:format-full} compares policies trained and tested in their respective formats (\cref{tab:reliance}).
For next-step text with ordinals or coordinates, every interval excludes zero except the coordinate condition for X-VLA.
Length and structure have less consistent effects. Of 24 memory-text comparisons with intervals, eight are negative, six positive and ten include zero.
The two longest texts exceed the X-VLA limit. Code changes success by $-2.8$ to $+1.2$ points across the six families. The three-seed mean for \piFive{} with JSON is $-2.8$ points.

\paragraph{Removing or replacing trained context.}
For removal on RoboMME, \cref{tab:reliance} compares 320 episodes without memory text with all 800 instruction-only episodes.
\cref{tab:removed} pairs both policies on the same 320 episodes. For NEO-VLA we retain the full baseline, as marked in the table.
On these paired episodes, \piFive{} and GR00T fall 9.9 and 4.0 points below instruction only. The intervals for Hy-VLA, X-VLA and OpenVLA-OFT include zero.
With counterfactual text, the paired deficits over 280 episodes are 15.9, 5.5 and 3.8 points for \piFive{}, GR00T and Hy-VLA. All three intervals exclude zero.
For the \emph{Follows} column of \cref{tab:reliance}, we probe the 14 RoboMME tasks with a defined counterfactual (280 episodes per training seed), keeping one same-format counterfactual text throughout the episode that points to an alternative container, cube, placement target, peg end, cube motion, or repetition count.
A first choice counts as following if it matches the counterfactual target and as not following if it matches the true target or another object.
The first choice is the first container lifted, cube picked, placement target or button-press count, depending on the task.
We exclude undecided episodes with no first choice or no applicable counterfactual. These account for 13\% to 35\% of episodes in five families and 55\% for OpenVLA-OFT.

On LIBERO, removing status text lowers success for four of the five families with an interval, all except \piFive{}.
Across 800 paired episodes, 64 of 66 changes of format reduce success.
For five families, each of two inputs (instruction only or status text) and three training formats (natural language, JSON or code) is tested in both other formats. Hy-VLA adds six instruction-only comparisons.
Both nonnegative estimates come from \piFive{} trained on JSON and tested in natural language. Both intervals include zero.

\paragraph{Corrupting text at test time.}\label{app:masked}
For policies trained with memory text on RoboMME, we corrupt 10\%, 30\%, 50\% or 100\% of decision points by setting a field to \texttt{none}, reporting completion too early, naming the wrong object or reusing an earlier value.
Success falls roughly linearly with the share corrupted. For each 10-point increase in that share, \piFive{} loses 4.9 to 6.4 points, GR00T loses 1.8 to 2.7 and Hy-VLA loses 2.0 to 3.2.

\paragraph{Training with missing or incorrect text.}
On RoboMME we either mark memory fields as \texttt{unknown} in a random 30\% of training examples or insert wrong values in 20\% (\cref{tab:masked}, seed~0).
With correct text at test time, the two treatments retain 56\% to 65\% and 18\% to 35\% of the default gain, respectively.

When we remove memory at test time, masking during training narrows the gap to instruction only from $-10.4$ to $-1.1$ points for \piFive{} and from $-4.1$ to $-1.0$ for GR00T.
For Hy-VLA the gap widens from $-0.6$ to $-1.6$ points.
All three policies trained with wrong values score at least as high as instruction only when given text from another demonstration, but fall 2.8 to 5.1 points below it when the text is removed.
These comparisons use one training seed and do not vary training scale.

\begin{table}[!tp]
\centering
\caption{\textbf{Training with part of the memory text masked or wrong} (RoboMME, seed 0). Success with the correct text in percent over 800 episodes, its gain over the instruction-only policy, and the share of the default gain that is kept. Removed and Other demo.: difference to the instruction-only policy when the text is removed or replaced by the text of another demonstration at test time (320 episodes).}
\label{tab:masked}
\footnotesize
\setlength{\tabcolsep}{3pt}
\begin{cvlafit}\begin{tabular}{@{}llccccc@{}}
\toprule
Family & Training text & Success & Gain & Kept & Removed & \makecell{Other\\demo.} \\
\midrule
\multirow{3}{*}{\piFive} & Default & 66.8 & $+51.6$ & -- & $-10.4$ & $-8.3$ \\
 & 30\% masked & 43.9 & $+28.8$ & 56\% & $-1.1$ & $-1.1$ \\
 & 20\% wrong & 27.6 & $+12.5$ & 24\% & $-5.1$ & $+0.2$ \\
\midrule
\multirow{3}{*}{GR00T} & Default & 30.5 & $+20.1$ & -- & $-4.1$ & $-1.3$ \\
 & 30\% masked & 23.4 & $+13.0$ & 65\% & $-1.0$ & $+4.3$ \\
 & 20\% wrong & 17.5 & $+7.1$ & 35\% & $-3.8$ & $+2.8$ \\
\midrule
\multirow{3}{*}{Hy-VLA} & Default & 40.4 & $+20.4$ & -- & $-0.6$ & $+1.3$ \\
 & 30\% masked & 31.5 & $+11.5$ & 56\% & $-1.6$ & $+0.6$ \\
 & 20\% wrong & 23.6 & $+3.6$ & 18\% & $-2.8$ & $+1.6$ \\
\bottomrule
\end{tabular}\end{cvlafit}
\end{table}

\subsection{Distribution Shift on LIBERO-Plus}
\label{app:shift}

Under the six visual and physical perturbations of LIBERO-Plus~\cite{liberoplus}, policies trained on standard LIBERO with the status text stay within 7 points of the instruction-only policies, with differences of both signs (\cref{tab:shift}).
Only two intervals exclude zero, both under lighting: $-6.1$ points for \piFive{} and $+6.9$ for Hy-VLA.
On the 78 instruction-rephrasing cases, the status text raises success by 17.1 points for \piFive{} and 14.1 for GR00T, and the $+7.3$ of Hy-VLA has an interval that includes zero.
The status text preserves the training names of task objects when the rephrased instruction changes them.
To distinguish the template from its contents, we train a policy with all field values set to \texttt{none}.
Relative to instruction only, the empty template adds 10.3 points for \piFive{} and costs 1.7 for GR00T.
Filling in the fields adds another 6.8 and 15.8 points, respectively. The families therefore differ in how much they gain from the template and its contents. The gains under rephrasing do not extend consistently to visual or physical perturbations.

\begin{table}[!tp]
\centering
\caption{\textbf{Status text under the LIBERO-Plus perturbations.} Policies trained on standard LIBERO with three seeds. Instr.: success of the instruction-only policy in percent. $\Delta$: change with the status text in points, with the 95\% interval from a bootstrap over cases, paired by case. The two indented rows split the instruction-rephrasing change into the template with every value written as none and the content over this template.}
\label{tab:shift}
\footnotesize
\setlength{\tabcolsep}{4pt}
\begin{cvlafit}\begin{tabular}{@{}lrclclcl@{}}
\toprule
 & & \multicolumn{2}{c}{\piFive} & \multicolumn{2}{c}{GR00T} & \multicolumn{2}{c}{Hy-VLA} \\
\cmidrule(lr){3-4}\cmidrule(lr){5-6}\cmidrule(lr){7-8}
Perturbation & Cases & Instr. & $\Delta$ & Instr. & $\Delta$ & Instr. & $\Delta$ \\
\midrule
Background textures & 76 & 93.9 & $-2.2$ {\scriptsize$[-7.0, +2.2]$} & 92.5 & $+2.2$ {\scriptsize$[-3.1, +7.9]$} & 85.5 & $+1.8$ {\scriptsize$[-2.6, +5.7]$} \\
Camera viewpoints & 45 & 91.8 & $-0.7$ {\scriptsize$[-5.9, +4.4]$} & 85.9 & $0.0$ {\scriptsize$[-8.1, +8.1]$} & 97.8 & $0.0$ {\scriptsize$[-3.0, +3.0]$} \\
Lighting & 77 & 96.5 & $-6.1$ {\scriptsize$[-10.8, -1.7]$} & 96.1 & $-3.5$ {\scriptsize$[-8.2, +0.4]$} & 85.3 & $+6.9$ {\scriptsize$[+1.7, +12.1]$} \\
Object layout & 71 & 84.5 & $+0.5$ {\scriptsize$[-4.2, +5.2]$} & 65.7 & $+2.8$ {\scriptsize$[-3.3, +8.9]$} & 80.8 & $-0.5$ {\scriptsize$[-4.7, +3.8]$} \\
Robot initial state & 52 & 96.2 & $-2.6$ {\scriptsize$[-8.3, +3.2]$} & 89.7 & $-1.9$ {\scriptsize$[-7.7, +3.2]$} & 85.3 & $+0.6$ {\scriptsize$[-3.8, +5.1]$} \\
Sensor noise & 78 & 92.3 & $-0.9$ {\scriptsize$[-5.1, +3.4]$} & 73.9 & $+2.1$ {\scriptsize$[-3.8, +7.3]$} & 92.7 & $+1.7$ {\scriptsize$[-2.6, +5.6]$} \\
\midrule
Instruction rephrasing & 78 & 79.1 & $+17.1$ {\scriptsize$[+7.7, +26.9]$} & 56.4 & $+14.1$ {\scriptsize$[+5.6, +23.1]$} & 67.5 & $+7.3$ {\scriptsize$[-0.9, +15.4]$} \\
\quad template alone &  & & $+10.3$ {\scriptsize$[+3.4, +17.9]$} & & $-1.7$ {\scriptsize$[-7.3, +3.4]$} & & $+3.8$ {\scriptsize$[-1.3, +8.5]$} \\
\quad content over template &  & & $+6.8$ {\scriptsize$[+0.9, +13.2]$} & & $+15.8$ {\scriptsize$[+8.1, +23.5]$} & & $+3.4$ {\scriptsize$[-4.3, +11.5]$} \\
\midrule
All categories & 477 & 90.3 & $+1.1$ {\scriptsize$[-1.3, +3.4]$} & 79.2 & $+2.7$ {\scriptsize$[+0.3, +5.0]$} & 84.1 & $+2.9$ {\scriptsize$[+0.7, +4.9]$} \\
\bottomrule
\end{tabular}\end{cvlafit}
\end{table}

\FloatBarrier

\section{Additional Results for Section 5}
\label{app:planner}
We describe the planner and its offline evaluation (\cref{app:planner-setup}), report closed-loop results (\cref{app:closed-loop}) and examine which errors persist and which corrections improve execution (\cref{app:planner-drift}).
Finally we test a VLM that handles perception while rules maintain memory (\cref{app:perception-only}).

\subsection{Planner Setup and Offline Accuracy}
\label{app:planner-setup}

\paragraph{Input and output format.}\label{app:planner-prompt}
On the first call, the planner receives the task instruction and a composite image of the current camera views.
Later calls also include the composite image and context block from the previous call.
The planner sees no simulator state, actions, numerical robot state or earlier images.
It writes a task sentence followed by one line per field, using the format on which the policy was trained.
The full-context policy receives the entire block.
RoboMME uses nine fields and RoboCasa365 eight. LIBERO uses scene, progress and holding, in natural language or code.
We use greedy decoding. A block contains about 400 output tokens.

\begin{table}[!tp]
\centering
\caption{\textbf{Planner prompts for RoboMME in natural language.} We fill the bracketed slots at each call. The camera description and field names vary by benchmark. Fine-tuning and deployment use the same prompts. For code, we append \emph{Please output code format.}}
\label{tab:prompt}
\footnotesize
\begin{cvlafit}\begin{tabular}{@{}l>{\raggedright\arraybackslash\ttfamily\scriptsize}p{0.84\textwidth}@{}}
\toprule
First call & {\rmfamily\itshape [image]}\newline One camera mosaic of a robot workspace at the first moment of the task. In the mosaic the top half is the front camera and the bottom half is the wrist camera on the gripper.\newline Task: {\rmfamily\itshape [instruction]}\newline This is the first call, so there is no earlier context.\newline \newline Write the context for the current moment: start with the task sentence, then the lines subgoal, next, motion, displacement, progress, memory, status, layout and robot, leaving out a line that does not apply. \\
\addlinespace
Later calls & {\rmfamily\itshape [image]} {\rmfamily\itshape [image]}\newline Two camera mosaics of a robot workspace: the first was taken {\rmfamily\itshape N} control steps ago, the second is the current moment. In each mosaic the top half is the front camera and the bottom half is the wrist camera on the gripper.\newline Task: {\rmfamily\itshape [instruction]}\newline The context you wrote {\rmfamily\itshape N} control steps ago:\newline {\rmfamily\itshape [previous block]}\newline \newline Write the context for the current moment: start with the task sentence, then the lines subgoal, next, motion, displacement, progress, memory, status, layout and robot, leaving out a line that does not apply. \\
\bottomrule
\end{tabular}\end{cvlafit}
\end{table}

\paragraph{Fine-tuning.}
Both planners are fine-tuned from Qwen3.5, with 9B and 27B parameters, on 34,338 call points from the training demonstrations of the three benchmarks, balanced across benchmarks and each written in both formats.
The targets are the audited rule-based texts of \cref{app:taxonomy}.
Fine-tuning updates all parameters except the vision encoder, with an effective batch of 32 and a learning rate of $10^{-5}$ that warms up over 5\% of the steps and then decays on a cosine schedule, runs for one epoch, and keeps the checkpoint with the lowest validation loss.
During fine-tuning the previous block is the ground-truth text, whereas at deployment it is the planner's own output.
Two demonstrations per task are held out as whole episodes for the measurements below.

\paragraph{Call interval and latency.}
The planner runs every two action chunks on LIBERO and every six on RoboCasa365.
On RoboMME it runs every 10 control steps, matching the sampling interval for planner training. At each policy call the VLA reads the latest block.
Thus \piFive{} reads every block because it executes five actions per call. GR00T executes 16 and reads five of every eight blocks (\cref{tab:protocol}).
With the same prompts, server and decoding settings as in closed loop, median offline latency for Qwen3.5-9B is 0.7\,s on LIBERO, 1.3\,s on RoboCasa365 and 2.2\,s on RoboMME. Qwen3.5-27B takes about three times as long at the same concurrency.

\paragraph{Offline accuracy by field.}\label{app:planner-accuracy}
We replay held-out demonstrations, passing the planner its own previous output at each subsequent call.
We score a field only when the reference contains it (\cref{tab:planner-acc}).
The recorded trajectory is fixed, so the planner's text cannot change the robot's actions. For closed-loop scoring, see \cref{app:planner-drift}.

Qwen3.5-9B matches the memory field on 43\% of scored calls on RoboMME.
This average hides a difference in the information available to the planner.
On the nine tasks with a video at reset, the reference memory describes a video the planner never sees. Neither planner matches the memory field on these tasks.
On the remaining seven tasks, both planners match it on 69\% of calls.

On RoboMME, Qwen3.5-27B exceeds 9B by 12 points on object status. All other fields differ by at most 1.3 points.
On RoboCasa365, 27B scores slightly higher on every field.
With the ground-truth block as the previous input, both planners follow the training format on all 200 held-out samples.
After matching tasks and call depth, 9B scores at most 3.7 points higher on training episodes than on held-out episodes for any field.
\begin{table}[!tp]
\centering
\caption{\textbf{Offline planner accuracy by field.} Each call on a held-out episode continues from the planner's own previous block. We report the percentage of scored calls in which a field matches the rule-based ground truth. \emph{All lines} requires every line to match. A dash indicates an unevaluated condition. We use exact string matching against the ground truth, which may underestimate the practical usefulness of the planner's output.}
\label{tab:planner-acc}
\footnotesize
\setlength{\tabcolsep}{5pt}
\begin{cvlafit}\begin{tabular}{@{}lrcc@{}}
\toprule
Line & Calls & Qwen3.5-9B & Qwen3.5-27B \\
\midrule
\multicolumn{4}{@{}l}{\textbf{LIBERO}, 80 held-out episodes} \\
\quad Scene & 1,355 & 93 & -- \\
\quad Progress & 1,355 & 97 & -- \\
\quad Holding & 1,355 & 95 & -- \\
\quad All lines & 1,355 & 87 & -- \\
\midrule
\multicolumn{4}{@{}l}{\textbf{RoboMME}, 32 held-out episodes} \\
\quad Current subgoal & 1,175 & 76 & 76 \\
\quad Next step & 817 & 78 & 79 \\
\quad Motion direction & 1,175 & 79 & 80 \\
\quad Displacement & 898 & 28 & 29 \\
\quad Progress & 1,175 & 92 & 91 \\
\quad Memory & 1,175 & 43 & 43 \\
\quad Object status & 980 & 5 & 17 \\
\quad Layout & 1,175 & 0 & 1 \\
\quad Robot & 1,175 & 4 & 3 \\
\quad All lines & 1,175 & 0 & 0 \\
\midrule
\multicolumn{4}{@{}l}{\textbf{RoboCasa365}, 64 held-out episodes} \\
\quad Current subtask & 2,048 & 81 & 83 \\
\quad Remaining plan & 1,783 & 86 & 86 \\
\quad Displacement & 1,222 & 3 & 3 \\
\quad Progress & 2,048 & 63 & 66 \\
\quad Memory & 2,048 & 87 & 89 \\
\quad Object status & 1,792 & 79 & 81 \\
\quad Layout & 1,908 & 59 & 60 \\
\quad Robot & 2,048 & 91 & 94 \\
\quad All lines & 2,048 & 10 & 12 \\
\bottomrule
\end{tabular}\end{cvlafit}
\end{table}

\paragraph{Does the planner correct its own errors?}\label{app:planner-persistence}
Across 32 held-out RoboMME episodes, when the next-step prediction is wrong, it remains wrong at the next call 95\% of the time for 9B and 96\% for 27B.
Among 646 pairs of consecutive calls per planner, we never observe an incorrect memory field becoming correct.
On RoboCasa365, the probability of remaining wrong at the next call ranges from 66\% to 97\% across fields and planners.
Even with a new camera observation, planners often fail to correct an error on the next call.
\subsection{Full Closed-Loop Results}
\label{app:closed-loop}

\begin{table}[!tp]
\centering
\caption{\textbf{Closed-loop results on RoboMME.} We report success (\%) and the paired change $\Delta$ in percentage points relative to the instruction-only policy in the same batch. Bold marks a task-stratified 95\% bootstrap interval excluding zero. Panels (a)--(c) cover seven tasks without video at reset. Panel (d) covers all 16. Changes computed from counts may differ by 0.1 point from differences between rounded rates.}
\label{tab:loop-robomme}
\footnotesize
\setlength{\tabcolsep}{5pt}\renewcommand{\arraystretch}{0.95}
\begin{tabular*}{\textwidth}{@{\extracolsep{\fill}}llcccc@{}}
\toprule
 & & \multicolumn{2}{c}{\piFive} & \multicolumn{2}{c}{GR00T} \\
\cmidrule(lr){3-4}\cmidrule(lr){5-6}
Policy trained on & Text at test & Succ. & $\Delta$ & Succ. & $\Delta$ \\
\midrule
\multicolumn{6}{@{}l}{\textbf{(a) Full context, seven tasks, Qwen3.5-9B batch (350 episodes per row)}} \\
Instruction only & -- & 17.1 & -- & 9.7 & -- \\
Ground-truth text & Qwen3.5-9B & 15.4 & $-1.7$ {\tiny$[-6.6, +3.1]$} & 1.4 & $\mathbf{-8.3}$ {\tiny$[-11.4, -5.1]$} \\
Qwen3.5-9B text & Qwen3.5-9B & 52.0 & $\mathbf{+34.9}$ {\tiny$[+29.7, +39.7]$} & 25.1 & $\mathbf{+15.4}$ {\tiny$[+11.1, +20.0]$} \\
Qwen3.5-9B text & Ground truth & 61.4 & $\mathbf{+44.3}$ {\tiny$[+38.9, +49.4]$} & 44.0 & $\mathbf{+34.3}$ {\tiny$[+29.7, +39.1]$} \\
\addlinespace[3pt]
\multicolumn{6}{@{}l}{\textbf{(b) Full context, seven tasks, joint 9B and 27B batch (350 episodes per row)}} \\
Instruction only & -- & 15.7 & -- & 8.6 & -- \\
Ground-truth text & Qwen3.5-9B & 17.7 & $+2.0$ {\tiny$[-2.6, +6.6]$} & 1.4 & $\mathbf{-7.1}$ {\tiny$[-10.0, -4.3]$} \\
Ground-truth text & Qwen3.5-27B & 26.6 & $\mathbf{+10.9}$ {\tiny$[+5.7, +16.0]$} & 5.1 & $-3.4$ {\tiny$[-6.9, 0.0]$} \\
Qwen3.5-9B text & Qwen3.5-9B & 53.1 & $\mathbf{+37.4}$ {\tiny$[+32.3, +42.6]$} & 26.9 & $\mathbf{+18.3}$ {\tiny$[+13.4, +23.1]$} \\
Qwen3.5-9B text & Qwen3.5-27B & 48.3 & $\mathbf{+32.6}$ {\tiny$[+27.4, +37.4]$} & 23.4 & $\mathbf{+14.9}$ {\tiny$[+10.3, +19.1]$} \\
Qwen3.5-27B text & Qwen3.5-9B & 45.4 & $\mathbf{+29.7}$ {\tiny$[+24.6, +34.9]$} & 26.9 & $\mathbf{+18.3}$ {\tiny$[+13.7, +22.9]$} \\
Qwen3.5-27B text & Qwen3.5-27B & 50.0 & $\mathbf{+34.3}$ {\tiny$[+29.1, +39.4]$} & 29.4 & $\mathbf{+20.9}$ {\tiny$[+16.0, +25.7]$} \\
Qwen3.5-27B text & Ground truth & 57.1 & $\mathbf{+41.4}$ {\tiny$[+36.3, +46.9]$} & 54.6 & $\mathbf{+46.0}$ {\tiny$[+41.1, +50.9]$} \\
\addlinespace[3pt]
\multicolumn{6}{@{}l}{\textbf{(c) Next step only, seven tasks (350 episodes per row)}} \\
Instruction only & -- & 16.3 & -- & 8.3 & -- \\
Ground-truth next step & Ground truth & 45.7 & $\mathbf{+29.4}$ {\tiny$[+24.9, +34.0]$} & 46.9 & $\mathbf{+38.6}$ {\tiny$[+34.0, +43.1]$} \\
Ground-truth next step & Qwen3.5-9B & 32.9 & $\mathbf{+16.6}$ {\tiny$[+12.6, +20.6]$} & 28.9 & $\mathbf{+20.6}$ {\tiny$[+16.6, +24.9]$} \\
Ground-truth next step & Qwen3.5-27B & 25.4 & $\mathbf{+9.1}$ {\tiny$[+4.9, +13.4]$} & 24.9 & $\mathbf{+16.6}$ {\tiny$[+12.6, +20.6]$} \\
\addlinespace[3pt]
\multicolumn{6}{@{}l}{\textbf{(d) Full context, all 16 tasks (800 episodes per row)}} \\
Instruction only & -- & 15.5 & -- & 10.9 & -- \\
Ground-truth text & Ground truth & 88.8 & $\mathbf{+73.3}$ {\tiny$[+70.4, +76.0]$} & 78.5 & $\mathbf{+67.6}$ {\tiny$[+64.5, +70.5]$} \\
Ground-truth text & Qwen3.5-9B & 14.3 & $-1.3$ {\tiny$[-4.5, +2.0]$} & 4.5 & $\mathbf{-6.4}$ {\tiny$[-8.9, -4.0]$} \\
Ground-truth text & Qwen3.5-27B & 19.6 & $\mathbf{+4.1}$ {\tiny$[+0.9, +7.4]$} & 6.5 & $\mathbf{-4.4}$ {\tiny$[-7.0, -1.9]$} \\
\bottomrule
\end{tabular*}
\end{table}

\begin{table}[!tp]
\centering
\caption{\textbf{Closed-loop results on LIBERO, LIBERO-Plus and RoboCasa365.} Conventions follow \cref{tab:loop-robomme}. Text is in natural language unless marked as code. In (a) and (c), the ground-truth training text matches the test format. In (a), missing episodes for one LIBERO-Long task leave 790 episodes for \piFive{} with code and 780 for GR00T with text. Changes use common episodes (baselines 96.6\% and 95.3\%). In (d), one \piFive{} condition excludes one episode with an evaluation error. Panel (e) retests the policy trained on 9B outputs with both planners on the same 640 episodes, using its own baseline. The final row directly compares planners. $^{\dagger}$The interval includes zero in (e) and when pooling (d) and (e).}
\label{tab:loop-other}
\footnotesize
\setlength{\tabcolsep}{5pt}\renewcommand{\arraystretch}{0.95}
\begin{tabular*}{\textwidth}{@{\extracolsep{\fill}}llcccc@{}}
\toprule
 & & \multicolumn{2}{c}{\piFive} & \multicolumn{2}{c}{GR00T} \\
\cmidrule(lr){3-4}\cmidrule(lr){5-6}
Policy trained on & Text at test & Succ. & $\Delta$ & Succ. & $\Delta$ \\
\midrule
\multicolumn{6}{@{}l}{\textbf{(a) Standard LIBERO, policies trained on ground-truth status text (800 episodes per row)}} \\
Instruction only & -- & 96.5 & -- & 93.5 & -- \\
Ground-truth text & Ground truth & 96.3 & $-0.3$ {\tiny$[-1.9, +1.4]$} & 95.4 & $+0.1$ {\tiny$[-1.8, +2.1]$} \\
Ground-truth text & Qwen3.5-9B & 96.4 & $-0.1$ {\tiny$[-1.8, +1.4]$} & 94.5 & $-0.8$ {\tiny$[-2.8, +1.4]$} \\
Ground-truth text & Qwen3.5-27B & 96.5 & $0.0$ {\tiny$[-1.5, +1.6]$} & 93.6 & $-1.7$ {\tiny$[-3.8, +0.5]$} \\
Ground-truth code & Ground truth, code & 96.6 & $0.0$ {\tiny$[-1.6, +1.6]$} & 94.2 & $-1.0$ {\tiny$[-3.1, +1.0]$} \\
Ground-truth code & Qwen3.5-9B, code & 97.0 & $+0.4$ {\tiny$[-1.1, +1.9]$} & 93.1 & $-2.2$ {\tiny$[-4.2, 0.0]$} \\
Ground-truth code & Qwen3.5-27B, code & 96.6 & $0.0$ {\tiny$[-1.6, +1.6]$} & 93.6 & $-1.7$ {\tiny$[-3.7, +0.5]$} \\
\addlinespace[3pt]
\multicolumn{6}{@{}l}{\textbf{(b) Standard LIBERO, policy trained on planner text (800 episodes per row)}} \\
Instruction only & -- & 97.9 & -- & 93.5 & -- \\
Qwen3.5-9B text & Ground truth & 97.8 & $-0.1$ {\tiny$[-1.4, +1.1]$} & 92.0 & $-1.5$ {\tiny$[-3.5, +0.5]$} \\
Qwen3.5-9B text & Qwen3.5-9B & 97.1 & $-0.8$ {\tiny$[-2.3, +0.8]$} & 91.5 & $-2.0$ {\tiny$[-4.1, 0.0]$} \\
Ground-truth text & Qwen3.5-9B & 96.4 & $\mathbf{-1.5}$ {\tiny$[-3.0, -0.1]$} & 92.8 & $-0.8$ {\tiny$[-2.9, +1.3]$} \\
\addlinespace[3pt]
\multicolumn{6}{@{}l}{\textbf{(c) LIBERO-Plus, 78 instruction-rephrasing cases}} \\
Instruction only & -- & 83.3 & -- & 70.5 & -- \\
Ground-truth text & Ground truth & 100.0 & $\mathbf{+16.7}$ {\tiny$[+9.0, +25.6]$} & 79.5 & $\mathbf{+9.0}$ {\tiny$[+1.3, +17.9]$} \\
Ground-truth text & Qwen3.5-9B & 83.3 & $0.0$ {\tiny$[-5.1, +5.1]$} & 75.6 & $+5.1$ {\tiny$[-3.8, +14.1]$} \\
Ground-truth text & Qwen3.5-27B & 82.1 & $-1.3$ {\tiny$[-6.4, +3.8]$} & 64.1 & $-6.4$ {\tiny$[-14.1, 0.0]$} \\
Ground-truth code & Ground truth, code & 98.7 & $\mathbf{+15.4}$ {\tiny$[+7.7, +24.4]$} & 96.2 & $\mathbf{+25.6}$ {\tiny$[+15.4, +37.2]$} \\
Ground-truth code & Qwen3.5-9B, code & 98.7 & $\mathbf{+15.4}$ {\tiny$[+6.4, +24.4]$} & 82.1 & $\mathbf{+11.6}$ {\tiny$[+1.3, +21.8]$} \\
Ground-truth code & Qwen3.5-27B, code & 100.0 & $\mathbf{+16.7}$ {\tiny$[+9.0, +25.6]$} & 91.0 & $\mathbf{+20.5}$ {\tiny$[+11.5, +30.8]$} \\
\addlinespace[3pt]
\multicolumn{6}{@{}l}{\textbf{(d) RoboCasa365 (640 episodes per row)}} \\
Instruction only & -- & 64.8 & -- & 39.1 & -- \\
Qwen3.5-9B text & Ground truth & 65.7 & $+0.8$ {\tiny$[-3.4, +5.2]$} & 43.1 & $+4.1$ {\tiny$[0.0, +8.1]$} \\
Qwen3.5-9B text & Qwen3.5-9B & 62.3 & $-2.5$ {\tiny$[-6.9, +1.9]$} & 34.8 & $\mathbf{-4.2}^{\dagger}$ {\tiny$[-8.3, -0.2]$} \\
Ground-truth text & Qwen3.5-9B & 36.9 & $\mathbf{-28.0}$ {\tiny$[-32.3, -23.6]$} & 10.3 & $\mathbf{-28.8}$ {\tiny$[-32.7, -25.0]$} \\
\addlinespace[3pt]
\multicolumn{6}{@{}l}{\textbf{(e) RoboCasa365, both planners (640 episodes per row)}} \\
Instruction only & -- & 63.6 & -- & 39.7 & -- \\
Qwen3.5-9B text & Qwen3.5-9B & 61.6 & $-2.0$ {\tiny$[-6.3, +2.2]$} & 38.1 & $-1.6$ {\tiny$[-5.5, +2.5]$} \\
Qwen3.5-9B text & Qwen3.5-27B & 62.5 & $-1.1$ {\tiny$[-5.5, +3.3]$} & 39.1 & $-0.6$ {\tiny$[-4.7, +3.6]$} \\
\quad Qwen3.5-27B minus Qwen3.5-9B & & & $+0.9$ {\tiny$[-2.8, +5.0]$} & & $+0.9$ {\tiny$[-3.0, +4.7]$} \\
\bottomrule
\end{tabular*}
\end{table}

\paragraph{Evaluation protocol.}
Each panel in \cref{tab:loop-robomme,tab:loop-other} represents an evaluation batch.
Unless specified, we compare each policy to the instruction-only baseline from its own batch on their shared episodes.
The planner has no video input, so panels (a)--(c) of \cref{tab:loop-robomme} cover the seven RoboMME tasks without videos at reset (BinFill, ButtonUnmask, ButtonUnmaskSwap, PickHighlight, PickXtimes, StopCube and SwingXtimes).
Panel (d) covers all 16 tasks.
In the next-step-only condition in panel (c), the planner still generates all nine fields and receives its preceding block. The policy sees only the instruction and the current subgoal (\texttt{subgoal}).

On RoboMME we reuse the previous block if the new one fails the format check. This occurred for 0.55\% of outputs in one condition in panel (b) and nowhere else.
On LIBERO-Plus we check only the structure of each block. This rejects no natural-language outputs and 3.0\% to 3.8\% of code outputs.
Also requiring the object names used in training would reject 54\% to 73\% of outputs and reduce success with 27B and code to 79.5\% for \piFive{} and 66.7\% for GR00T.
On LIBERO the policy and its instruction-only baseline train for the same number of steps, 90k for \piFive{} and 36k for GR00T, compared with 30k and 20k in \cref{tab:recipes}.

\paragraph{Does training on planner output help?}
On the seven RoboMME tasks, we hold the deployed planner fixed and compare VLAs trained on full context from either the ground truth or a planner.
When the same planner generates the training and deployment text, training on its output improves success by 23.4 to 35.4 points over training on ground truth (\cref{tab:loop-robomme}b).

\paragraph{Does this benefit transfer between planner sizes?}
We train on 9B outputs and deploy with 27B, then reverse the pairing.
In both directions, success remains 18.3 to 27.7 points higher than for policies trained on ground truth and deployed with the same planner.
The training benefit thus persists across these two planner sizes.

\paragraph{What holds across all 16 tasks?}
\cref{tab:loop-robomme}d evaluates only the ground-truth-trained policies and their instruction-only baselines.
GR00T falls 6.4 points below its baseline with 9B and 4.4 with 27B.
For \piFive{}, the change is $-1.3$ points with 9B (interval includes zero) and $+4.1$ with 27B.
We did not evaluate planner-output training on all 16 tasks. The evidence for its benefit is limited to the seven tasks.

\paragraph{Does a larger planner improve success?}
We compare two systems on the same episodes in \cref{tab:loop-robomme}b. One uses 9B to generate text for both training and deployment. The other uses 27B for both.
Moving to 27B changes success by $-3.1$ points $[-8.0,+1.4]$ for \piFive{} and $+2.6$ $[-2.6,+7.4]$ for GR00T.
Both intervals include zero. We see no consistent improvement from the larger planner.

\paragraph{What happens when the text is fully accurate?}
Given ground-truth context at test time, the best scores of policies trained on planner outputs are 61.4\% for \piFive{} and 54.6\% for GR00T.
In a separate evaluation on the same seven tasks, policies trained on ground truth reach 88.3\% and 76.6\%, respectively.
Adapting to planner errors may therefore reduce performance when the context is fully correct.

\paragraph{What if the planner passes only the current subgoal?}
In \cref{tab:loop-robomme}c, the policies train on ground-truth subgoals.
At deployment, the 9B planner raises success over instruction only by 16.6 points for \piFive{} and 20.6 for GR00T. The 27B planner raises it by 9.1 and 16.6 points, respectively.
On these seven tasks, both policies benefit from the planner without training on its outputs when they receive just the current subgoal alongside the instruction.

\paragraph{LIBERO.}
On standard LIBERO, every condition is within 2.2 points of instruction only. Just one of 18 intervals excludes zero.

\paragraph{Why might code help when instructions are rephrased?}
On the 78 LIBERO-Plus rephrasing cases, using a planner in code format raises success by 11.6 to 20.5 points over instruction only. With natural-language planner outputs, all intervals include zero (\cref{tab:loop-other}c).

The natural-language prompt retains the rephrased instruction. The code prompt replaces that sentence with predicates describing the initial state and goal (\cref{app:code-style}).
In the ground-truth condition these predicates come from the task definition. At deployment the planner generates them from the rephrased instruction.
Some of the gain may come from translating unfamiliar wording into a goal structure the policy saw in training.
Because each format also has its own trained policy, this comparison cannot separate the contributions of format, goal restatement and scene updates.

\paragraph{RoboCasa365.}
With 9B at deployment, policies trained on ground truth fall 28.0 points below instruction only for \piFive{} and 28.8 for GR00T.
Training on planner outputs closes most of this gap. Pooling panels (d) and (e) of \cref{tab:loop-other} gives differences from instruction only of $-2.3$ $[-5.7,+1.0]$ and $-2.9$ $[-6.2,+0.5]$ points, respectively, with no clear additional gain.
We evaluated policies trained on 27B outputs only on RoboMME. LIBERO-Plus has no policies trained on planner outputs.

\subsection{Closed-Loop Error Analysis}
\label{app:planner-drift}

\begin{table}[!tp]
\centering
\caption{\textbf{Error onset and persistence on RoboMME.} \emph{Wrong} is the percentage of calls where a field differs from the reference string. \emph{Turns} and \emph{Stays} give the probability of an error at the next call given a correct or incorrect field now, respectively. The first four rows cover stage fields.}
\label{tab:drift-onset}
\footnotesize
\setlength{\tabcolsep}{3.5pt}
\begin{cvlafit}\begin{tabular}{@{}lcccccc@{}}
\toprule
 & \multicolumn{3}{c}{\piFive} & \multicolumn{3}{c}{GR00T} \\
\cmidrule(lr){2-4}\cmidrule(l){5-7}
Line & Wrong & Turns & Stays & Wrong & Turns & Stays \\
\midrule
Current subgoal & 44.2 & 3.2 & 97.7 & 69.6 & 7.7 & 98.6 \\
Next step & 47.3 & 3.2 & 98.3 & 70.3 & 8.7 & 98.7 \\
Progress & 37.6 & 1.8 & 98.4 & 67.1 & 6.2 & 98.8 \\
Memory & 43.6 & 1.2 & 100.0 & 51.7 & 1.7 & 100.0 \\
\addlinespace
Motion direction & 54.0 & 11.5 & 91.6 & 75.0 & 21.7 & 94.7 \\
Displacement & 89.7 & 32.3 & 96.3 & 96.8 & 71.4 & 98.0 \\
Object status & 86.5 & 2.9 & 99.8 & 87.8 & 3.5 & 99.8 \\
Layout & 99.5 & 34.6 & 99.8 & 99.8 & 51.4 & 99.9 \\
Robot & 98.1 & 92.8 & 99.8 & 97.9 & 95.5 & 99.8 \\
\bottomrule
\end{tabular}\end{cvlafit}
\end{table}

\begin{table}[!tp]
\centering
\caption{\textbf{Replacing planner fields with rules or ground truth on seven RoboMME tasks.} Each panel is a separate evaluation with 350 episodes per condition. Unless specified, each policy was trained on its planner's outputs. The policy and the next planner call both receive the revised block. In (a), an event counter supplies progress and memory, a perception model supplies object status and layout (\cref{app:perception-only}), and robot state supplies the robot field. In (b) and (c), selected fields use ground truth at the planner call, unavailable at deployment. We report paired gains over unmodified planner output with task-stratified 95\% bootstrap intervals, in bold when they exclude zero. Arrows show changes on blocks read by the policy. For each call we take the largest axis error against the reference when the policy reads the block, then report the median across calls, excluding \texttt{stay} displacements. The last row compares gains in (c) and (b) on matched episodes. Instruction-only success in (a)--(c) is 15.7\%, 15.4\%, 16.9\% for \piFive{} and 8.3\%, 8.9\%, 9.4\% for GR00T.}
\label{tab:lines-loop}
\footnotesize
\setlength{\tabcolsep}{6pt}
\begin{cvlafit}\begin{tabular}{@{}lllll@{}}
\toprule
 & \multicolumn{2}{c}{\piFive} & \multicolumn{2}{c}{GR00T} \\
\cmidrule(lr){2-3}\cmidrule(lr){4-5}
 & Qwen3.5-9B & Qwen3.5-27B & Qwen3.5-9B & Qwen3.5-27B \\
\midrule
\multicolumn{5}{@{}l}{\textbf{(a) Harness that uses observations only}} \\
Success (\%), planner's own block & 50.6 & 52.6 & 26.3 & 29.7 \\
Success (\%), with the harness & 53.7 & 49.4 & 26.9 & 29.4 \\
$\Delta$ & $+3.1$ {\tiny$[-1.1, +7.4]$} & $-3.1$ {\tiny$[-7.7, +1.4]$} & $+0.6$ {\tiny$[-3.4, +4.6]$} & $-0.3$ {\tiny$[-4.0, +3.7]$} \\
Progress correct (\%) & 78.3 $\rightarrow$ 89.3 & 73.8 $\rightarrow$ 91.1 & 38.3 $\rightarrow$ 89.5 & 43.4 $\rightarrow$ 89.9 \\
Robot line correct (\%) & 2.3 $\rightarrow$ 72.5 & 2.3 $\rightarrow$ 76.0 & 2.4 $\rightarrow$ 34.2 & 2.4 $\rightarrow$ 35.8 \\
Gripper error, median (cm) & 9 $\rightarrow$ 0 & 7 $\rightarrow$ 0 & 14 $\rightarrow$ 1 & 14 $\rightarrow$ 1 \\
Success (\%), policy trained on ground-truth text & 16.3 $\rightarrow$ 17.1 & 25.4 $\rightarrow$ 27.4 & 2.3 $\rightarrow$ 2.0 & 4.9 $\rightarrow$ 8.3 \\
$\Delta$ & $+0.9$ {\tiny$[-3.4, +5.1]$} & $+2.0$ {\tiny$[-3.4, +7.4]$} & $-0.3$ {\tiny$[-2.0, +1.4]$} & $\mathbf{+3.4}$ {\tiny$[+0.9, +6.3]$} \\
\midrule
\multicolumn{5}{@{}l}{\textbf{(b) Four stage lines from the ground truth}} \\
Success (\%), planner's own block & 50.9 & 49.1 & 28.0 & 28.9 \\
Success (\%), stage lines from ground truth & 54.0 & 52.6 & 30.9 & 33.4 \\
$\Delta$ & $+3.1$ {\tiny$[-0.9, +7.1]$} & $+3.4$ {\tiny$[-1.1, +8.0]$} & $+2.9$ {\tiny$[-1.1, +6.9]$} & $\mathbf{+4.6}$ {\tiny$[+0.9, +8.6]$} \\
Success (\%), policy trained on ground-truth text & 18.3 & 31.7 & 3.7 & 6.9 \\
\midrule
\multicolumn{5}{@{}l}{\textbf{(c) Five geometry lines from the ground truth}} \\
Success (\%), planner's own block & 50.6 & 50.3 & 26.3 & 28.6 \\
Success (\%), geometry lines from ground truth & 58.6 & 60.9 & 41.7 & 48.6 \\
$\Delta$ & $\mathbf{+8.0}$ {\tiny$[+3.1, +12.6]$} & $\mathbf{+10.6}$ {\tiny$[+5.7, +15.7]$} & $\mathbf{+15.4}$ {\tiny$[+10.6, +20.6]$} & $\mathbf{+20.0}$ {\tiny$[+15.1, +25.1]$} \\
Planner's stage lines correct (\%) & 70.7 $\rightarrow$ 77.8 & 63.8 $\rightarrow$ 76.4 & 39.7 $\rightarrow$ 73.2 & 41.8 $\rightarrow$ 68.7 \\
Success (\%), policy trained on ground-truth text & 65.1 & 67.4 & 42.3 & 45.1 \\
$\Delta$ of (c) minus $\Delta$ of (b) & $+4.9$ {\tiny$[-1.1, +11.1]$} & $+7.1$ {\tiny$[0.0, +14.6]$} & $\mathbf{+12.6}$ {\tiny$[+6.6, +19.1]$} & $\mathbf{+15.4}$ {\tiny$[+9.4, +21.4]$} \\
\bottomrule
\end{tabular}\end{cvlafit}
\end{table}

\paragraph{What we score.}
We evaluate the planner outputs that reach the policy in \cref{tab:loop-robomme}b.
Each of \piFive{} and GR00T has six planner conditions with 350 episodes each, for 4{,}200 episodes in total.
We compare each field with the rule-based ground truth at the same step. These references are used only for scoring.
We score 135{,}879 outputs for \piFive{} and 111{,}976 for GR00T by exact string match.
Unlike offline scoring (\cref{app:planner-accuracy}), closed-loop scoring counts a field as incorrect if the planner supplies it when the reference omits it.

The four stage fields are current subgoal, next step, progress and memory.
The four coordinate fields are displacement, object status, layout and robot state. Together with motion direction they form the five geometry fields.
The interventions in \cref{tab:lines-loop} that use ground truth are diagnostic only.

\paragraph{Does the planner correct stage errors in closed loop?}
Across the four stage fields, the probability that a correct field becomes incorrect at the next call is at most 3.2\% with \piFive{} and 8.7\% with GR00T (\cref{tab:drift-onset}).
Once a field is incorrect, the probability that it remains incorrect is at least 97.7\% and 98.6\%, respectively.
As in the offline evaluation (\cref{app:planner-persistence}), the planner rarely corrects these errors on the next call.

\paragraph{How do these errors relate to task failure?}
After 40 planner calls, stage accuracy in episodes that eventually succeed is 91.6\% with \piFive{} and 85.2\% with GR00T.
In episodes that fail, it is only 28.4\% and 14.3\%, respectively.
The association can arise in either direction. Incorrect text may mislead the policy, and a policy that departs from the demonstrated trajectory may also produce scenes that the planner finds harder to interpret.

\paragraph{Which corrections improve execution most?}
In two separate experiments we replace either the four stage fields or the five geometry fields at every call with their ground-truth values (\cref{tab:lines-loop}b and~c).
Correcting stage fields raises success by 2.9 to 4.6 points. One of the four 95\% intervals excludes zero.
Correcting geometry raises success by 8.0 to 20.0 points. All four intervals exclude zero.

\paragraph{Does correcting geometry also improve later stage predictions?}
We leave the stage fields untouched, yet they become more accurate in all four conditions.
With GR00T, stage accuracy rises from 39.7\% to 73.2\% with 9B and from 41.8\% to 68.7\% with 27B (\cref{tab:lines-loop}c).
Both the policy and the next planner call receive the revised text.
The intervention therefore measures the overall effect of replacing the five fields together. It cannot isolate any one field or distinguish a direct benefit to the policy from better subsequent planning.

Correcting geometry improves success in all four conditions.
For GR00T the gain exceeds that from correcting stage fields by 12.6 points with 9B and 15.4 with 27B. Both paired intervals exclude zero.
For \piFive{}, both intervals for the direct difference include zero, so the comparison does not establish which correction helps more.

\paragraph{Can we improve execution with corrections available at deployment?}
We use a perception model and an event counter to update progress and memory (\cref{app:perception-only}).
With 9B, progress accuracy reaches 91.2\% for \piFive{} and 85.8\% for GR00T, but task success does not improve.
We also update the robot, object-status and layout fields using robot state and perception (\cref{tab:lines-loop}a).
Only one of eight success differences has an interval excluding zero. Improving individual fields need not improve task success.

In a separate test we allow a switch only after the planner proposes the same new subgoal twice in a row.
Success falls by 6.6 to 20.0 points across the four conditions, with all intervals excluding zero.
On \piFive{}, this rule delays correct transitions and still admits persistent errors.
\subsection{Perception-Only VLM with Rule-Based Memory}
\label{app:perception-only}

\paragraph{Does the VLM need to write the memory itself?}
When the planner writes an incorrect memory, it rarely corrects it on later calls.
We therefore separate perception from memory. The VLM identifies objects and their states in the current image. Hand-written rules combine observations across time to maintain memory.
The VLM never needs to read its own previous memory.

We fine-tune a separate Qwen3.5-9B perception model on 120{,}000 single frames from training demonstrations, one third from each main benchmark.
We freeze the vision encoder, train for one epoch (3{,}750 steps) and evaluate the final checkpoint.
We train the VLA on ground-truth memory. Starting from the same initial states, we then supply ground-truth memory, memory generated by rules from ground-truth perception, or memory generated by the same rules from VLM perception (\cref{tab:perception}).
Comparing the last two conditions isolates the effect of changing the source of perception. All gains are relative to instruction only.

\begin{table}[!tp]
\centering
\caption{\textbf{Perception-only VLM with rule-based memory in closed loop.} Success in percent on paired episodes. Recovered: gain of VLM perception with rules over the instruction-only policy divided by the gain of the ground-truth text, with the 95\% interval of a bootstrap stratified by task. RoboMME rows cover the seven tasks without a video at reset. --: not run, or omitted where ground-truth gain is 2.0 points.}
\label{tab:perception}
\footnotesize
\setlength{\tabcolsep}{5pt}
\begin{cvlafit}\begin{tabular}{@{}lrccccl@{}}
\toprule
 & Episodes & \makecell{Instruction-\\only} & \makecell{Ground-truth\\text} & \makecell{Ground-truth\\perception + rules} & \makecell{VLM\\perception + rules} & Recovered \\
\midrule
\multicolumn{7}{@{}l}{\textbf{RoboMME}, test episodes} \\
\quad \piFive & 350 & 15.1 & 52.6 & 43.7 & 41.7 & 0.71 {\scriptsize$[0.61, 0.82]$} \\
\quad GR00T & 350 & 10.3 & 26.6 & 24.6 & 20.9 & 0.65 {\scriptsize$[0.45, 0.82]$} \\
\quad Hy-VLA & 350 & 23.1 & 32.9 & 32.9 & 30.3 & 0.74 {\scriptsize$[0.43, 1.00]$} \\
\quad OpenVLA-OFT & 350 & 5.4 & 7.4 & 7.1 & 8.3 & -- \\
\midrule
\multicolumn{7}{@{}l}{\textbf{RoboMME}, validation episodes} \\
\quad \piFive, perception model not fine-tuned & 326 & 14.4 & 47.2 & -- & 10.7 & $-0.11$ {\scriptsize$[-0.28, +0.01]$} \\
\midrule
\multicolumn{7}{@{}l}{\textbf{LIBERO-Mem}} \\
\quad \piFive & 200 & 27.0 & 68.5 & 58.5 & 35.5 & 0.20 {\scriptsize$[0.09, 0.31]$} \\
\bottomrule
\end{tabular}\end{cvlafit}
\end{table}

\paragraph{An example.}
In ButtonUnmaskSwap (\cref{tab:samples}), the VLM reads a composite of the main and wrist views at the start of each action chunk. It reports object locations in the main view and which buttons are pressed.
When a cube disappears, the rules associate its colour with the container closest to its last visible position.
Tracking that container updates the stored location as it moves.
Each button is counted only when first seen pressed. Once both have been pressed, the policy receives the instruction, the progress line \texttt{pressed 2 buttons} and the memory of the cube locations (\cref{tab:samples-format}).

\paragraph{How much of the gain does this recover?}
On the seven RoboMME tasks without video, VLM perception with rules recovers 71\%, 65\% and 74\% of the ground-truth memory gain for \piFive{}, GR00T and Hy-VLA.
Using ground-truth perception with the same rules recovers 76\%, 88\% and 100\%, respectively.
On LIBERO-Mem with \piFive{}, the gap is larger. VLM perception recovers 20\% and ground-truth perception 76\%. The perception model saw no LIBERO-Mem images during fine-tuning, which may contribute to the gap.
For OpenVLA-OFT on RoboMME, ground-truth memory itself adds only 2.0 points, so we omit the ratio.

\paragraph{Does an untuned perception model help?}
On 326 RoboMME validation episodes, we hold \piFive{} fixed and use Qwen3.5-9B or 27B without fine-tuning for perception.
Relative to instruction only, success changes by $-3.7$ points $[-8.3,+0.3]$ with 9B and $-8.0$ $[-11.7,-4.3]$ with 27B.
Neither shows a gain. We count an episode as failed if the memory exceeds the policy's text limit. This happens in 16 episodes with 9B and 20 with 27B, all on PickHighlight.
\FloatBarrier

\section{Qualitative Examples}
\label{app:qualitative}
\paragraph{Overview.}
\cref{fig:qual-frames} compares the planner output with the reference at a decisive step in three ButtonUnmask episodes on RoboMME.
The same \piFive{} policy trained and tested on Qwen3.5-9B text solved 27 of 50 episodes (\cref{tab:loop-robomme}).
The cubes are initially visible. Containers then cover them, and the robot must press a button and use the earlier locations to lift the container hiding the requested cube.
The three instructions differ. We use the episodes to illustrate how errors unfold.
The planner runs every ten control steps. The frames come from episode recordings and differ from the camera composites fed to the planner.

\paragraph{Success and failure.}
In (a), once the cubes are hidden, the planner records their container locations to within four pixels. The policy lifts the container hiding the red cube.

In (b), the policy struggles to grasp the container. At step 550 the planner declares the task complete even though the target container is still on the table.
The policy later lifts the container hiding the blue cube, and the planner's memory incorrectly places the target green cube under it.

In (c), all stage fields match the reference through step 250. By step 260, the policy has lifted the container hiding the green cube.
The planner counts a lift and moves on to putting the container down, although the instruction still requires the container hiding the red cube to be lifted first.
\begin{figure}[!p]
\centering
\newcommand{\qcell}[2]{\parbox[t]{0.435\textwidth}{\raggedright\ttfamily\scriptsize\strut #2\strut}}
\newcommand{\qr}[1]{\textcolor{BrickRed}{#1}}
\newcommand{\qg}[1]{\textcolor{ForestGreen}{#1}}
\newcommand{\qplain}[1]{{\setlength{\fboxsep}{1.5pt}\fbox{\parbox[t]{\dimexpr0.435\textwidth-3pt\relax}{\raggedright\ttfamily\scriptsize\strut #1\strut}}}}
\setlength{\fboxrule}{0.8pt}
\setlength{\fboxsep}{4pt}
\fcolorbox{OliveGreen}{green!2}{\begin{minipage}{0.965\textwidth}
{\small\textbf{\textcolor{OliveGreen}{(a) Solved}} in 249 steps and 25 calls.}\hfill\textcolor{OliveGreen}{\large\textbf{$\checkmark$}}\\
{\footnotesize Instruction: ``first press the button, then pick up the container hiding the red cube''}\\[3pt]
{\centering\setlength{\tabcolsep}{1.5pt}%
\begin{cvlafit}\begin{tabular}{@{}cccc@{}}
\includegraphics[width=0.165\textwidth]{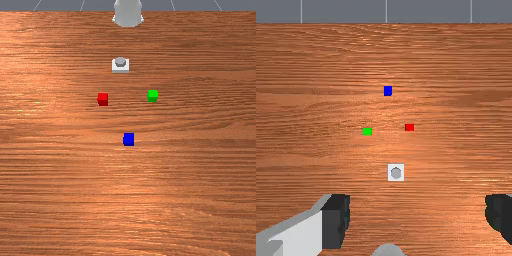} & \includegraphics[width=0.165\textwidth]{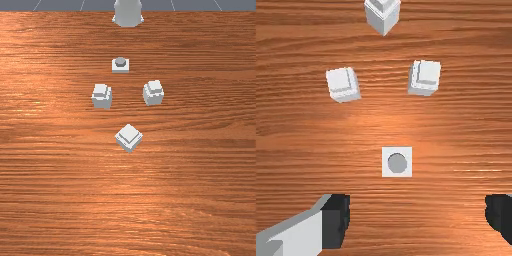} & \includegraphics[width=0.165\textwidth]{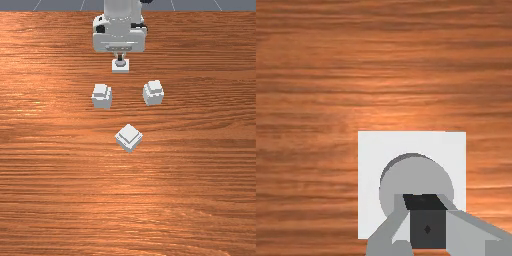} & \includegraphics[width=0.165\textwidth]{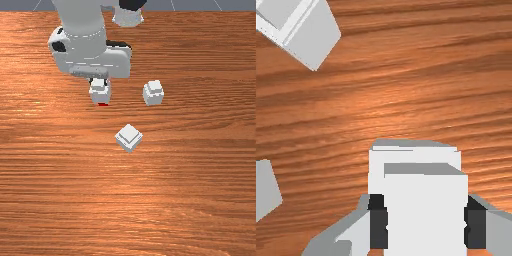} \\
\footnotesize step 0 & \footnotesize step 40 & \footnotesize step 100 & \footnotesize\textbf{step 240} \\
\end{tabular}\end{cvlafit}\par}\vspace{2pt}
\footnotesize\setlength{\tabcolsep}{2pt}%
\begin{cvlafit}\begin{tabular}{@{}l l l c@{}}
\multicolumn{1}{@{}l}{\footnotesize step 240} & \footnotesize Planner & \footnotesize Ground truth & \\[1pt]
subgoal & \qcell{}{pick up the container that hides the red cube} & \qcell{}{pick up the container that hides the red cube} & \textcolor{OliveGreen}{$=$} \\[-1pt]
motion & \qcell{}{lift, then carry it} & \qcell{}{lift, then carry it} & \textcolor{OliveGreen}{$=$} \\[-1pt]
displacement & \qcell{}{stay at the target} & \qcell{}{stay at the target} & \textcolor{OliveGreen}{$=$} \\[-1pt]
progress & \qcell{}{pressed the button} & \qcell{}{pressed the button} & \textcolor{OliveGreen}{$=$} \\[-1pt]
memory & \qcell{}{the blue cube was hidden under the container now at \char60{}135, 130\char62{}; the green cube was hidden under the container now at \char60{}89, 158\char62{}; the red cube was hidden under the container now at \char60{}86, 98\char62{}} & \qcell{}{the blue cube was hidden under the container now at \char60{}135, 129\char62{}; the green cube was hidden under the container now at \char60{}89, 154\char62{}; the red cube was hidden under the container now at \char60{}86, 99\char62{}} & $\approx$ \\[-1pt]
status & \qcell{}{\qr{the} \qr{button} \qr{at} \qr{\char60{}64, 122\char62{}} \qr{is} \qr{not} \qr{pressed;} the container at \char60{}86, 98\char62{} is lifted; the containers at \char60{}135, 130\char62{} and \char60{}89, 158\char62{} are on the table} & \qcell{}{the container at \char60{}86, 99\char62{} is lifted; the containers at \char60{}135, 129\char62{} and \char60{}89, 154\char62{} are on the table} & \textcolor{BrickRed}{$\times$} \\[-1pt]
\end{tabular}\end{cvlafit}
\end{minipage}}

\vspace{2pt}
\setlength{\fboxsep}{4pt}
\fcolorbox{BrickRed}{red!2}{\begin{minipage}{0.965\textwidth}
{\small\textbf{\textcolor{BrickRed}{(b) Failed}} after 652 steps and 66 calls.}\hfill\textcolor{BrickRed}{\large\textbf{$\times$}}\\
{\footnotesize Instruction: ``first press the button, then pick up the container hiding the green cube''}\\[3pt]
{\centering\setlength{\tabcolsep}{1.5pt}%
\begin{cvlafit}\begin{tabular}{@{}ccccc@{}}
\includegraphics[width=0.135\textwidth]{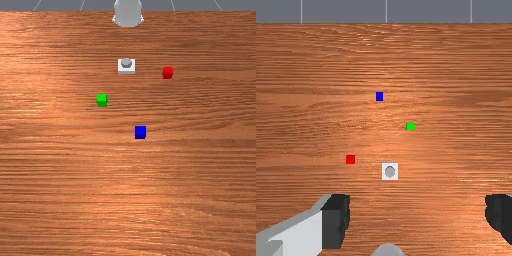} & \includegraphics[width=0.135\textwidth]{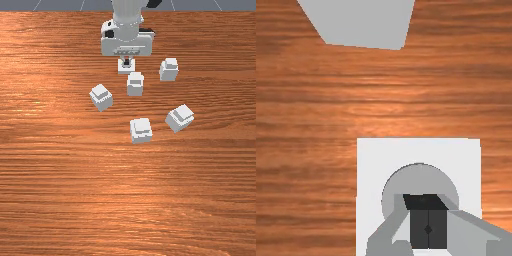} & \includegraphics[width=0.135\textwidth]{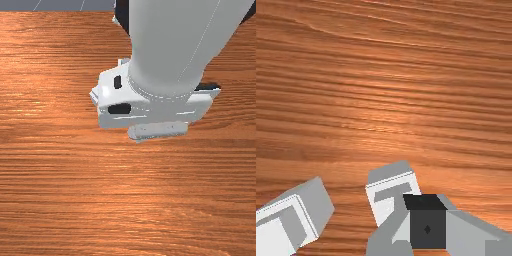} & \includegraphics[width=0.135\textwidth]{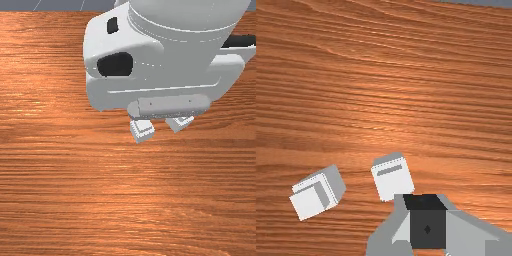} & \includegraphics[width=0.135\textwidth]{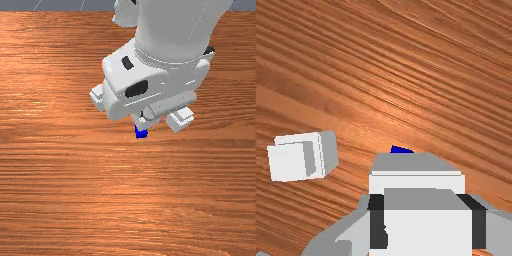} \\
\footnotesize step 0 & \footnotesize step 100 & \footnotesize step 540 & \footnotesize\textbf{step 550} & \footnotesize step 650 \\
\end{tabular}\end{cvlafit}\par}\vspace{2pt}
\footnotesize\setlength{\tabcolsep}{2pt}%
\begin{cvlafit}\begin{tabular}{@{}l l l c@{}}
\multicolumn{1}{@{}l}{\footnotesize step 550} & \footnotesize Planner & \footnotesize Ground truth & \\[1pt]
subgoal & \qcell{}{\qr{All} \qr{tasks} \qr{completed}} & \qcell{}{\qg{pick} \qg{up} \qg{the} \qg{container} \qg{that} \qg{hides} \qg{the} \qg{green} \qg{cube}} & \textcolor{BrickRed}{$\times$} \\[-1pt]
motion & \qcell{}{\qr{stay} \qr{still}} & \qcell{}{\qg{open} \qg{the} \qg{gripper,} \qg{then} \qg{move} \qg{above} \qg{it}} & \textcolor{BrickRed}{$\times$} \\[-1pt]
displacement & \qcell{}{\qr{\textit{(not written)}}} & \qcell{}{\qg{move} \qg{17} \qg{cm} \qg{back,} \qg{14} \qg{cm} \qg{right} \qg{and} \qg{14} \qg{cm} \qg{down}} & \textcolor{BrickRed}{$\times$} \\[-1pt]
progress & \qcell{}{pressed the button; \qr{lifted} \qr{1} \qr{container}} & \qcell{}{pressed the button} & \textcolor{BrickRed}{$\times$} \\[-1pt]
memory & \qcell{}{the blue cube was hidden under the container now at \qr{\char60{}81, 153\char62{};} the green cube was hidden under the container now at \char60{}93, 98\char62{}; the red cube was hidden under the container now at \char60{}67, 171\char62{}} & \qcell{}{the blue cube was hidden under the container now at \qg{\char60{}126, 143\char62{};} the green cube was hidden under the container now at \char60{}94, 100\char62{}; the red cube was hidden under the container now at \char60{}66, 170\char62{}} & \textcolor{BrickRed}{$\times$} \\[-1pt]
status & \qcell{}{\qr{the} \qr{button} \qr{at} \qr{\char60{}63, 119\char62{}} \qr{is} \qr{not} \qr{pressed;} \qr{the} \qr{container} \qr{at} \qr{\char60{}81, 153\char62{}} \qr{is} \qr{lifted;} the containers at \qr{\char60{}93, 98\char62{}} and \char60{}116, 181\char62{} are on the table} & \qcell{}{the containers at \qg{\char60{}94, 100\char62{},} \qg{\char60{}126, 143\char62{}} and \char60{}115, 182\char62{} are on the table} & \textcolor{BrickRed}{$\times$} \\[-1pt]
\end{tabular}\end{cvlafit}
\end{minipage}}

\vspace{2pt}
\setlength{\fboxsep}{4pt}
\fcolorbox{BrickRed}{red!2}{\begin{minipage}{0.965\textwidth}
{\small\textbf{\textcolor{BrickRed}{(c) Failed}} after 262 steps and 27 calls.}\hfill\textcolor{BrickRed}{\large\textbf{$\times$}}\\
{\footnotesize Instruction: ``first press the button, then pick up the container hiding the red cube, finally pick up another container hiding the blue cube''}\\[3pt]
{\centering\setlength{\tabcolsep}{1.5pt}%
\begin{cvlafit}\begin{tabular}{@{}cccc@{}}
\includegraphics[width=0.165\textwidth]{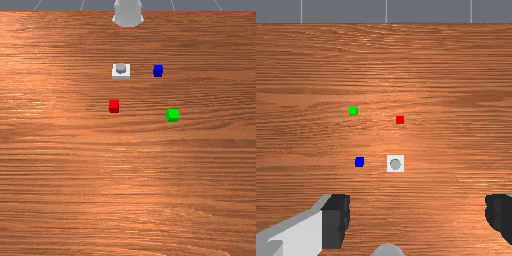} & \includegraphics[width=0.165\textwidth]{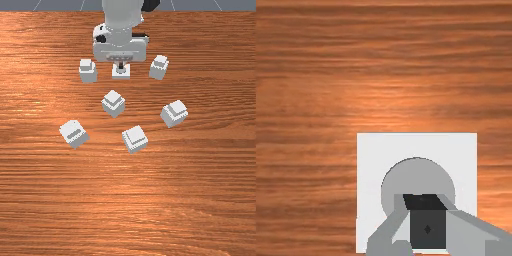} & \includegraphics[width=0.165\textwidth]{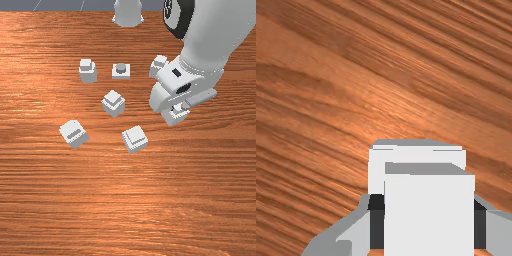} & \includegraphics[width=0.165\textwidth]{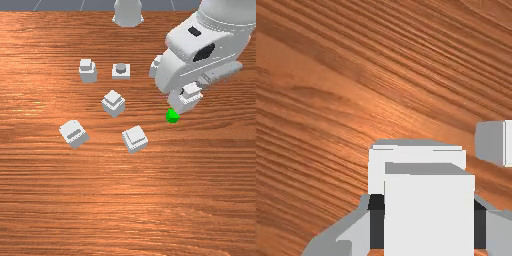} \\
\footnotesize step 0 & \footnotesize step 90 & \footnotesize step 250 & \footnotesize\textbf{step 260} \\
\end{tabular}\end{cvlafit}\par}\vspace{2pt}
\footnotesize\setlength{\tabcolsep}{2pt}%
\begin{cvlafit}\begin{tabular}{@{}l l l c@{}}
\multicolumn{1}{@{}l}{\footnotesize step 260} & \footnotesize Planner & \footnotesize Ground truth & \\[1pt]
subgoal & \qcell{}{\qr{put} \qr{down} the container} & \qcell{}{\qg{pick} \qg{up} the container \qg{that} \qg{hides} \qg{the} \qg{red} \qg{cube}} & \textcolor{BrickRed}{$\times$} \\[-1pt]
next & \qcell{}{pick up the container that hides the blue cube} & \qcell{}{\qg{put} \qg{down} \qg{the} \qg{container,} \qg{then} pick up the container that hides the blue cube} & \textcolor{BrickRed}{$\times$} \\[-1pt]
motion & \qcell{}{\qr{lift,} \qr{then} \qr{carry} \qr{it}} & \qcell{}{\qg{stay} \qg{still}} & \textcolor{BrickRed}{$\times$} \\[-1pt]
displacement & \qcell{}{\qr{\textit{(not written)}}} & \qcell{}{\qg{move} \qg{4} \qg{cm} \qg{back,} \qg{20} \qg{cm} \qg{right} \qg{and} \qg{10} \qg{cm} \qg{down}} & \textcolor{BrickRed}{$\times$} \\[-1pt]
progress & \qcell{}{pressed the button; \qr{lifted} \qr{1} \qr{container}} & \qcell{}{pressed the button} & \textcolor{BrickRed}{$\times$} \\[-1pt]
memory & \qcell{}{the blue cube was hidden under the container now at \char60{}64, 160\char62{}; the green cube was hidden under the container now at \qr{\char60{}84, 192\char62{};} the red cube was hidden under the container now at \char60{}100, 112\char62{}} & \qcell{}{the blue cube was hidden under the container now at \char60{}63, 160\char62{}; the green cube was hidden under the container now at \qg{\char60{}92, 187\char62{};} the red cube was hidden under the container now at \char60{}100, 113\char62{}} & \textcolor{BrickRed}{$\times$} \\[-1pt]
status & \qcell{}{the button at \char60{}70, 122\char62{} is not pressed; the container at \qr{\char60{}84, 192\char62{}} is lifted; the containers at \char60{}130, 70\char62{}, \char60{}67, 85\char62{}, \char60{}100, 112\char62{} and \qr{\char60{}135, 132\char62{}} are on the table} & \qcell{}{the button at \char60{}70, 121\char62{} is not pressed; the container at \qg{\char60{}92, 187\char62{}} is lifted; the containers at \char60{}131, 72\char62{}, \char60{}67, 87\char62{}, \char60{}100, 113\char62{}, \qg{\char60{}137, 135\char62{}} and \qg{\char60{}63, 160\char62{}} are on the table} & \textcolor{BrickRed}{$\times$} \\[-1pt]
\end{tabular}\end{cvlafit}
\end{minipage}}

\caption{\textbf{Three closed-loop episodes of ButtonUnmask, one solved and two failed.} Frames at the selected calls, front and wrist camera, and the block of the call in bold, planner beside ground truth, without the layout and robot lines. Words of the planner that differ from the ground truth are in red, and the words of the ground truth in their place in green. On the right, $=$, $\approx$ (numbers within 5 pixels or centimetres) and $\times$ compare whole lines.}
\label{fig:qual-frames}
\end{figure}

\FloatBarrier

\end{document}